\documentclass[3p]{elsarticle}

\usepackage{zenteiq-report}

\zenteiqreportdate{5 December 2026}
\zenteiqlicence{Apache 2.0}

\zenteiqweights{
    https://huggingface.co/collections/zenteiq-ai/dhir
}

\zenteiqsupport{
    IndiaAI Mission, MeitY
}

\zenteiqcorrespondence{sashi@zenteiq.ai}

\usepackage{xcolor}
\usepackage{amssymb,amsmath,graphicx,psfig,epsfig,psfrag}
\usepackage{slashed}
\usepackage{tabularx}
\usepackage{booktabs}
\usepackage[colorinlistoftodos,textsize=scriptsize]{todonotes}
\usepackage{xurl}
\usepackage[colorlinks=true,linkcolor=blue,citecolor=blue,urlcolor=blue]{hyperref}
\usepackage{tikz}
\usetikzlibrary{arrows.meta}
\usepackage{ulem,cancel}



\newcommand{\dhir}{Dh\={\i}r}

\newcommand{\removed}[1]{%
    \ifmmode
        {\color{red}\cancel{#1}}
    \else
        {\color{red}\sout{#1}}
    \fi
}

\providecommand{\dhirpart}[1]{%
    \par\smallskip\noindent\textbf{#1.}\ }

\providecommand{\pendingname}[1]{%
    \textcolor{orange}{[#1]}}

\extrafloats{200}
\usepackage[section]{placeins}

\begin{document}

\begin{frontmatter}

\title{\textbf{\dhir{}: Sovereign Compact Foundation Models
Pretrained from Scratch on TPUs}}
\author{Sashikumaar Ganesan}
\author{Paranidharan M}
\author{Pinakin Choudhary}
\author{Sushmetha Sumathi Rajendran}
\author{Palakurthi Raja Karthik}
\author{Shrey Tripathi}
\author{Ayaan Mohd}
\author{Vidit Sharma}
\author{Shubhanshu Sharma}
\author{Vishal Singh}

\address{ZenteiQ India.}

\begin{abstract}
We present \dhir{}, a family of compact foundation models pretrained
from random initialisation by ZenteiQ for offline
use on edge devices in industrial, network-denied and privacy-sensitive
settings. \dhir{}~2B is a dense transformer with 2.03~billion
parameters, and \dhir{}~5B a mixture-of-experts model with 5.09~billion
parameters, 1.79~billion of them active per token; both use an in-house
131k-entry tokenizer for English and ten Indian languages. Every
training stage, from random initialisation through more than six
trillion tokens of pretraining to mid-training, supervised fine-tuning
and reinforcement learning, ran on Google Cloud Tensor Processing Units (TPUs) in India, with
data and checkpoints held in India. To our knowledge, these
are the first billion-parameter generative language models pretrained from scratch on TPUs in India. We document the complete training stack: a JAX/MaxText recipe tuned to 41.4\% model FLOPs utilisation, production runs at 38.0\% (dense) and 13.3\%
(mixture of experts), and a hashed checkpoint lineage from random
initialisation to release. Against 24 open models of 1--7~billion
parameters, \dhir{}~2B has the highest Indic average among the
instruction-tuned models of up to 3~billion parameters and ranks first
on 13 of 15 Indic benchmarks within that class (10 outright, 3 tied),
although its closed-book knowledge of Indian subjects remains limited.
Quantised to 4~bits (Q4\_K\_M), \dhir{}~2B is a 1.29~GB file within about
1.5 points of the BF16 model on seven benchmarks of knowledge, Indic
understanding and translation, mathematics, code and instruction
following; a 4-bit \dhir{}~2B build (\texttt{Q4\_0-imat-pure}) for the smartphone NPU runs fully offline at
11.3 tokens per second. We release the BF16 weights, 8- and 4-bit GGUF
files and OpenVINO builds under the Apache License~2.0.
\end{abstract}


\end{frontmatter}




\section{Introduction}
\label{sec:dhir-intro}

Most language-model capability today is reached through hosted
services. For a factory floor, a remote installation, a strategic site
or a private conversation, that dependence is the obstacle: data must
leave the premises, the service stops when the network does, and the
terms of access are set by someone else (Section~\ref{sec:sovereignty}).
These settings need a model that runs entirely on local hardware,
answers quickly and concisely, works in the languages its users speak,
and whose weights, tokenizer and training history are known to, and held
by, its developer.

This report presents \dhir{}, a family of compact foundation models
built for that role by ZenteiQ AiTech Innovations. \dhir{}~2B is a dense transformer with 2.03~billion
parameters; \dhir{}~5B is a mixture-of-experts model with 5.09~billion
parameters, of which 1.79~billion are active for each token
(Section~\ref{sec:dhir-model}). Both were pretrained from random
initialisation, not adapted from another developer's checkpoint, on
6.20 and 6.13~trillion tokens of English, code, mathematics and ten
Indian languages, about two thirds of it organic text, using a 131k-entry tokenizer built in-house
(Sections~\ref{sec:tokenizer} and~\ref{sec:data}). They were then
mid-trained, extended to a 16,384-token context and post-trained with
supervised fine-tuning and reinforcement learning into the
instruction-tuned checkpoints we release (Section~\ref{sec:lineage}).

Every stage of both models, from random initialisation to the released
checkpoints, ran on Google Cloud TPU~v6e (Trillium) in the asia-south1
(Mumbai) region, with training data and checkpoints stored in the same
region (Section~\ref{sec:infra}). Tensor Processing Units are the
accelerators on which Google trains its Gemini and
Gemma~\cite{gemma2025gemma3} models; beyond Google, TPUs are employed by a few frontier AI organisations, including Anthropic~\cite{anthropic2025tpu} and
Apple~\cite{gunter2024afm}, and at Cohere~\cite{cohere2021tpu} and LG AI
Research~\cite{lg2024exaone}. Foundation-model pretraining in India, by
contrast, has run on NVIDIA GPUs: Sarvam-1~\cite{sarvam2024sarvam1} and
Sarvam-105B~\cite{sarvam2026sarvam105b} on H100 clusters, as did
BharatGen's Param-1~\cite{bharatgen2025param1}.
To our knowledge, \dhir{}~2B and \dhir{}~5B are the first
billion-parameter generative language models built in India and
pretrained from scratch on TPUs.

The result we consider most important is not this priority but the
capability it required. Pretraining a model from scratch needs every
layer of the stack to work together: a tokenizer, a data pipeline that
delivers trillions of tokens, a distributed training recipe that keeps
thousands of accelerators busy, recovery from hardware failure, context
extension, post-training, and conversion to the formats used for
deployment. This report documents each layer as it was built and
measured. On a 256-chip TPU slice we tuned the training recipe from
36.0\% to 41.4\% Model FLOPs Utilisation (MFU). The production runs
reached 38.0\% for the dense \dhir{}~2B and 13.3\% for the
mixture-of-experts \dhir{}~5B, whose small experts and token routing
leave the matrix units under-filled; closing that gap is ongoing work
(Section~\ref{sec:infra}). In a study
of elastic training for our next-generation stack, two fixes cut the
time from a slice failure to the next training step from 777~s to 88~s;
and every checkpoint from random initialisation to release is
identified by its digest (Section~\ref{sec:lineage}). The converted weights run
on Intel and AMD CPUs, Google TPUs, NVIDIA GPUs, on x86 laptops with integrated graphics,  NVIDIA Jetson modules and on a Raspberry~Pi~4 (Section~\ref{sec:deployment}):
the models were trained on TPUs and run on hardware their users choose.

We use \emph{sovereign} in a specific sense. ZenteiQ holds the weights,
pretrained from random initialisation, the tokenizer, the data pipeline
and the training and serving engineering, and all training ran on
accelerators located in India. The accelerators themselves are rented
from a foreign cloud provider, so TPU training diversifies India's
training path beyond the GPU stack; it is not hardware independence.
About two thirds of the pretraining text is organic; the rest is
model-generated, mostly public synthetic datasets, and the corpus from
ZenteiQ's own synthetic data pipeline~\cite{ganesan2026gkellmd} is about
2\% of the pretraining tokens of each model
(Section~\ref{sec:data:overview}).
Other dependencies are disclosed where
they arise: the open-weight models
that generated that text and that score
reinforcement-learning rewards
(Sections~\ref{sec:data:synthetic} and~\ref{sec:posttrain}), and the
open-source frameworks used for training and serving.
Section~\ref{sec:sovereignty} examines what sovereignty means at the
point of use, for enterprises and for autonomous systems.

\paragraph{Contributions}
\begin{itemize}
  \item \textbf{Two compact foundation models trained from scratch.}
  \dhir{}~2B (dense) and \dhir{}~5B (mixture of experts), with
  architectures chosen for memory and compute on edge hardware and the
  cost of each choice derived from the configuration
  (Section~\ref{sec:dhir-model}). The model weights are released.
  \item \textbf{A complete TPU training stack, run in India.}
  Pretraining, mid-training, long-context training, supervised
  fine-tuning and reinforcement learning on TPU~v6e in the Mumbai
  region, documented with configuration, efficiency, chip-hours
  (132,368 for \dhir{}~2B and 246,544 for \dhir{}~5B) and the
  engineering problems met and solved (Section~\ref{sec:lineage}).
  \item \textbf{Verifiable provenance.} A checkpoint lineage from random
  initialisation to release, every node identified by a SHA-256 digest,
  with first-step losses that match a random initialisation
  (Section~\ref{sec:lineage}).
  \item \textbf{Indian-language capability at small scale.} Against 24
  open models of 1--7~billion parameters, \dhir{}~2B has the highest
  Indic average among the instruction-tuned models of up to 3~billion
  parameters (52.4, above the 4B-class Qwen3-4B and Phi-4-mini) and ranks
  first on 13 of 15 Indic benchmarks within that class (10 outright,
  3 tied; Section~\ref{sec:results}).
  \item \textbf{Measured on-device deployment.} In the released 4-bit
  format (Q4\_K\_M), \dhir{}~2B is a 1.29~GB file within about 1.5 points
  of BF16 on seven benchmarks (Section~\ref{sec:dhir-quant}), and a 4-bit
  \dhir{}~2B build (\texttt{Q4\_0-imat-pure}) for the Hexagon NPU decodes at 11.3 tokens/s on a Snapdragon 7s
  Gen 4 smartphone, fully offline, with every deployment claim graded by
  evidence tier (Section~\ref{sec:deployment}).
  \item \textbf{Findings, including where the models fall short.}
  Linguistic competence in Indian languages is high while closed-book
  knowledge of Indian subjects is low, and scaling from 2B to 5B helps
  some tasks and not others (Section~\ref{sec:dhir-finding}).
\end{itemize}

\dhir{} is the first release of ZenteiQ's foundation-model programme;
larger models built on the same stack are in development.

The rest of the report is organised as follows.
Section~\ref{sec:dhir-model} describes the two models and the
deployment cost of their design, Section~\ref{sec:tokenizer} the
tokenizer, Section~\ref{sec:data} the training data and
Section~\ref{sec:lineage} the training lineage and infrastructure.
Section~\ref{sec:dhir-eval} sets out the evaluation method,
Section~\ref{sec:results} the results and Section~\ref{sec:deployment}
on-device deployment. Section~\ref{sec:dhir-finding} draws findings,
Section~\ref{sec:safety} covers safety, Section~\ref{sec:sovereignty}
sovereignty at the point of use, and Section~\ref{sec:roadmap}
limitations.
\providecommand{\dhirneg}[1]{{\color{magenta}[NEG]~#1}}

\section{The \dhir{} model family}
\label{sec:dhir-model}

\dhir{} is a family of decoder-only transformer language
models~\cite{vaswani2017attention} built for inference that stays on the
device: industrial sites, network-denied and strategic settings, and
private conversations that should not leave the user's hardware. The
models were sized for devices with 4--16~GiB of memory, from laptops
with integrated graphics to embedded and single-board computers, and to
answer quickly and concisely within that budget. Both were pretrained
from random initialisation, and every stage of their training, from the
first step to the released checkpoints, ran on Google Cloud TPU~v6e in
India (Section~\ref{sec:lineage}).

The first release has two members, which share a tokenizer, a block
design and a training recipe, and differ in how they spend parameters:
\begin{itemize}
    \item \textbf{\dhir{}~2B}, a dense model with 2.03~billion
    parameters (2,030,167,040);
    \item \textbf{\dhir{}~5B}, a mixture-of-experts (MoE) model with
    5.09~billion parameters (5,094,471,168), of which 1.79~billion are
    active for each token.
\end{itemize}
All counts include the input embedding and the output layer and are read
from the released checkpoints; model names give the total count rounded
to the nearest billion. Table~\ref{tab:model-card} is the model card.
Throughout, GB denotes $10^9$ bytes and GiB $2^{30}$ bytes.

\begin{table}[!htbp]
\centering
\caption{Model card. Parameter counts are read from the released
checkpoints; per-token weights and cache sizes are computed from the
configuration at 16-bit precision. Training figures are from
Section~\ref{sec:lineage}. GB is $10^9$ bytes and GiB $2^{30}$ bytes.
Symbols are defined in Section~\ref{sec:dhir-arch}.}
\label{tab:model-card}
\footnotesize
\begin{tabularx}{\linewidth}{@{}Xccc@{}}
\toprule
 & Symbol & \dhir{}~2B & \dhir{}~5B \\
\midrule
\multicolumn{4}{@{}l}{\textit{Parameters}} \\
Total & & 2.03B & 5.09B \\
Input embedding & & 0.27B & 0.34B \\
Output layer & & tied to input embedding & 0.34B \\
Non-embedding & & 1.76B & 4.42B \\
Active per token & & 2.03B & 1.79B \\
Matrix-multiplication weights per token & & 2.03B & 1.46B \\
\midrule
\multicolumn{4}{@{}l}{\textit{Architecture}} \\
Decoder blocks & $L$ & 28 & 28 \\
Hidden size & $d$ & 2,048 & 2,560 \\
Feed-forward network & & dense, SwiGLU & MoE, SwiGLU experts \\
Experts per block / selected & $N_e$ / $K$ & -- & 12 / 2 \\
Routing & & -- & dropless, no shared experts \\
Feed-forward dimension & $d_{\mathrm{ff}}$ & 8,192 & 1,536 per expert \\
Query / key--value heads & $H_q$ / $H_{kv}$ & 16 / 8 & 20 / 5 \\
Head dimension & $d_h$ & 128 & 128 \\
Attention & & global, every block & global, every block \\
Normalisation & & \multicolumn{2}{c}{RMSNorm: pre-norm, QK-norm, final norm} \\
Bias terms & & none & none \\
Position encoding (RoPE base) & $b$ & $10^6$ & $10^7$ \\
\midrule
\multicolumn{4}{@{}l}{\textit{Vocabulary and context}} \\
Tokenizer & & \multicolumn{2}{c}{\dhir{} 131k tokenizer} \\
Vocabulary size & $V$ & 131,072 & 131,072 \\
Context length (served) & $N_{\mathrm{ctx}}$ & 16,384 & 16,384 \\
KV cache per token & $S_{\mathrm{KV}}$ & 114,688 bytes & 71,680 bytes \\
KV cache at $N_{\mathrm{ctx}}$ & $M_{\mathrm{KV}}$ & 1.75~GiB & 1.09~GiB \\
\midrule
\multicolumn{4}{@{}l}{\textit{Training}} \\
Initialisation & & \multicolumn{2}{c}{random} \\
Hardware & & \multicolumn{2}{c}{Google Cloud TPU~v6e, asia-south1 (Mumbai)} \\
Pretraining tokens & & 6.20T & 6.13T \\
TPU~v6e chip-hours, all stages & & 132,368 & 246,544 \\
Production MFU (mid-training) & & 38.0\% & 13.3\% \\
\midrule
\multicolumn{4}{@{}l}{\textit{Release}} \\
Checkpoint & & \multicolumn{2}{c}{instruct (final reinforcement-learning checkpoint)} \\
Instruct, BF16 weights & & 4.06~GB & 10.19~GB \\
8-bit GGUF (Q8\_0), Section~\ref{sec:dhir-quant} & & 2.16~GB & 5.42~GB \\
4-bit GGUF (Q4\_K\_M), Section~\ref{sec:dhir-quant} & & 1.29~GB & 3.36~GB \\
4-bit GGUF (Q4\_0, Hexagon NPU) & & 1.22~GB & 2.96~GB \\
OpenVINO (INT4 / INT8 / FP16) & & 1.2 / 2.0 / 3.9~GB & 2.8 / 4.8 / 9.6~GB \\
Licence (weights) & & \multicolumn{2}{c}{Apache License 2.0} \\
\bottomrule
\end{tabularx}
\end{table}

\subsection{Architecture}
\label{sec:dhir-arch}

Both models stack $L = 28$ identical decoder blocks. They differ only in
hidden size $d$, attention-head counts, the feed-forward network (dense
or MoE), the RoPE base and whether the output layer is tied to the input
embedding (Table~\ref{tab:model-card}).
\begin{itemize}
    \item \textbf{Block.} Pre-normalisation~\cite{xiong2020layernorm}
    with RMSNorm~\cite{zhang2019rmsnorm} ($\epsilon = 10^{-6}$) before
    the attention and feed-forward sub-layers, a residual connection
    around each, and a final RMSNorm before the output layer. No linear
    map has a bias term.
    \item \textbf{Attention.} Causal grouped-query attention
    (GQA)~\cite{ainslie2023gqa} with head dimension $d_h = 128$, using
    $(H_q, H_{kv}) = (16, 8)$ query and key--value heads in \dhir{}~2B
    and $(20, 5)$ in \dhir{}~5B. Queries and keys are normalised with
    QK-norm~\cite{dehghani2023vit22b,henry2020qknorm}, with one learned
    RMSNorm gain of length $d_h$ for queries and one for keys in each
    block, shared across heads, and then rotated with rotary position
    embeddings (RoPE)~\cite{su2024roformer} over all $d_h$ dimensions,
    with base $b = 10^6$ in \dhir{}~2B and $10^7$ in \dhir{}~5B. Every
    block attends over the full context; neither model has
    sliding-window layers.
  \item \textbf{Feed-forward network.} \dhir{}~2B has one SwiGLU
    network~\cite{shazeer2020glu} per block with intermediate dimension
    $d_{\mathrm{ff}} = 8{,}192$. In \dhir{}~5B, each block instead has
    $N_e = 12$ SwiGLU experts of intermediate dimension
    $d_{\mathrm{ff}} = 1{,}536$ and a learned linear router that sends
    each token to the $K = 2$ highest-scoring experts. Routing is
    dropless: no token is discarded for exceeding an expert's capacity,
    because the experts are computed with grouped matrix multiplications
    over variable-sized token groups (Section~\ref{sec:infra}). There
    are no shared, always-active experts.
    The router applies softmax to expert scores and selects the top-$K$ experts ($K=2$) for each token, renormalising their routing weights to sum to one.
    Training adds no router $z$-loss and no auxiliary load-balancing loss (Section~\ref{sec:pretrain}).
    \item \textbf{Embeddings and output layer.} Both models use the
    \dhir{} 131k tokenizer, with vocabulary $V = 131{,}072$
    (Section~\ref{sec:tokenizer}). The embedding lookup is unscaled.
    \dhir{}~2B ties the output layer to the input
    embedding~\cite{press2017tying}; \dhir{}~5B keeps them separate
    (Section~\ref{sec:dhir-rationale}).
\end{itemize}
Initialisation, numerical precision and the stability measures used in
training are described in Section~\ref{sec:pretrain}.

\subsection{Vocabulary and context length}
\label{sec:dhir-context}

Both models use the \dhir{} 131k tokenizer, built in-house for English,
code and ten Indian languages; its $V$ entries include 1,080 special
tokens. Section~\ref{sec:tokenizer} describes how it was built and
measures its efficiency. We write $N_{\mathrm{ctx}}$ for the context
length, the maximum number of tokens, prompt and output together, that
a model processes in one sequence.

The context was extended in stages. Pretraining used sequences of 8,192
tokens (2,048 in the initial pretraining of \dhir{}~5B); mid-training
extended this to 16,384 tokens (Section~\ref{sec:midtrain}), and
supervised fine-tuning and reinforcement learning kept 16,384. Both
models are served with $N_{\mathrm{ctx}} = 16{,}384$ and unscaled RoPE,
and retrieval accuracy is reported up to that length
(Section~\ref{sec:res-tools}). For \dhir{}~2B,
YaRN~\cite{peng2024yarn} can extend the context to 32,768 tokens at
inference by changing only the RoPE configuration; the weight files are
unchanged. We have checked that the extended configuration reproduces a
reference implementation numerically (Section~\ref{sec:yarn}), but have
not evaluated task quality beyond 16,384 tokens, so the extension is an
option rather than the served default, and we make no capability claim
for it.

\subsection{Design rationale: deployment cost}
\label{sec:dhir-rationale}

Each choice in Section~\ref{sec:dhir-arch} trades memory or compute on
the devices the models were sized for. Figures in this subsection are
computed from the configuration at 16-bit precision unless stated
otherwise; measured memory and speed are in
Section~\ref{sec:deployment}.

\paragraph{Key--value heads set cache memory at long context}
During generation, the keys and values of every earlier position are
kept in a key--value (KV) cache. With $n_{\mathrm{bytes}}$ bytes per
stored value ($n_{\mathrm{bytes}} = 2$ at 16-bit precision), each token
adds one key and one value vector per key--value head in each of the $L$
blocks, so the cache grows by
\begin{equation}
  S_{\mathrm{KV}} = 2\,L\,H_{kv}\,d_h\,n_{\mathrm{bytes}}
  \label{eq:kv-per-token}
\end{equation}
bytes per token, where the factor 2 counts keys and values. A sequence
of $N_{\mathrm{ctx}}$ tokens occupies
$M_{\mathrm{KV}} = N_{\mathrm{ctx}}\,S_{\mathrm{KV}}$ bytes: 114,688
bytes per token and 1.75~GiB at $N_{\mathrm{ctx}} = 16{,}384$ for
\dhir{}~2B, and 71,680 bytes and 1.09~GiB for \dhir{}~5B. The larger
model has the smaller cache because it has fewer key--value heads.
Without grouping ($H_{kv} = H_q$), each cache would grow by the factor
$H_q/H_{kv}$: two for \dhir{}~2B and four for \dhir{}~5B. On small
devices the cache, not the weights, is what limits long context: at
16,384 tokens the cache of \dhir{}~2B (1.75~GiB) exceeds its 4-bit
weights (1.20~GiB) (Section~\ref{sec:deployment:memory}).

\paragraph{Global attention in every block}
A common way to cut attention cost is to interleave global layers with
sliding-window layers, in which each position attends only to the
previous $N_{\mathrm{win}}$ positions. A window makes a layer's
attention computation grow with $N_{\mathrm{ctx}} N_{\mathrm{win}}$
rather than $N_{\mathrm{ctx}}^2$, and at inference the layer caches at
most $N_{\mathrm{win}}$ positions; both savings matter only once
$N_{\mathrm{ctx}} \gg N_{\mathrm{win}}$. At the served context of
16,384 tokens, grouped-query attention already bounds the cache
(Eq.~\eqref{eq:kv-per-token}), so both models use global attention in
every block. Interleaved windows remain a candidate for reducing cache
memory in later models, to be evaluated for quality as well as memory.
Global attention also keeps one attention pattern in every block,
avoiding the added complexity of interleaving global and
sliding-window layers.

\paragraph{Tied embeddings reduce weight memory}
The input embedding holds $V d$ parameters: 0.27B for \dhir{}~2B
(0.50~GiB at 16-bit) and 0.34B for \dhir{}~5B (0.63~GiB). Tying the
output layer to it stores the matrix once instead of twice; a separate
output layer would add 0.27B parameters to \dhir{}~2B, 13\% of its
total. A separate output layer adds 0.34B
parameters (0.63~GiB) to \dhir{}~5B: 6.6\% of its total but 18.7\% of
its active parameters, since the output layer is used for every token.
\dhir{}~5B keeps separate input-embedding and output-projection
matrices, so that each can learn its own representation, one for
encoding tokens and one for predicting the next token; the two models
trade parameter efficiency against this flexibility. Tying saves memory, not compute: the
output layer is evaluated for every generated token either way.

\paragraph{Vocabulary size trades sequence length against output-layer cost}
A larger vocabulary encodes the same text in fewer tokens, and each
token saved is one decoding step and $S_{\mathrm{KV}}$ bytes of cache
fewer (Eq.~\eqref{eq:kv-per-token}); Section~\ref{sec:tokenizer}
measures how many tokens the \dhir{} tokenizer needs for the same text.
The cost grows with $V$. The embedding and output matrices each hold
$V d$ parameters, and at $V = 131{,}072$ they account for 13\% of the
parameters of both models (one shared matrix in \dhir{}~2B, two in
\dhir{}~5B). Their compute cost is uneven: the input embedding is a
table lookup and costs almost nothing, whereas the output layer costs
about $2Vd$ floating-point operations per generated token. That is 13\%
of the per-token matrix-multiplication operations of \dhir{}~2B and 23\%
of \dhir{}~5B, excluding attention scores. The share is larger in
\dhir{}~5B because routing each token to two of twelve experts keeps the
rest of its per-token computation small.

\paragraph{Sparse experts trade memory for compute}
\dhir{}~5B must hold all 5.09B parameters in memory, 2.5 times as many
as \dhir{}~2B, but each token passes through only two experts per block.
Excluding the input embedding lookup, a token uses 1.46B weights in
\dhir{}~5B against 2.03B in \dhir{}~2B, so \dhir{}~5B needs about 28\%
fewer matrix-multiplication operations per token. Where single-stream
decoding is limited by memory bandwidth, as on most small devices, the
same ratio applies to the weight bytes read per generated token
(excluding cache reads). The measurements of
Section~\ref{sec:deployment:matrix} bear this out: in single-stream
decoding, \dhir{}~5B is faster than \dhir{}~2B in ten of the eleven
comparable single-stream device and format pairs measured, for example 39.9 against 34.1 tokens/s
in 4-bit Q4\_0 form on an NVIDIA Jetson Orin NX. In batched decoding,
different tokens select different experts, so more of the weights of
\dhir{}~5B are read at each step and the advantage shrinks; at a batch
of eight on the same device, the two models decode at the same rate in
4-bit form (150.5 and 150.3 tokens/s) and \dhir{}~5B is slower in 8-bit
and 16-bit form.

\subsection{Roles of the two models}
\label{sec:dhir-roles}

The two models serve two device constraints. \dhir{}~2B is the model for
devices where memory capacity binds: in the released 4-bit format
(Q4\_K\_M) it needs 1.61~GiB at a 2,048-token context, within a device
with 4~GiB of memory, and 3.14~GiB at the full 16,384 tokens, against
3.49 and 4.44~GiB for \dhir{}~5B (Section~\ref{sec:deployment:memory}). \dhir{}~5B is the
model for devices that can hold 2.5 times the weights and benefit from
about 28\% fewer operations per token, which in single-stream use makes
it the faster of the two (e.g., 39.9 against 34.1 tokens/s in 4 bits on
an NVIDIA Jetson Orin NX).

Their measured strengths also differ by task: Section~\ref{sec:results}
reports every score with its checkpoint.

\subsection{Released variants}
\label{sec:dhir-release}

\dhir{}~2B and \dhir{}~5B are released as full model weights in BF16
as quantised GGUF files (Section~\ref{sec:dhir-quant}) and as OpenVINO
builds (INT4, INT8 and FP16) for Intel hardware, under the Apache
License~2.0.
Each model is released as an instruction-tuned checkpoint, the final
checkpoint of reinforcement learning (Section~\ref{sec:posttrain}).
Weights are stored in bfloat16 (BF16), a 16-bit floating-point format
with the exponent range of 32-bit floats, as sharded safetensors files
together with the model configuration, tokenizer and chat template. The
BF16 weights take 4.06~GB (\dhir{}~2B) and 10.19~GB (\dhir{}~5B); with
tokenizer and configuration files, the release directories take 4.07~GB
and 10.20~GB. A SHA-256 digest is recorded for every released file, and
loading requirements are given in Section~\ref{sec:eval-repro}.

\subsection{Quantised models}
\label{sec:dhir-quant}

To run \dhir{} on laptops, mobiles and edge devices without a
data-centre GPU, we release both models in GGUF, the format used by
llama.cpp~\cite{gerganov2023llamacpp}, in three quantised formats. All three are
produced from the BF16 release weights with llama.cpp, which we
extended with native support for the \dhir{} architecture.

\begin{itemize}
\item \textbf{Q8\_0 (8-bit):} each block of 32 weights is stored as
8-bit integers with one shared scale (8.5 bits per weight). \dhir{}~2B
takes 2.16~GB and \dhir{}~5B 5.42~GB, about half their BF16 size.
\item \textbf{Q4\_K\_M (4-bit):} a mixed 4-bit scheme. Most weights are
stored in 4-bit blocks with 6-bit scales; the output layer and about
half of the attention-value and feed-forward output projections are
kept at 6 bits. Rounding is guided by an importance matrix computed from
\dhir{}'s own activations on multilingual text, so the weights that
matter most to the model's outputs are preserved most accurately.
\dhir{}~2B takes 1.29~GB and \dhir{}~5B 3.36~GB, about a third of BF16.

\item \textbf{Q4\_0 (4-bit, for the Hexagon NPU):}
Most weight matrices use 4-bit quantisation with an
importance matrix. The standard builds retain a
6-bit token embedding for \dhir{}~2B and a Q6\_K
untied output projection for \dhir{}~5B.
The separate Q4\_0-imat-pure build is used for
Snapdragon Hexagon NPU deployment.
\dhir{}~2B takes 1.22 GB and \dhir{}~5B 2.96 GB.

\end{itemize}

We measured each format against BF16 in the same engine. Over 1.53
million tokens in 15 test sets (FLORES in 11 languages, WikiText-2,
code, mathematics and the model's own generations), Q8\_0 picks the
same next token as BF16 98.0\% of the time for \dhir{}~2B and 97.7\% for
\dhir{}~5B (mean KL divergence 0.0013 and 0.0030); Q4\_K\_M does so
about 91\% of the time for both models. Of the 4-bit schemes we
evaluated, Q4\_K\_M with an importance matrix was the closest to BF16 on
all 15 sets, for both models.

On benchmarks, Q8\_0 is within one point of BF16 on every task. Q4\_K\_M
is within about 1.5 points on MMLU, ARC, Belebele in 11 languages,
GSM8K, HumanEval+, IFEval and IndicGenBench translation; \dhir{}~5B
scores 52.7 on MMLU at both BF16 and 4 bits in llama.cpp (52.1 under
the protocol of Section~\ref{sec:dhir-eval}). The exception is
multi-step arithmetic in Bengali and Telugu on \dhir{}~5B (MGSM 48.4
$\to$ 35.2 and 41.6 $\to$ 34.4), for which we recommend the 8-bit
model. For long contexts, an 8-bit key--value cache halves context memory with no measurable change in output.


\section{Tokenizer}
\label{sec:tokenizer}

\dhir{}~2B and \dhir{}~5B share the same tokenizer, the \dhir{} 131k
tokenizer, built by ZenteiQ for this model family on a corpus planned
for it. This section explains the design (Section~\ref{sec:tok-design}),
the corpus and training (Sections~\ref{sec:tok-corpus}
and~\ref{sec:tok-vocab}), the choice of vocabulary size
(Section~\ref{sec:tok-size}), and the measured efficiency and the
properties of the released file (Section~\ref{sec:tok-eff}).
\ref{app:tokenizer} documents the corpus and training in full and gives
the complete comparison.

\subsection{Design}
\label{sec:tok-design}

Most open models build their tokenizer in one of two ways. Llama~2 and
Gemma use the SentencePiece library, which learns subword units from raw
text with BPE or unigram training and can fall back to bytes for
characters outside its vocabulary. Llama~3 and Qwen use byte-level BPE:
training starts from the 256 possible byte values and repeatedly merges
the most frequent adjacent pair, so any byte sequence can be represented
without an unknown-token symbol. In both, a pre-tokenizer first splits
the text into words and other segments, and merges never cross these
boundaries, so no token spans more than one word.

SuperBPE~\cite{liu2025superbpe} removes this limit with a second
training phase. Phase~1 is ordinary byte-level BPE within words. When
the vocabulary reaches a chosen size, the \emph{transition point},
training continues without word boundaries (Phase~2), and the remaining
merges can join frequent word sequences into single tokens. With a 200k
vocabulary, trained and evaluated on its authors' corpora, SuperBPE
needed up to 33\% fewer tokens than BPE~\cite{liu2025superbpe}.

We chose byte-level SuperBPE for two reasons. First, byte-level
encoding can in principle represent every script used in India, and any
other input, without an unknown token; Section~\ref{sec:tok-audit}
reports where the released file falls short of this. Second, multi-word
tokens shorten English, mathematics and \LaTeX{}, which make up most of
the corpus.

The two phases place different demands on the data. Phase~1 must see
every target script often enough to learn its subwords, so each
language needs a guaranteed minimum share. Phase~2 learns from whichever
multi-word sequences are frequent in the text it reads, so that mix
decides which domains and languages receive multi-word tokens. The
corpus was built to fixed byte budgets per source and per language;
Phase~2's mix was not set directly but followed from its line-length
limit (Section~\ref{sec:tok-corpus}).

\subsection{Training corpus}
\label{sec:tok-corpus}

The tokenizer was trained on its own corpus, separate from the models'
training data (Section~\ref{sec:data}): 26.18~GB of uncompressed text in
11,538,694 documents. By bytes it is 16.8\% English, 34.3\% mathematics
and \LaTeX{}, 2.1\% scientific text, 11.0\% code in seven languages
(Python, C++, Fortran, Rust, JavaScript, HTML and Shell), 29.0\% text in
twelve Indian languages, namely the ten Indic languages of
Section~\ref{sec:data:overview} with Nepali and Urdu, and 6.7\% text in
ten other languages: Russian, French, German, Chinese, Japanese and
Korean, and the neighbouring languages Pashto, Dari, Burmese and
Sinhala (Table~\ref{tab:tok-corpus}).

The Indian-language text comes from Sangraha~\cite{khan2024indicllmsuite}
and was kept only where at least 60\% of a document's letters are in the
language's script, so romanised Indian text is largely absent; Assamese,
Sanskrit and the other scheduled languages are not included. Phase~1
reads nearly all of this text. Phase~2 reads only documents of up to
1,000 characters, which are more common in Indian and other languages,
so its mix has a larger share of Indian scripts and a smaller share of
Latin script than Phase~1's (Table~\ref{tab:tok-phases}).

\subsection{Training and vocabulary}
\label{sec:tok-vocab}

Phase~1 builds the first 90,000 entries, including the 1,080 special
and 314 fixed entries, under a script-aware pre-tokenizer that, among
other rules, isolates each ASCII digit. Phase~2 continues without the
pre-tokenizer and adds 41,072 entries, which may cross the boundaries
Phase~1 kept: between words, or between a word and punctuation, digits
or another script. It also joins digits into multi-digit tokens.

The 1,080 special entries are 56 named tokens and 1,024 reserved slots
(\ref{app:tok-training}). The named tokens are 31 for chat, tool calls,
fill-in-the-middle and reasoning (\texttt{<think>}, \texttt{</think>}
and \texttt{<|nothink|>}) and 25 language tags. The vocabulary was
designed for more uses than the released models cover: the reasoning
tokens \texttt{<think>} and \texttt{</think>}, the language tags and the
reserved slots are included for later use, and no training stage was
built around them. Of the reasoning tokens, only \texttt{<|nothink|>},
which opens every assistant turn, is used in post-training; the models
have no reasoning mode (Section~\ref{sec:posttrain}).
\subsection{Vocabulary size}
\label{sec:tok-size}

The vocabulary has 131,072 ($2^{17}$) entries. A larger vocabulary
could shorten text further but would enlarge the embedding and output
layers, which at this size already hold 13\% of the parameters of each
model; the output layer accounts for 13\% (\dhir{}~2B) and 23\%
(\dhir{}~5B) of the per-token matrix-multiplication operations
(Section~\ref{sec:dhir-rationale}).

\begin{figure}[!htbp]
\centering
\includegraphics{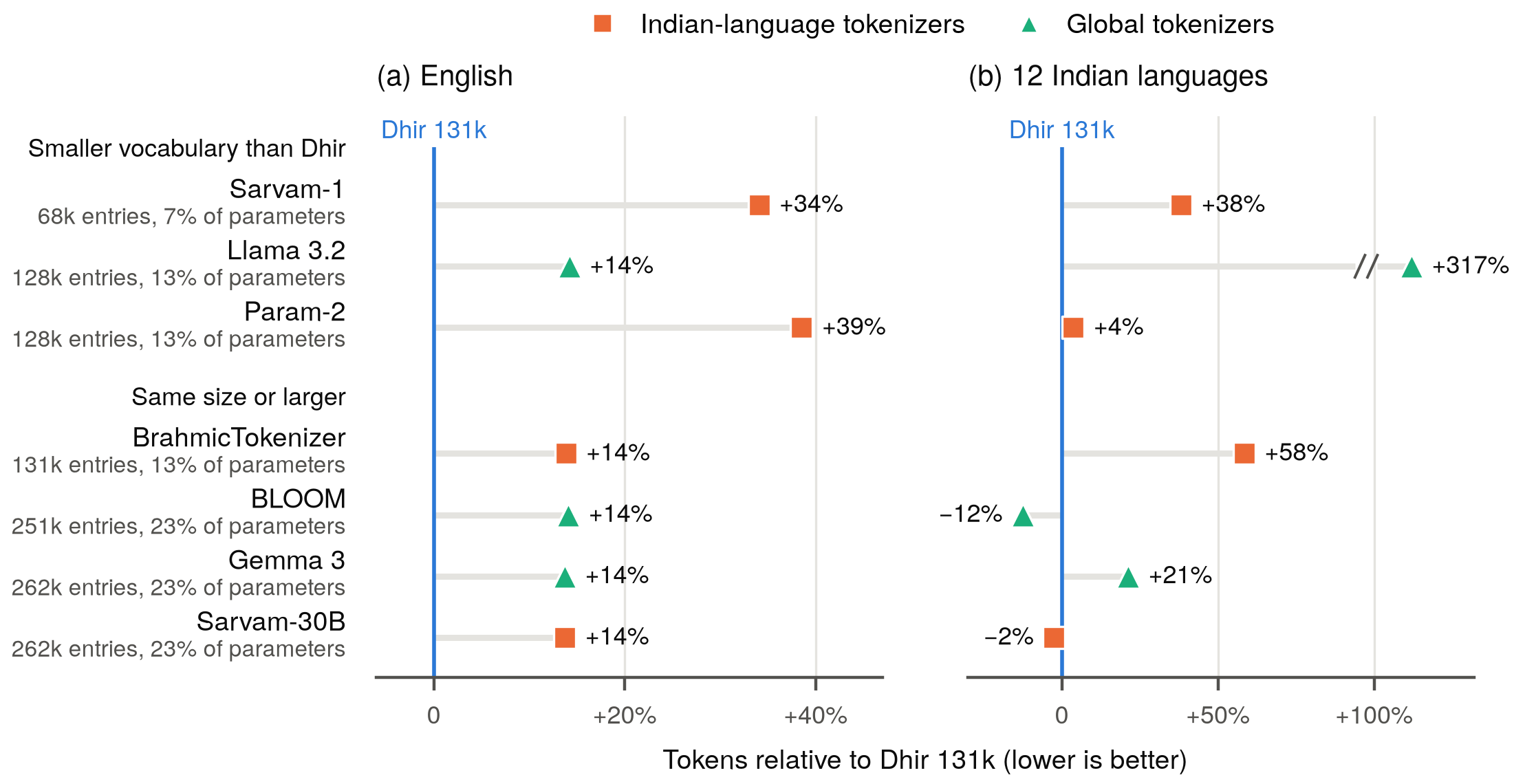}
\caption{Tokens needed by seven other tokenizers relative to the \dhir{}
131k tokenizer (blue line; lower is better) on (a)~English and (b)~the
twelve Indian languages of its corpus; squares mark Indian-language
tokenizers and triangles global ones. Rows are ordered by vocabulary
size, given under each name with the share of parameters it would take
in a model of \dhir{}~2B's shape (hidden size 2,048, tied embeddings).
Llama~3.2's Indian-language value is drawn past an axis break (//).}
\label{fig:tok-vocabcost}
\end{figure}

Figure~\ref{fig:tok-vocabcost} gives each tokenizer's tokens relative
to the \dhir{} 131k tokenizer, with the tokenizers ordered by vocabulary
size and the share of parameters that vocabulary would take in a model
of \dhir{}~2B's shape. None of the compared tokenizers with a smaller
vocabulary needs fewer tokens than the \dhir{} 131k tokenizer on English
or on the twelve Indian languages; on code, three do
(Table~\ref{tab:tok-eff-full}). Below, the figure in parentheses is this
parameter share (\dhir{}: 13\%). On English, the tokenizers of
Llama~3.2 (13\%) and Gemma~3 (23\%) both need 14\% more tokens than
\dhir{}'s: Llama~3.2's at the same parameter cost, Gemma~3's at a higher
one. On the twelve Indian languages of the corpus, Sarvam-1's tokenizer
(7\%) needs 38\% more tokens, Gemma~3's 21\% more and Llama~3.2's more
than four times as many (317\% more). Only the tokenizers of BLOOM and
Sarvam-30B need fewer tokens on these languages, and both have
vocabularies about twice the size of \dhir{}'s.

Within this budget, SuperBPE's gain is concentrated in English and
technical text. An ordinary byte-level BPE tokenizer trained to the
same 131,072 entries on the same corpus with the same code, that is,
Phase~1 only, needs 17.5\% more tokens than the \dhir{} 131k tokenizer
on English and 42.4\% more on MATH, but 2.6\% fewer on the twelve
Indian languages: ordinary BPE spends more of its last 41,072 entries on
Indian-script subwords, whereas most of the \dhir{} tokenizer's
multi-word entries are English and technical (\ref{app:tok-training}).
The transition point matters little: across six points from 75k to 100k
entries the cost changes by only 0.23\%. We chose 90k after this sweep
as the lowest of the six, although 85k is within 0.02\%, too close to
separate (\ref{app:tok-sweep}).

\subsection{Measured efficiency}
\label{sec:tok-eff}
\label{sec:tok-audit}

\paragraph{Method}
We report tokens per 1,000 bytes of identical text, a measure that
depends neither on word segmentation nor on which tokenizers are
compared. We compare the \dhir{} 131k tokenizer with 19 other
tokenizers, with vocabularies of 49k to 262k entries: those of open
models of similar size and of Indian-language models, and two widely
used references, BLOOM's and OpenAI's o200k\_base. Together they are
used by 25 released models; BrahmicTokenizer-131K is released without a
model. Fertility, the tokens per word that reports on Indian-language
tokenizers usually give, is in Table~\ref{tab:tok-fert}.

The main comparison (Table~\ref{tab:tok-eff}) covers the tokenizers
with 125k to 131k entries, within 5\% of \dhir{}'s size: those of
LFM2.5~\cite{liquid2026lfm25}, Llama~3.2~\cite{meta2024llama32} and
SmolLM3~\cite{bakouch2025smollm3}, Param-2~\cite{bharatgen2026param2},
Mistral NeMo~\cite{mistral2024nemo}, Sarvam-M~\cite{sarvam2025sarvamm}
and Krutrim-2~\cite{krutrim2025krutrim2}, and
BrahmicTokenizer-131K~\cite{shravan2026brahmic}. It adds
Sarvam-30B~\cite{sarvam2026sarvam30b}, an Indian mixture-of-experts
model with about 2.4B active parameters, close to \dhir{}~5B's 1.79B.
The set is chosen by vocabulary size and model class, not by result.

FLORES-200~\cite{nllb2022} covers 19 of the 22 scheduled languages, so
the Indian-language columns use IN22-Gen~\cite{gala2023indictrans2},
which covers all 22. The arXiv abstracts and \LaTeX{} sources are held
out by construction: they were submitted after the tokenizer was
trained. The code files other than Fortran come from The
Heap~\cite{katzy2025heap}, which excludes files with an exact or near
duplicate in the public Stack collections~\cite{lozhkov2024starcoder2},
the source of all code in the tokenizer corpus. A scan of word 13-grams
against the tokenizer corpus finds little overlap for the other
columns: MATH, GSM8K, PubMed and the English sentences share on average
at most 1.4\% of their 13-grams with it, against 0.0\% for the arXiv
abstracts; the code files share up to 15\% (\ref{app:tok-checks}). The
English and technical columns cover the kinds of text that make up most
of the \dhir{} tokenizer's corpus (Section~\ref{sec:tok-corpus}), so
they measure in part how well each tokenizer fits the text it was built
for; the gap between the twelve Indian languages in the corpus and the
ten outside it shows how large this effect can be.

A percentage difference between two tokenizers compares their total
tokens on the same text, which is the ratio of their values in
Table~\ref{tab:tok-eff}; a group of languages is compared on its pooled
tokens, never through a mean of per-language ratios. Intervals are 95\%
paired bootstrap intervals over items. Tokens per byte compares
tokenizers on the same text, not languages with each other: the same
IN22-Gen sentences take 2.65 times as many UTF-8 bytes in the twelve
corpus languages as in English~\cite{arnett2024bit}. Across languages we
use the token premium, the tokens needed for parallel sentences relative
to English~\cite{petrov2023unfairness}: 1.71 for the \dhir{} 131k
tokenizer over the twelve corpus languages (\ref{app:tok-comparison}).
We do not use bits per byte (Eq.~\eqref{eq:bpb}) as evidence of
tokenizer efficiency: it equals the loss per token multiplied by tokens
per byte, so it measures the model and the tokenizer together.

Table~\ref{tab:tok-eff-full} gives all 19 tokenizers and
Figure~\ref{fig:tok-lang} every scheduled language
(\ref{app:tok-comparison}). The token counts, ratios and comparison
figures in this section are generated from the result files of version
1.0.0 of our open-source evaluation toolkit, BrahmAI Tokenizer
Eval~\cite{zenteiq2026tokenizereval}.
The result tables are in the \texttt{benchmark\_results/dhir-report}
folder of its repository.

\begin{table}[!htbp]
\centering
\footnotesize
\caption{Tokens per 1,000 bytes on identical text (lower is fewer
tokens; bold is lowest in the column among the rows shown). English:
FLORES-200 and IN22-Gen; Sci.: PubMed and arXiv abstracts; \LaTeX{}:
arXiv source; Ind.-12: the twelve scheduled languages in the tokenizer
corpus; Ind.-10: the other ten; Foreign: German, French, Russian,
Chinese, Japanese and Korean (FLORES-200). Rows: the tokenizers with
125k--131k entries and Sarvam-30B (Section~\ref{sec:tok-eff}); a row
naming several models covers models that share one tokenizer
(\ref{app:tok-comparison}). All 19 tokenizers are compared in
Table~\ref{tab:tok-eff-full}.}
\label{tab:tok-eff}
\setlength{\tabcolsep}{2.5pt}
\resizebox{\textwidth}{!}{%
\begin{tabular}{@{}lr*{9}{r}@{}}
\toprule
 & & \multicolumn{6}{c}{English and technical text} & \multicolumn{3}{c}{Other languages} \\
\cmidrule(lr){3-8}\cmidrule(l){9-11}
Tokenizer & Vocab. & English & Sci. & \LaTeX{} & MATH & GSM8K & Code & Ind.-12 & Ind.-10 & Foreign \\
\midrule
\dhir{} 131k (this work)          & 131k & \textbf{184} & \textbf{187} & \textbf{218} & \textbf{293} & \textbf{271} & 281          & 121          & 350          & 233          \\
\midrule
LFM2.5                            & 125k & 213          & 207          & 274          & 364          & 307          & 271          & 232          & 391          & \textbf{223} \\
Llama 3.2, SmolLM3                & 128k & 210          & 209          & 299          & 382          & 303          & \textbf{247} & 506          & 416          & 240          \\
Param-2                           & 128k & 255          & 246          & 316          & 409          & 375          & 292          & 126          & 177          & 360          \\
Mistral NeMo, Sarvam-M, Krutrim-2 & 131k & 216          & 212          & 285          & 386          & 351          & 270          & 258          & 373          & 227          \\
BrahmicTokenizer-131K             & 131k & 209          & 209          & 301          & 390          & 302          & 252          & 192          & 391          & 588          \\
Sarvam-30B, -105B                 & 262k & 209          & 208          & 298          & 397          & 351          & 302          & \textbf{118} & \textbf{159} & 405          \\
\bottomrule
\end{tabular}}
\end{table}

\paragraph{Results}
Among the 19 tokenizers, the \dhir{} 131k tokenizer uses the fewest
tokens per byte on English, scientific prose, arXiv \LaTeX{} source,
MATH and GSM8K, each with a paired interval that excludes equality; its
smallest margin is on GSM8K, 1.5\% over BLOOM's tokenizer. On the twelve
scheduled languages in its corpus it uses the fewest among tokenizers of
up to 200k entries (Section~\ref{sec:tok-size}). Per language, it uses
fewer tokens than four of the six other tokenizers of
Table~\ref{tab:tok-eff} in all twelve, than Param-2's in eight and than
Sarvam-30B's in six. On code it needs more tokens than four of the six,
13.9\% more than Llama~3.2's. At the same size of 131,072 entries,
BrahmicTokenizer-131K, an Indian-language tokenizer, needs 58.5\% more
tokens than the \dhir{} 131k tokenizer on the twelve corpus languages,
13.8\% more on English and 32.8\% more on MATH, and more in 21 of the
22 scheduled languages, but 10.4\% fewer on code.
\ref{app:tok-individual} compares individual tokenizers in more detail.

\paragraph{Hosted tokenizers}
Hosted language-model services commonly bill by tokens processed and
generated. o200k\_base, which OpenAI's tiktoken library maps to GPT-4o,
GPT-4.1, o3 and GPT-5~\cite{openai2026tiktoken}, needs 1.39 times as
many tokens as the \dhir{} 131k tokenizer for the same Tamil sentences
(interval 1.38--1.39), 1.30 for Kannada, 1.25 for Hindi, 1.40 over the
twelve corpus languages (interval 1.39--1.41) and 1.11 for the same
English IN22-Gen sentences. These are token counts, not prices: each
provider charges by its own tokenizer, model and pricing rules
(Section~\ref{sec:sovereignty}).

\paragraph{Properties of the released file}
\dhir{}~2B and \dhir{}~5B were trained with the released tokenizer file,
so its behaviour is fixed for these models. Some characters outside the
\dhir{} language set are lost silently when encoded (\ref{app:tok-bytes}
gives the cause; Section~\ref{sec:limits} what users see).
Table~\ref{tab:tok-audit} lists further measured properties: numbers, 
normalisation, special-token strings typed as plain text, overlap with 
the tokenizer corpus and speed.
\providecommand{\dhirneg}[1]{{\color{magenta}[NEG]~#1}}
\section{Training data}
\label{sec:data}
\providecommand{\pendingname}[1]{\textcolor{orange}{[#1]}}

This section describes the data of every training stage. It defines
the stages, data domains and token accounting
(Section~\ref{sec:data:overview}), gives the data of pretraining
(Section~\ref{sec:data:pretrain}), mid-training
(Section~\ref{sec:data:midtrain}) and post-training
(Section~\ref{sec:data:posttrain}), examines the Indic
(Section~\ref{sec:data:indic}) and synthetic
(Section~\ref{sec:data:synthetic}) data, explains how the mixtures were
designed and monitored (Section~\ref{sec:data:design}), and reports
deduplication and filtering (Section~\ref{sec:data:dedup}).

\subsection{Stages, domains and token accounting}
\label{sec:data:overview}

Both models were trained on text only. \dhir{}~2B was pretrained in two data phases, P1 and P2. \dhir{}~5B was
pretrained in an initial stage, Init, followed by continued pretraining
in three phases, CPT-A, CPT-B and CPT-C. Both models then passed through
the same two mid-training stages, M1 and M2, and a long-context stage,
LC, before supervised fine-tuning (SFT) and reinforcement learning (RL)
(Section~\ref{sec:lineage}). Pretraining uses sequences of 8,192 tokens
(2,048 in Init), and mid-training extends the context to 16,384 tokens
(Section~\ref{sec:dhir-context}).

\begin{figure}[t]
\centering
\includegraphics{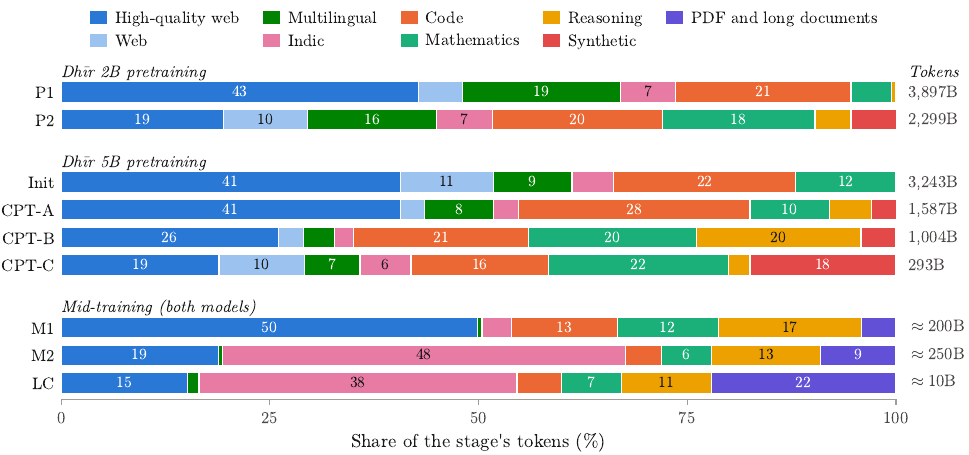}
\caption{Data mixture by domain for every pretraining and mid-training
stage of \dhir{}~2B and \dhir{}~5B, as a share of each stage's tokens
(Tables~\ref{tab:data:pretrain-kind} and~\ref{tab:data:midtrain}).
Shares of 6\% or more are printed in the bars, rounded to whole per
cent; the column on the right gives each stage's token total
(Table~\ref{tab:data:stages}). M1 shows the \dhir{}~2B mixture; the
\dhir{}~5B shares differ by at most 1.4 points per domain.}
\label{fig:data:mixture}
\end{figure}

We group the data into nine domains: high-quality web text
(quality-filtered, educational and encyclopaedic web text); general web
text; code; mathematics; reasoning (reasoning traces, instructions,
question answering and other task data); Indic text; multilingual text
in other languages; PDF and long documents; and the ZenteiQ synthetic
corpus. Public synthetic sets are counted under their content domain.
Throughout the paper, \emph{Indic} means the ten Indian languages Hindi,
Bengali, Tamil, Telugu, Marathi, Gujarati, Kannada, Malayalam, Punjabi
and Odia. Our accounting tracks only these ten languages: Urdu and
Assamese text, which Indic web sources also contain, is counted as
multilingual, a domain that comprises all text that is neither English
nor Indic, chiefly Russian, Chinese, German, Japanese and French from
the multilingual web sources (Section~\ref{sec:data:indic}). The
synthetic corpus is counted as its own domain, including its Indic part,
so the Indic domain covers non-synthetic text only. English text inside
multilingual sources is counted as general web text.
Tables~\ref{tab:data:pretrain-kind} and~\ref{tab:data:midtrain} use
these nine domains. Table~\ref{tab:data:categories} describes each
domain and the stages that use it, Table~\ref{tab:data:stages} gives the
token total of every stage, and Figure~\ref{fig:data:mixture} shows the
mixture of every pretraining and mid-training stage.

Read from top to bottom, Figure~\ref{fig:data:mixture} shows the same
curriculum in both models. The first stage of each, P1 and Init, is
web-led: high-quality and general web text together make up 48.1\% and
51.8\% of its tokens, and code about a fifth. The later pretraining
phases move weight from web text to mathematics, reasoning and
synthetic text: mathematics rises to 18.3\% in P2 and to 20.1\% and
21.5\% in CPT-B and CPT-C, reasoning data peaks at 19.7\% in CPT-B, and
the ZenteiQ synthetic corpus reaches 17.5\% in the CPT-C anneal.
Mid-training changes the mixture again. M1 is half high-quality
knowledge text (49.9\%) with 17.2\% task-style reasoning data; M2 is
Indic-led, with Indic text at 48.3\% of its tokens, against at most
6.7\% in any pretraining phase; and LC keeps Indic text at 38.1\% while
raising PDF and long documents to 22.1\%, the long inputs of its
16,384-token sequences. General web text and the synthetic corpus,
used only in pretraining, are absent from all three mid-training
stages.

\paragraph{Token accounting}
All token counts in this paper are measured with the \dhir{}~131k
tokenizer (Section~\ref{sec:tokenizer}); B and T denote $10^9$ and
$10^{12}$ tokens, respectively. Unless a table states otherwise, a count is the number of
non-padding tokens the model was trained on, summed from the counts
logged at every training step; we write $D$ for this total in a stage.
Documents are packed into fixed-length sequences, and a document longer
than one sequence is split across sequences; only the initial
pretraining of \dhir{}~5B instead truncated documents at its sequence
length of 2,048 tokens (Section~\ref{sec:infra}). Some positions hold
padding, and $D$ is
1--5\% below the nominal count, defined as steps $\times$ sequences per
batch $\times$ sequence length. Tables that report nominal counts say
so. To attribute a stage's tokens to sources, we use the data loader's
record of the number of documents $N^{\mathrm{doc}}_i$ drawn from each
source $i$, together with the source's mean document length
$\bar{m}_i$ in tokens. For pretraining sources, $\bar{m}_i$ is estimated
by tokenising up to 1,000 documents from every data subdirectory, about
0.01\% of all documents; for mid-training sources, by tokenising every
25th document. The reconstructed total,
$\hat{D} = \sum_i N^{\mathrm{doc}}_i \bar{m}_i$, lies between $0.987\,D$ and $1.028\,D$ in every stage.
Mid-training totals are the exception: Table~\ref{tab:data:stages}
gives them as rounded planned budgets.
Post-training counts distinguish tokens processed from supervised
tokens, which carry the loss (Section~\ref{sec:data:posttrain}).

\begin{table}[t]
\centering
\small
\caption{The nine data domains and the stages that use them.
P = pretraining (Dhir~2B phases 1--2; Dhir~5B initial and continued
pretraining), M1/M2 = mid-training stages 1 and 2, LC = long-context
stage. The ZenteiQ synthetic corpus is used in pretraining only.}
\label{tab:data:categories}
\begin{tabularx}{\textwidth}{@{}l X l@{}}
\toprule
Domain & Content & Stages \\
\midrule
High-quality web &
Quality-filtered and educational web text, specialised knowledge text,
English encyclopaedic text (from M1), public synthetic textbooks (M1) &
P, M1, M2, LC \\
Web &
General web-crawl text, including single-line web text &
P \\
Code &
Source code from public repositories, educational code
(fill-in-the-middle formatted in M1/M2), public synthetic code
(rewritten or transpiled), cybersecurity text, code notebooks (LC) &
P, M1, M2, LC \\
Mathematics &
Mathematical web text and mathematics corpora, including text--code
pairs; combined mathematics pools in M1/M2 &
P, M1, M2, LC \\
Reasoning &
Reasoning traces in mathematics and code, instructions, question
answering and other task data, instruction-format data built from
public post-training sets &
P, M1, M2, LC \\
Indic &
Indic web text (native script and romanised), encyclopaedic Indic text,
Indic monolingual corpora, parallel text, Indic alignment and persona
data, per-language Indic pools (M1/M2/LC) &
P, M1, M2, LC \\
Multilingual &
Multilingual web text and a multilingual instruction collection &
P, M1, M2, LC \\
PDF and long documents &
PDFs converted to text, books, scientific papers, long-context
instruction data &
M1, M2, LC \\
Synthetic &
ZenteiQ synthetic corpus (English and ten Indian languages,
\S\ref{sec:data:synthetic}) &
P \\
\bottomrule
\end{tabularx}
\end{table}

\begin{table}[t]
\centering
\small
\caption{Training tokens per stage (B, non-padding). Mid-training totals
are rounded stage budgets. Post-training data are summarised in
Table~\ref{tab:data:posttrain}.}
\label{tab:data:stages}
\begin{tabular}{@{}llrr@{}}
\toprule
Stage & Mixture & Dhir 2B & Dhir 5B \\
\midrule
Pretraining, phase 1                & diverse, web-led                & 3,897.4 & -- \\
Pretraining, phase 2                & quality, math, synthetic        & 2,299.2 & -- \\
Initial pretraining (two phases)    & web-led                         & --      & 3,242.7 \\
Continued pretraining A             & broad re-expansion              & --      & 1,586.9 \\
Continued pretraining B             & high-quality                    & --      & 1,004.2 \\
Continued pretraining C             & anneal                          & --      & 293.4 \\
\midrule
\textit{Pretraining total}          &                                 & 6,196.6 & 6,127.2 \\
\midrule
Mid-training, stage 1               & knowledge, task, code, math     & $\approx$200 & $\approx$200 \\
Mid-training, stage 2               & Indic-led                       & $\approx$250 & $\approx$250 \\
Long-context stage                  & long documents, Indic           & $\approx$10  & $\approx$10 \\
\bottomrule
\end{tabular}
\end{table}

\subsection{Pretraining data}
\label{sec:data:pretrain}

\paragraph{\dhir{}~2B}
\dhir{}~2B was pretrained in two data phases; Section~\ref{sec:data:design}
explains the design. P1 trains on 3,897.4B tokens from 32 sources and is
led by English web text. P2 trains on 2,299.2B tokens, 37.1\% of the
6,196.6B-token pretraining total. It keeps all 32 sources and adds
three: a general web source and the English and Indic parts of the
ZenteiQ synthetic corpus. Between the phases, web text (high-quality
and general) falls from 48.1\% to 29.6\% of tokens, and high-quality web
alone from 42.8\% to 19.4\%;
mathematics rises from 4.9\% to 18.3\% and reasoning traces from 0.5\%
to 4.3\%; code stays near 21\%, and the synthetic corpus enters at
5.5\% (Table~\ref{tab:data:pretrain-kind}). Counting the synthetic
corpus's Indic part, Indic text rises from 6.6\% to 9.8\%
(Table~\ref{tab:data:lang}). Table~\ref{tab:data:pretrain-2b} gives the
pool size, phase shares and tokens drawn of each domain.

\begin{table}[t]
\centering
\small
\caption{Pretraining token shares (\%) in the nine data domains of
Section~\ref{sec:data:overview}. Indic = the ten Indian languages and
multilingual = all other non-English text, attributed by language; the
ZenteiQ synthetic corpus is listed separately, and English text inside
multilingual sources counts as general web. Continued-pretraining phase
B is the token-weighted mean of its three mixtures. Initial-pretraining
shares are estimated from the stage's two mixture files, which split the
stage about 60/40, converting per-document mixture weights to token
shares with mean document lengths and the truncation at 2,048 tokens.
All synthetic = the ZenteiQ corpus plus public sets that their
publishers describe as model-generated (a lower bound).}
\label{tab:data:pretrain-kind}
\begin{tabular}{@{}lrrrrrr@{}}
\toprule
 & \multicolumn{2}{c}{Dhir 2B} & \multicolumn{4}{c}{Dhir 5B} \\
\cmidrule(lr){2-3}\cmidrule(l){4-7}
Domain & P1 & P2 & Initial & CPT-A & CPT-B & CPT-C \\
\midrule
High-quality web       & 42.8 & 19.4 & 40.6 & 40.6 & 26.0 & 18.9 \\
Web                    &  5.3 & 10.1 & 11.2 &  2.9 &  3.0 & 10.2 \\
Code                   & 21.0 & 20.3 & 21.8 & 27.7 & 21.0 & 16.5 \\
Mathematics            &  4.9 & 18.3 & 12.0 &  9.5 & 20.1 & 21.5 \\
Reasoning              &  0.5 &  4.3 &  0.0 &  5.1 & 19.7 &  2.6 \\
Indic                  &  6.6 &  6.7 &  5.0 &  3.0 &  2.3 &  6.1 \\
Multilingual           & 18.9 & 15.5 &  9.4 &  8.3 &  3.7 &  6.7 \\
PDF and long documents &  0.0 &  0.0 &  0.0 &  0.0 &  0.0 &  0.0 \\
Synthetic (ZenteiQ)    &  0.0 &  5.5 &  0.0 &  3.0 &  4.2 & 17.5 \\
\midrule
All synthetic          & 34.2 & 36.8 & 8.3 & 51.2 & 65.1 & 50.9 \\
Tokens (B)             & 3,897.4 & 2,299.2 & 3,242.7 & 1,586.9 & 1,004.2 & 293.4 \\
\bottomrule
\end{tabular}
\end{table}

\begin{table}[p]
\centering
\footnotesize
\caption{Dhir~2B pretraining sources grouped by domain. Each source is
assigned whole to the domain of its main content, so multilingual
sources are not split by language here (Table~\ref{tab:data:pretrain-kind}
attributes them by language). Pool = tokens available in the
deduplicated sources; P1/P2 = token share in each phase; Seen = tokens
drawn over both phases (nominal batch tokens; about 2\% above
non-padding overall). Pool sizes are estimated from up to 1,000
tokenised documents per data subdirectory.}
\label{tab:data:pretrain-2b}
\begin{tabular}{@{}lrrrrr@{}}
\toprule
Domain & Sources & Pool (B) & P1 (\%) & P2 (\%) & Seen (B) \\
\midrule
High-quality web       & 4 & 1,709.0 & 42.82 & 19.37 & 2,164.8 \\
Web                    & 3 & 1,414.6 &  4.75 &  9.65 &   414.8 \\
Code                   & 9 & 1,916.9 & 20.99 & 20.28 & 1,313.2 \\
Mathematics            & 8 &   218.8 &  4.92 & 18.27 &   623.1 \\
Reasoning              & 4 &    44.3 &  0.49 &  4.32 &   120.2 \\
Indic                  & 2 &   311.8 &  9.33 &  9.31 &   590.4 \\
Multilingual           & 3 & 3,638.1 & 16.69 & 13.27 &   977.4 \\
Synthetic (ZenteiQ)    & 2 &   104.5 &    -- &  5.54 &   129.3 \\
\midrule
Total                  & 35 & 9,358.0 & 100 & 100 & 6,333 \\
\bottomrule
\end{tabular}
\end{table}

\paragraph{\dhir{}~5B, initial pretraining (Init)}
\dhir{}~5B was first pretrained from random initialisation on 3,242.7B
tokens in two data phases, with every document truncated at 2,048
tokens: phase~1 supplies about 60\% of the stage's tokens (1.95T) and
phase~2 about 40\% (1.30T). Phase~1 is led by high-quality web text;
phase~2 raises the shares of mathematics and code. Over the whole stage,
high-quality web text supplies 40.6\% of tokens (1,317B), code 21.8\%
(707B), mathematics 12.0\% (389B), general web text 11.2\% (364B),
multilingual text 9.4\% (304B) and Indic text 5.0\% (161B)
(Table~\ref{tab:data:pretrain-kind}).

\paragraph{\dhir{}~5B, continued pretraining (CPT)}
\dhir{}~5B then continued pretraining on 2,884.5B tokens in three
phases, drawing on the \dhir{}~2B source pool
(Table~\ref{tab:data:pretrain-5b}).
CPT-A (1,586.9B tokens) is a broad mixture led by high-quality web text
(40.6\%) and code (27.7\%). CPT-B (1,004.2B) runs through three
successive mixtures that shift weight to mathematics (20.1\%) and
reasoning traces (19.7\%); Table~\ref{tab:data:pretrain-kind} gives the
token-weighted mean of these mixtures.
CPT-C (293.4B) is an anneal, trained while the learning rate decays to
its final value (Section~\ref{sec:pretrain}), on a higher-quality blend:
the ZenteiQ synthetic corpus rises to 17.5\% of tokens, mathematics to
21.5\% and general web text to 10.2\%. Counting the synthetic corpus's
Indic part, Indic text is 3.6\% of CPT-A and 3.7\% of CPT-B, and rises
to 15.2\% in CPT-C (Table~\ref{tab:data:lang}).

\begin{table}[p]
\centering
\footnotesize
\caption{Dhir~5B continued-pretraining sources grouped by domain: token
share (\%) in each phase and tokens drawn over all three (nominal batch
tokens; about 4\% above non-padding overall). Sources are assigned whole
to one domain, as in Table~\ref{tab:data:pretrain-2b}. Phase~B is the
token-weighted mean of its mixtures.}
\label{tab:data:pretrain-5b}
\begin{tabular}{@{}lrrrrr@{}}
\toprule
Domain & Sources & A (\%) & B (\%) & C (\%) & Seen (B) \\
\midrule
High-quality web       & 4 & 40.55 & 25.95 & 18.89 & 998.4 \\
Web                    & 3 &  2.69 &  2.80 &  9.62 & 102.3 \\
Code                   & 8 & 27.68 & 21.00 & 16.53 & 726.8 \\
Mathematics            & 8 &  9.52 & 20.06 & 21.51 & 432.6 \\
Reasoning              & 4 &  5.09 & 19.72 &  2.61 & 299.5 \\
Indic                  & 2 &  4.20 &  3.32 &  8.57 & 129.8 \\
Multilingual           & 3 &  7.32 &  2.89 &  4.72 & 165.4 \\
Synthetic (ZenteiQ)    & 1 &  2.95 &  4.24 & 17.53 & 145.9 \\
\midrule
Tokens (B, non-padding) & 33 & 1,586.9 & 1,004.2 & 293.4 & \\
\bottomrule
\end{tabular}
\end{table}

\subsection{Mid-training data}
\label{sec:data:midtrain}

Both models use the same mid-training mixtures, except that the M1
weights differ slightly between them, by at most 1.4 points per domain
(Table~\ref{tab:data:midtrain}). M1 ($\approx$200B tokens, 32 sources)
moves training from broad web text towards curated knowledge, task and
code data. Its largest source is a high-quality web set, 21.3\% of
tokens for \dhir{}~2B and about 20\% for \dhir{}~5B. The other sources
are high-quality web subsets; educational code in fill-in-the-middle
format, in which the model predicts a missing middle span of a file from
its prefix and suffix; mathematics web text; scientific documents
converted from PDF, about 4\% of tokens; synthetic textbooks;
mathematics pools; task collections; and instruction-format data built
from public post-training sets. English encyclopaedic text enters
training here for the first time. Indic and parallel text is small in
M1 (5.7\% of tokens, 3.5\% Indic): an Indic monolingual corpus, Indic web
text, Indian-context persona data, parallel text and Indic instruction
data. Instruction-type sources are rendered 75\% as plain
documents with a textual turn scaffold and 25\% in the \dhir{} chat
template, whose turn markers (\texttt{<|user|>}, \texttt{<|assistant|>},
\texttt{<|end\_of\_turn|>}) are encoded as special tokens; M1 is
therefore the first stage in which these tokens occur in training data.
Fill-in-the-middle documents likewise use the tokenizer's
fill-in-the-middle special tokens.

M2 ($\approx$250B, 31 sources) is the Indic stage: 48.3\% of its tokens
are Indic. The ten per-language pools supply 45.4\% of the stage (the
Hindi pool alone 9.9\%), and an Indic monolingual corpus, Indic
alignment data and parallel text supply most of the remaining Indic
text; the Indic
alignment data are instruction and safety-refusal dialogues
machine-translated into Indian languages. The rest of M2 retains web,
long-document, mathematics, code and task data from earlier stages.

LC ($\approx$10B, 35 sources) combines long documents, 22.1\% of its
tokens, with Indic long-document pools, 38.1\%; the remainder replays
short-context web, task, mathematics and code data from earlier stages.
The long documents are PDFs converted to text, in two length bands
(8K--16K and 16K--131K tokens), books, scientific papers and long-context
instruction data. Documents longer than the sequence length are split across
sequences, as in every stage (Section~\ref{sec:data:overview}).

\begin{table}[t]
\centering
\small
\caption{Mid-training token shares (\%) in the nine data domains of
Section~\ref{sec:data:overview}. Stage~1 shares are given for the 2B
and the 5B, whose stage-1 shares differ slightly; stages~2 and LC use
one mixture file for both models. Indic = the ten Indian languages, by
language attribution (\S\ref{sec:data:indic}). Mid-training web text
consists of high-quality subsets and is counted as high-quality web.
All synthetic is defined as in Table~\ref{tab:data:pretrain-kind}.}
\label{tab:data:midtrain}
\begin{tabular}{@{}lrrrr@{}}
\toprule
Domain & Stage 1 (2B) & Stage 1 (5B) & Stage 2 & Long-context \\
\midrule
High-quality web       & 49.9 & 48.5 & 18.8 & 15.1 \\
Web                    &   -- &   -- &   -- &   -- \\
Code                   & 12.7 & 13.1 &  4.3 &  5.3 \\
Mathematics            & 12.1 & 12.6 &  6.0 &  7.2 \\
Reasoning              & 17.2 & 17.7 & 13.1 & 10.8 \\
Indic                  &  3.5 &  3.5 & 48.3 & 38.1 \\
Multilingual           &  0.5 &  0.6 &  0.5 &  1.4 \\
PDF and long documents &  4.1 &  4.0 &  9.0 & 22.1 \\
Synthetic (ZenteiQ)    &  0.0 &  0.0 &  0.0 &  0.0 \\
\midrule
All synthetic          & 44.4 & 43.3 & 30.8 & 26.9 \\
Tokens (B)             & $\approx$200 & $\approx$200 & $\approx$250 & $\approx$10 \\
Sources                & 32 & 32 & 31 & 35 \\
\bottomrule
\end{tabular}
\end{table}

\subsection{Post-training data}
\label{sec:data:posttrain}

Table~\ref{tab:data:posttrain} summarises the supervised fine-tuning
(SFT) and reinforcement-learning (RL) data;
Section~\ref{sec:posttrain} describes how they were built and used. The
SFT corpora hold 15.8M conversations (8.07B tokens) for \dhir{}~2B and
16.5M (8.90B tokens) for \dhir{}~5B, from 109 and 112 sources. By
tokens, they combine public instruction datasets (54.4\% and 57.9\%);
synthetic conversations generated by the ZenteiQ data pipeline, distinct
from the pretraining synthetic corpus (32.5\% and 29.4\%); datasets from
AIKosh, the dataset platform of the IndiaAI Mission (9.6\% and 8.7\%);
and conversations constructed by our build scripts from other sources
(3.5\% and 4.0\%). The RL prompt sets hold 45,997 prompts for \dhir{}~2B
and 43,583 for \dhir{}~5B (Section~\ref{sec:posttrain-rl}), drawn from public prompt collections in
mathematics, code, instruction following, science, safety, tool use and
Indian languages, and from in-house persona prompts. Most of them come
from three successive prompt builds that were screened against evaluation
benchmarks: the first by exact match of normalised text against 18
benchmark files, the later two with the 8-gram rule of the next
paragraph.

\paragraph{Decontamination}
We decontaminated the SFT data with the procedure of
T\"ulu~3~\cite{lambert2025tulu3}. Text is normalised, case-folded and
split into word 8-grams. An evaluation instance matches a training
conversation when more than half of the instance's distinct 8-grams
occur in the conversation's user turns, including the opening prompt;
system and assistant turns are not checked. Every matching conversation
is removed. The index holds 843,075 evaluation instances from 34 named
benchmarks, among them MMLU, GSM8K, MATH, ARC, HellaSwag, Belebele,
MILU, XNLI, XQuAD, HumanEval, BFCL and INCLUDE, and from in-house probe
sets. Evaluation
instances with fewer than eight distinct 8-grams, that is, fewer than
about 15 words, are not indexed; 331,828 instances fall below this
length. The main pass, the third stage of the SFT build
(Table~\ref{tab:sft-pipeline}), removed 15,756 conversations from the
\dhir{}~2B corpus and 16,037 from the \dhir{}~5B corpus, most often for
MILU (4,685 in \dhir{}~2B), TyDi~QA (3,046) and MATH (1,833); screening
of data added later removed 352 more from both corpora and a further
2,486 from the \dhir{}~5B corpus.

\begin{table}[t]
\centering
\small
\caption{Post-training data. Token counts are per epoch; SFT ran for two
epochs. Supervised tokens are those inside assistant turns.}
\label{tab:data:posttrain}
\begin{tabular}{@{}lrr@{}}
\toprule
 & Dhir 2B & Dhir 5B \\
\midrule
SFT rows                                & 15,849,162 & 16,518,597 \\
SFT tokens (B)                          & 8.07 & 8.90 \\
\quad supervised tokens (B)             & 5.11 (63.3\%) & 5.42 (60.9\%) \\
SFT sources                             & 109 & 112 \\
\quad public datasets (\% tokens)       & 54.4 & 57.9 \\
\quad ZenteiQ synthetic (\% tokens)     & 32.5 & 29.4 \\
\quad AIKosh (\% tokens)                &  9.6 &  8.7 \\
\quad constructed (\% tokens)           &  3.5 &  4.0 \\
RL prompts                              & 45,997 & 43,583 \\
\bottomrule
\end{tabular}
\end{table}

\subsection{Indic data}
\label{sec:data:indic}

\paragraph{Languages and shares}
Table~\ref{tab:data:lang} gives the token shares of Indic text, English
(including mathematics), code and other languages in every stage, and
Table~\ref{tab:data:indic} the tokens of each Indic language. Both
tables attribute text by language: they include the Indic part of the
ZenteiQ synthetic corpus and count romanised text, that is, Indic
languages written in Latin script, with its language. Text is
attributed by the language label of the folder it is stored in; the
multilingual web source without language folders is attributed by the
script of a sample of 19,200 documents, and parallel and instruction
data by the script shares of a sample. Indic text accounts for 484.2B tokens (7.8\%) of \dhir{}~2B pretraining, about
161B tokens (5.0\%) of \dhir{}~5B initial pretraining and 138.0B tokens
(4.8\%) of \dhir{}~5B continued pretraining. Hindi is
the largest language in every stage. Punjabi, Odia, Malayalam, Marathi
and Telugu are the smallest in \dhir{}~2B pretraining, each with
0.5--0.6\% of its tokens. M2 raises the Indic share to 48.3\% and gives
each language between 0.7\% (Odia) and 10.5\% (Hindi) of the stage. The
Hindi figure includes monolingual-corpus and parallel text as well as the Hindi pool
(9.9\%; Section~\ref{sec:data:midtrain}). Urdu and Assamese, counted under
other languages, account for 56.6B and 27.9B tokens of \dhir{}~2B
pretraining and 12.2B and 6.0B of \dhir{}~5B continued pretraining,
including their romanised text.

\begin{table}[t]
\centering
\small
\caption{Token shares (\%) by language group and stage. English includes
mathematics; multilingual = non-English, non-Indic text (and Urdu and
Assamese). The 5B initial-pretraining row is estimated from its mixture
files (Table~\ref{tab:data:pretrain-kind}). Stage~1 and LC values are
for the 2B; the 5B's stage~1 differs by at most 0.6 points.}
\label{tab:data:lang}
\begin{tabular}{@{}lrrrrr@{}}
\toprule
Stage & Tokens (B) & Indic & English & Code & Multilingual \\
\midrule
2B pretraining P1         & 3,897.4 &  6.6 & 53.4 & 21.1 & 18.9 \\
2B pretraining P2         & 2,299.2 &  9.8 & 53.9 & 20.8 & 15.5 \\
5B initial pretraining    & 3,242.7 &  5.0 & 63.8 & 21.8 &  9.4 \\
5B continued pretraining A& 1,586.9 &  3.6 & 60.4 & 27.7 &  8.3 \\
5B continued pretraining B& 1,004.2 &  3.7 & 68.6 & 24.0 &  3.7 \\
5B continued pretraining C&   293.4 & 15.2 & 60.8 & 17.3 &  6.7 \\
Mid-training stage 1      & $\approx$200 &  3.5 & 83.3 & 12.7 &  0.5 \\
Mid-training stage 2      & $\approx$250 & 48.3 & 47.0 &  4.3 &  0.5 \\
Long-context stage        & $\approx$10  & 38.1 & 55.1 &  5.3 &  1.4 \\
\bottomrule
\end{tabular}
\end{table}

\begin{table}[t]
\centering
\small
\caption{Indic tokens by language. Pretraining columns give tokens (B)
and the share of that stage's tokens (\%). Mid-training columns give the
share of each stage (\%) and the size of the stage-2 per-language pool
(B). Romanised text is counted with its language.}
\label{tab:data:indic}
\begin{tabular}{@{}lrrrrrrr@{}}
\toprule
 & \multicolumn{2}{c}{2B pretraining} & \multicolumn{2}{c}{5B cont.\ pretraining} & \multicolumn{3}{c}{Mid-training} \\
\cmidrule(lr){2-3}\cmidrule(lr){4-5}\cmidrule(l){6-8}
Language & B & \% & B & \% & S1 \% & S2 \% & S2 pool (B) \\
\midrule
Hindi     & 86.75 & 1.40 & 22.01 & 0.76 & 0.96 & 10.51 & 9.62 \\
Bengali   & 67.28 & 1.09 & 18.91 & 0.66 & 0.41 &  6.19 & 5.90 \\
Tamil     & 59.27 & 0.96 & 16.06 & 0.56 & 0.30 &  6.00 & 5.60 \\
Gujarati  & 49.58 & 0.80 & 14.20 & 0.49 & 0.28 &  3.67 & 3.31 \\
Kannada   & 49.07 & 0.79 & 13.84 & 0.48 & 0.29 &  3.47 & 2.67 \\
Telugu    & 36.65 & 0.59 & 10.99 & 0.38 & 0.27 &  5.57 & 5.23 \\
Marathi   & 35.25 & 0.57 & 10.88 & 0.38 & 0.25 &  5.88 & 5.46 \\
Malayalam & 33.96 & 0.55 & 10.47 & 0.36 & 0.32 &  4.22 & 3.37 \\
Odia      & 33.64 & 0.54 & 10.19 & 0.35 & 0.18 &  0.66 & 0.86 \\
Punjabi   & 32.80 & 0.53 & 10.48 & 0.36 & 0.23 &  2.07 & 1.96 \\
\midrule
Total     & 484.24 & 7.81 & 138.04 & 4.79 & 3.46 & 48.25 & 44.0 \\
\bottomrule
\end{tabular}
\end{table}

\paragraph{Sources}
In \dhir{}~2B pretraining, the largest Indic web corpus supplies
53--81\% of each Indic language's tokens. An Indic encyclopaedic corpus
adds 15--31\% for the five languages it covers (Hindi, Bengali, Tamil,
Gujarati and Kannada). The Indic part of the ZenteiQ synthetic corpus,
used only in P2, supplies 8--22\% of each language's pretraining tokens,
and a multilingual instruction collection supplies 1--2\% for Telugu,
Marathi and Malayalam. The largest multilingual web source (817.8B
tokens drawn by \dhir{}~2B) is mostly in other languages: 0.39\% of the
documents in a sample of 19,200 are in an Indian language. It is mostly
Russian, Chinese, German, Japanese and French, as is a second,
single-line multilingual web corpus, and these two sources make up most
of the multilingual share in Table~\ref{tab:data:lang}.
Table~\ref{tab:data:indic} gives the per-language totals of \dhir{}~5B
continued pretraining; the breakdown above is for \dhir{}~2B.
Mid-training adds an Indic monolingual corpus, parallel text, Indic
alignment data, Indian-context persona data, public persona
conversations in Indian languages, and the per-language pools of M2
(Section~\ref{sec:data:midtrain}).

\paragraph{Romanised text}
About 28\% of the Indic tokens of \dhir{}~2B pretraining (135.6B of
484.2B) and 21\% of those of \dhir{}~5B continued pretraining (29.1B of
138.0B) are romanised, spread almost evenly across the ten languages
(11.5--16.0B each in \dhir{}~2B). In pretraining, the romanised text
counted here comes from the Latin-script subsets of the largest Indic
web corpus. The tokenizer, by contrast, was trained only on
native-script text (Section~\ref{sec:tokenizer}), so romanised text
costs more tokens than the same sentences in native script; the models
see a substantial share of their Indic data at this higher cost.
Section~\ref{sec:data:design} shows that held-out bits per byte
on romanised Hindi did not improve during \dhir{}~5B continued
pretraining. Mid-training also contains romanised text, from the same
Latin-script subsets and code-mixed persona conversations:
about 2.4B tokens in M1, and about 11\% of the Indic tokens of M2.

\paragraph{Repetition of low-resource data}
We measure repetition in epochs: the tokens drawn from a source divided
by the size of its pool. The Indic pools are small, so they are repeated
more than the large web sources. Over \dhir{}~2B pretraining, the Indic
sources are seen between 1.72 and 2.86 times, and the Indic part of the
ZenteiQ synthetic corpus 3.20 times in P2, the only pretraining phase
that uses it; the synthetic corpus is not used after pretraining. Over
\dhir{}~5B continued pretraining, the Indic sources are seen between 0.37
and 0.64 times and the Indic part of the synthetic corpus 2.21 times. In
M2, the per-language pools hold between 0.86B (Odia) and 9.62B (Hindi)
tokens (Table~\ref{tab:data:indic}); by the data loader's document
counts, the \dhir{}~2B run of the stage traverses the Odia pool 1.44
times and the other nine pools 1.93--2.37 times.

\subsection{Synthetic data}
\label{sec:data:synthetic}

\paragraph{ZenteiQ synthetic corpus}
We built a synthetic corpus with our own batch data-generation
pipeline~\cite{ganesan2026gkellmd} in two steps: we first prepared seed
data from large collections of data and then generated the
corpus from those seed data. In the second step, generator models produce candidate responses from
the seed passages, separate evaluator models score them, and a further
model family runs guardrail checks before deduplication and packaging
for MaxText.

\subsection{How the mixtures were designed}
\label{sec:data:design}

\paragraph{Two-phase pretraining}
\dhir{}~2B pretraining follows the two-phase recipe of Feng
et~al.~\cite{feng2024twophase}. P1 uses a diverse, web-led mixture. P2,
run for the final part of pretraining, raises the share of mathematics
and curated sources and adds the ZenteiQ synthetic corpus, while holding
code near 21\% (Section~\ref{sec:data:pretrain}). For an 8B model trained
on 1T tokens, Feng et~al.\ report that a second phase of about 40\% of
training works best and that accuracy degrades at 50\%; P2 is 37.1\% of
\dhir{}~2B pretraining tokens.
\dhir{}~5B continued pretraining follows the same progression in three
phases: a broad mixture (CPT-A), a mathematics-weighted one (CPT-B) and
an anneal on a higher-quality blend (CPT-C). In both models the
learning-rate decay falls within the highest-quality mixture: the decay
of the \dhir{}~2B warmup--stable--decay schedule within P2, and the end
of the \dhir{}~5B cosine schedule within CPT-C
(Section~\ref{sec:pretrain}).

\paragraph{Sampling weights}
The data loader draws each next document from source $i$ with
probability $w_i$, the source's mixture weight, so a mixture weight is a
share of documents, not of tokens. With $\bar{m}_i$ the mean document
length of source $i$ (Section~\ref{sec:data:overview}) and $i'$ an index
over all sources in the mixture, the token share $\tau_i$ of source $i$
and its mixture weight are related by
\begin{equation}
  \tau_i = \frac{w_i\, \bar{m}_i}{\sum_{i'} w_{i'}\, \bar{m}_{i'}},
  \qquad\text{equivalently}\qquad
  w_i = \frac{\tau_i / \bar{m}_i}{\sum_{i'} \tau_{i'} / \bar{m}_{i'}} .
  \label{eq:data:weights}
\end{equation}
We specified every mixture as target token shares $\tau_i$ and converted
them to mixture weights with the right-hand form; the realised shares
reported in this section are reconstructed from document counts as in
Section~\ref{sec:data:overview}. The conversion matters because mean
document lengths span more than two orders of magnitude, from 36 tokens
(single-line web text) to 6,026 (mathematical reasoning traces) in
pretraining and up to 33,940 (long PDF documents) in mid-training. Using
mixture weights directly as token shares would distort the token shares
of two sources by the ratio of their mean lengths. Mixture weights also
set the composition of the document stream. In P1, the two single-line
web sources make up 12.8\% of sampled documents but 0.75\% of tokens. We kept such short-fragment sources small, because
even a small token share makes them a large share of the documents in
every batch.

\paragraph{Epoch caps}
We planned the repetition of each source rather than letting it follow
from the token shares. The caps follow Feng
et~al.~\cite{feng2024twophase}: at most about 6 epochs for high-quality
web text and 8 for mathematics and task data. The Indic part of the synthetic corpus was
allowed about 4 epochs in the P2 design, because it is small and targets
the Indic gap measured at the end of P1 (next paragraph); it was seen
3.20 times.
In \dhir{}~2B, no source is repeated more than 3.29 times over all
training stages; the most repeated are mathematics web sources (3.15 to
3.29 epochs) and the Indic part of the synthetic corpus (3.20). All lie
within the range in which Muennighoff
et~al.~\cite{muennighoff2023dataconstrained} find repeated data nearly
as useful as fresh data, up to about four epochs. The largest pools are
far from exhausted: \dhir{}~2B drew 0.28 epochs of its largest code pool
and 0.24 of its largest multilingual pool. 

\paragraph{Never zero a source}
In \dhir{}~2B pretraining, a source that has entered the mixture keeps a
non-zero mixture weight in every later phase: all 32 P1 sources remain
in P2. The rule acts as replay. Continued training that keeps a fraction
of earlier data reduces forgetting at little cost to
adaptation~\cite{ibrahim2024continual}, and here every earlier source
keeps a share, so no separate replay stream is needed. \dhir{}~5B
did not follow the rule: seven sources present in CPT-A drop to zero in
CPT-B or CPT-C, and two Init sources do not appear in continued
pretraining. Mid-training
applies replay by domain rather than by source: each stage keeps a
retention share of web, mathematics and code data from earlier
stages.

\paragraph{Which benchmarks may steer a mixture}
\label{sec:data:steer}
The change from P1 to P2 was driven by evaluating intermediate
\dhir{}~2B checkpoints. A benchmark was allowed to steer the mixture only
if it met the three criteria of Penedo et~al.~\cite{penedo2024fineweb}, which
RegMix~\cite{liu2025regmix} also adopts: low score variance across data
samples, monotonic improvement during training, and scores above chance
at small scale.
We scored full test sets only: on a 50-item subset, the 95\% interval of
an accuracy near 0.5 is about $\pm$14 points, too wide to steer on. On the
step-940,000 checkpoint, after 3.63T non-padding tokens and about 32,000
steps before the end of P1, six signals qualified: HellaSwag, MMLU, Belebele, XNLI,
XStoryCloze, and held-out bits per byte, a tokenizer-independent measure
of language-modelling loss defined
below.
PIQA, ARC-Easy and SciQ were excluded because their scores had
saturated, OpenBookQA because its test set is too small, and
TruthfulQA-MC2 because it did not improve
monotonically. The \dhir{}~5B phase changes, from CPT-A to CPT-B to
CPT-C, were steered by the same criteria.

\paragraph{How the signals shaped P2}
The qualifying signals changed P2 in three ways. First, all four
Indic signals (Belebele, XNLI, XStoryCloze and Indic bits per byte)
showed Indic performance lagging that on the English versions of the
same benchmarks. The non-English share was therefore held near 25\%
(22.2\% Indic and multilingual plus 3.1\% synthetic Indic) but
recomposed towards Indic sources. The largest multilingual web source,
which is mostly non-Indic (Section~\ref{sec:data:indic}), fell from
15.3\% to 8.9\% of tokens; a multilingual instruction collection rose
from 0.9\% to 3.8\% and the largest Indic web corpus from 7.4\% to
8.2\%; and the Indic part of the synthetic corpus was added. The Indic
encyclopaedic corpus was cut from 1.9\% to 1.1\%, because it was the most repeated P1 source
(2.12 epochs) and RegMix~\cite{liu2025regmix} finds that validation loss
on general web text (Pile-CC) correlates with downstream performance
more strongly than loss on Wikipedia.
Second, MMLU was still rising, so P2 added English synthetic text and
a general web source that had not been used in P1, drawn at 0.2 epochs.
Third, code was held at about 21\%, as in the best two-phase blend of
Feng et~al.~\cite{feng2024twophase}, which keeps code at 20\% in both
phases. The rise in mathematics, from 4.9\% to 18.3\% (22.6\% with reasoning
traces), the largest change between the phases,
follows the same recipe, whose best blend raises
mathematics from about 3\% to 24\% in the second phase.

\paragraph{Bits-per-byte monitoring}
Training loss is measured on the current mixture, so it is not
comparable across mixture changes. We therefore tracked bits per
byte on a fixed held-out corpus $\mathcal{H}$. Each document
$\xi \in \mathcal{H}$ is tokenized into $c^{\xi}_1,\dots,c^{\xi}_{T_\xi}$,
prefixed with a beginning-of-sequence token and scored whole with the
model's next-token distribution $p_\theta$. With
$\mathrm{bytes}(\xi)$ the length of $\xi$ in UTF-8 bytes,
\begin{equation}
  \mathrm{bpb}(\mathcal{H}) =
    -\,\frac{\sum_{\xi \in \mathcal{H}} \sum_{t=1}^{T_\xi}
      \log p_\theta\bigl(c^{\xi}_t \mid c^{\xi}_{<t}\bigr)}
    {\ln 2 \,\sum_{\xi \in \mathcal{H}} \mathrm{bytes}(\xi)},
  \label{eq:bpb}
\end{equation}
where $c^{\xi}_{<t}$ denotes the beginning-of-sequence token and the
tokens before position $t$, and dividing by $\ln 2$ converts nats to
bits. Because the denominator counts bytes of text rather than tokens,
the measure is comparable across tokenizers and scripts. $\mathcal{H}$
has 20 domains and 4.79~MB ($10^6$ bytes) of text: four English domains
(English Wikipedia, narrative text, biomedical text and the English
Belebele passages), Python code, and fifteen South Asian language
domains, namely the ten Indic languages, romanised Hindi, Assamese,
Nepali, Urdu and Sinhala. Documents longer than 4,096 bytes are split
at line or word boundaries into pieces of at most 4,096 bytes, and each
piece is scored whole; the longest piece has 1,239 tokens, so nothing
is truncated. Checkpoints were scored directly in their
training format on eight TPU v6e chips, with bf16 weights and fp32
log-softmax; changes below 0.0005 bits per byte, about the run-to-run
noise of this pipeline, were treated as no change.

\paragraph{Monitoring results}
We monitored \dhir{}~2B pretraining (13 checkpoints) and \dhir{}~5B
continued pretraining (19 checkpoints). Bits
per byte on the whole corpus $\mathcal{H}$ fell through every mixture
switch, from 0.787 to 0.652 between the first and last scored
\dhir{}~2B checkpoints and from 0.676 to 0.637 over \dhir{}~5B continued
pretraining. In
\dhir{}~5B, every native-script Indic domain improved. Romanised
Hindi did not: it stayed between 1.56 and 1.59 bits per byte and ended at
1.57, 3.4 times native-script Hindi (0.46). In \dhir{}~2B the
pattern is similar: between the step-940,000 checkpoint of P1 and the
last scored P2 checkpoint, romanised Hindi moved from 1.55 to 1.53 bits
per byte, and native-script Hindi from 0.47 to 0.46.
Bits per byte equals the mean negative log-likelihood in nats per token multiplied by the average number of tokens per byte and divided by \(\ln 2\) to convert nats to bits (Section~\ref{sec:tokenizer}), and the \dhir{} 131k tokenizer,
trained only on native-script text, needs about twice as many tokens per
byte for romanised Hindi as for English text from the same source.
Part of the gap therefore reflects the tokenizer. Data
volume alone does not explain the rest, since romanised text is about a
fifth of the Indic tokens of \dhir{}~5B (Section~\ref{sec:data:indic}).
No mixture added a dedicated romanised corpus, and we record
this as a gap (Section~\ref{sec:roadmap}).

\subsection{Deduplication and filtering}
\label{sec:data:dedup}

\paragraph{Pretraining}
We deduplicated the pretraining data in six deduplication domains
(English web, code, mathematics, multilingual, cybersecurity and
synthetic), both within each dataset and across the datasets of the same
domain, in two passes. The first pass removes exact duplicates,
identified by the MD5 hash of the raw document text. The second removes
near-duplicates with MinHash~\cite{broder1997minhash} and
locality-sensitive hashing, which estimates the Jaccard similarity of
two documents' sets of 24-character shingles. It uses 260 hash functions
arranged as 20 bands of 13 rows (seed 42), which sets the similarity
threshold at about $(1/20)^{1/13} \approx 0.79$. When signatures collide
in any band, the document with the lowest identifier is kept and the
others are removed; identifiers follow the sorted file paths of the
domain's datasets, so the copy in the dataset that sorts first
survives.
There is no pairwise verification and no clustering of duplicate
groups, and duplicates across domains are not removed.
Table~\ref{tab:data:dedup} gives the document counts before and after
deduplication; the cybersecurity domain combines 15 public datasets. 
Language identification, quality classification, removal of personally identifiable information (PII) and toxicity filtering are inherited 
from the upstream releases, for example the quality classifiers of 
the high-quality web sources. We do not repeat them. For the ZenteiQ
synthetic corpus we apply our own controls: language filtering, and PII
removal from the source documents at chunking time, before any text
reaches a generator model (Section~\ref{sec:data:synthetic}).

\begin{table}[t]
\centering
\small
\caption{Pretraining deduplication by domain (documents, millions).}
\label{tab:data:dedup}
\begin{tabular}{@{}lrrr@{}}
\toprule
Domain & Before & After & Removed (\%) \\
\midrule
English web   & 8,765.3 & 4,962.8 & 43.4 \\
Code          & 1,669.7 & 1,170.8 & 29.9 \\
Mathematics   &   618.0 &   391.3 & 36.7 \\
Multilingual  & 8,513.3 & 7,737.9 &  9.1 \\
Cybersecurity &    31.1 &    10.6 & 65.9 \\
ZenteiQ synthetic & 126.2 & 122.7 &  2.8 \\
\bottomrule
\end{tabular}
\end{table}

\paragraph{Mid-training}

Mid-training draws on the same deduplicated pool as pretraining: each
dataset was deduplicated once, within and across the datasets of its
domain (Section~\ref{sec:data:dedup}), and pretraining and mid-training
sample this pool with different mixtures. Text seen in pretraining
therefore recurs in mid-training by design; the high-quality web subsets
in M1, for example, come from a pretraining web source. Mid-training data
also passed format and length filters: rendered documents longer than
8,192 tokens (outside the long-document sources) or shorter than 16
tokens were dropped. In one of the two web subsets that make up the
largest M1 source, a document was kept only if it had at least 256
characters and an upstream quality-classifier score of at least 0.5,
which removed 21\% of its documents. An identity-string filter removed
instruction conversations in which the assistant identifies itself as
another developer's model: a case-insensitive list of seven strings,
matched in assistant turns, removed 7,451 conversations. The four Indic
web corpora added for M2 (Section~\ref{sec:data:midtrain}) are the
exception to the shared pool: they were deduplicated within each dataset
only, with exact hashing and a separate MinHash tool, and not against
each other or the rest of the corpus.

\providecommand{\dhirneg}[1]{{\color{magenta}[NEG]~#1}}
\section{Training lineage}
\label{sec:lineage}

\begin{figure}[htb!]
\centering
\begin{tikzpicture}[
  stage/.style={draw, rounded corners=2pt, align=center, font=\scriptsize,
                text width=52mm, minimum height=8.5mm, inner sep=2pt},
  pending/.style={stage, dashed},
  arr/.style={-{Stealth[length=1.6mm]}, semithick}]
\node[font=\small\bfseries] at (0,0.85)   {\dhir{}~2B};
\node[font=\small\bfseries] at (6.2,0.85) {\dhir{}~5B};
\node[stage] (a0) at (0,0)      {Step 0: random initialisation\\\texttt{635514370815}};
\node[stage] (a1) at (0,-1.15)  {P1 + P2: 3.90T + 2.30T = 6.20T tokens,\\8,192-token sequences \quad \texttt{bd1c3424e38f}};
\node[stage] (a3) at (0,-3.45)  {M1: $\approx$200B tokens \quad \texttt{dc8b92e4e2f6}};
\node[stage] (a4) at (0,-4.60)  {M2: $\approx$250B tokens \quad \texttt{1635466c8452}};
\node[stage] (a5) at (0,-5.75)  {LC: $\approx$10B tokens,\\16,384-token sequences \quad \texttt{c1327d2bcc59}};

\node[stage] (a6) at (0,-6.90) {SFT: 2 epochs, 16.14B tokens\\(10.22B supervised) \quad \texttt{c2293369c739}};

\node[stage] (a7) at (0,-8.05)  {RL (GRPO): 3 epochs,\\202M completion tokens \quad \texttt{b5a2f64e54b2}};
\node[stage] (a8) at (0,-9.20)  {Release: instruct, BF16\\\texttt{423f2758b18d}};
\node[stage] (a9) at (0,-10.75) {Quantised GGUF: Q8\_0, Q4\_K\_M, Q4\_0};
\node[stage] (b0) at (6.2,0)      {Step 0: random initialisation\\\texttt{2df99294ba12}};
\node[stage] (b1) at (6.2,-1.15)  {Init, two phases: 3.24T tokens,\\2,048-token sequences \quad \texttt{6f545b390da7}};
\node[stage] (b2) at (6.2,-2.30)  {CPT-A + B + C: 1.59T + 1.00T + 0.29T\\= 2.88T tokens, 8,192-token sequences \quad \texttt{7b8898759fd0}};
\node[stage] (b3) at (6.2,-3.45)  {M1: $\approx$200B tokens \quad \texttt{10786fa5a79f}};
\node[stage] (b4) at (6.2,-4.60)  {M2: $\approx$250B tokens \quad \texttt{d1cd36b5a9d4}};
\node[stage] (b5) at (6.2,-5.75)  {LC: $\approx$10B tokens,\\16,384-token sequences \quad \texttt{6bfdf0d538ed}};

\node[stage] (b6) at (6.2,-6.90) {SFT: 2 epochs, 17.80B tokens\\(10.84B supervised) \quad \texttt{bed119593d6b}};

\node[stage] (b7) at (6.2,-8.05)  {RL (GSPO): 2 epochs,\\147M completion tokens \quad \texttt{93a42e084e36}};
\node[stage] (b8) at (6.2,-9.20)  {Release: instruct, BF16\\\texttt{480b77269b26}};
\node[stage] (b9) at (6.2,-10.75) {Quantised GGUF: Q8\_0, Q4\_K\_M, Q4\_0};
\foreach \u/\v in {a0/a1, a1/a3, a3/a4, a4/a5, a5/a6, a6/a7, a7/a8,
                   b0/b1, b1/b2, b2/b3, b3/b4, b4/b5, b5/b6, b6/b7, b7/b8}
  \draw[arr] (\u) -- (\v);
\draw[arr, dash pattern=on 2pt off 1.5pt] (a8) -- (a9);
\draw[arr, dash pattern=on 2pt off 1.5pt] (b8) -- (b9);
\end{tikzpicture}
\caption{Training lineage of \dhir{}~2B and \dhir{}~5B, from random
initialisation to the released checkpoints. Token counts are
non-padding tokens (Section~\ref{sec:data:overview}); SFT counts all
tokens processed over two epochs, with supervised tokens in parentheses;
RL counts sampled completion tokens. Each node shows the first 12
hexadecimal digits of a SHA-256 digest: for step~0 and the release, of
a manifest listing every file with its own digest; for the intermediate
nodes, of the checkpoint's manifest and metadata files. Dashed arrows
lead to the GGUF files quantised from the release weights
(Section~\ref{sec:dhir-quant}).}
\label{fig:lineage}
\end{figure}
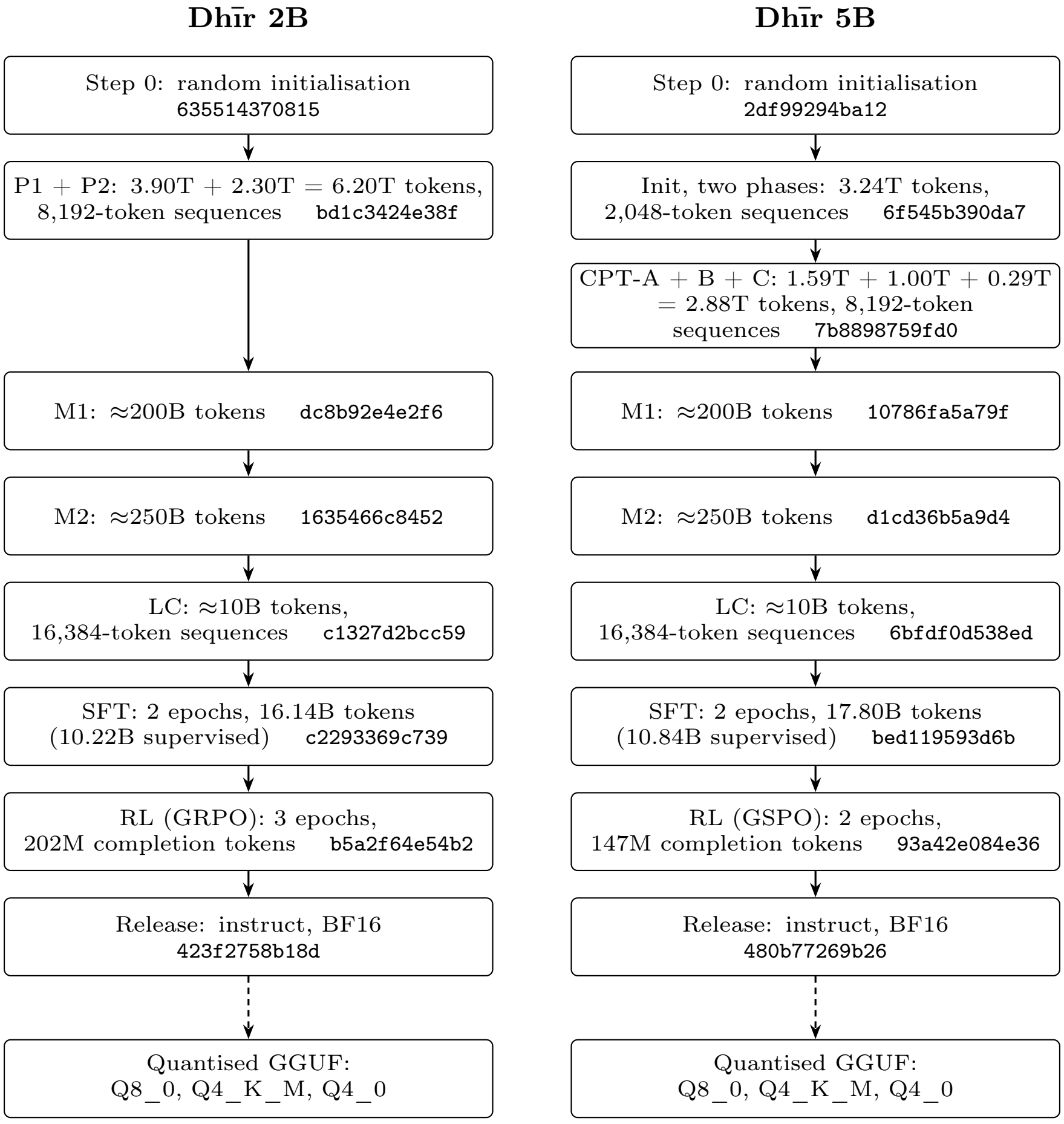

Both models were pretrained from random initialisation and then trained through the same later stages, M1, M2, LC, SFT
and RL (Section~\ref{sec:data:overview}). Figure~\ref{fig:lineage} shows
the lineage of each released checkpoint, from the random initialisation
to the release files. Every node is identified by the SHA-256 digest of
its checkpoint manifest, a file that lists every file of the checkpoint
with its own digest. The \dhir{}~5B lineage has one extra stage: Init,
trained on 2,048-token sequences, precedes continued pretraining on
8,192-token sequences. Section~\ref{sec:pretrain} covers pretraining,
Section~\ref{sec:infra} the training infrastructure,
Section~\ref{sec:midtrain} mid-training and long-context training, and
Section~\ref{sec:posttrain} SFT and RL. Section~\ref{sec:challenges}
records observations that we expect to be useful to others who train on
the same software stack. Token counts follow the rules of
Section~\ref{sec:data:overview}, and data quantities are reported in
Section~\ref{sec:data}.

\subsection{Pretraining}
\label{sec:pretrain}

Pretraining ran in JAX with MaxText on TPU v6e slices of 256 chips:
one slice for \dhir{}~2B, four slices (1,024 chips) for \dhir{}~5B Init
and two slices (512 chips) for its continued pretraining.
Section~\ref{sec:infra} describes the parallelism layout, input pipeline
and throughput, and Table~\ref{tab:pretrain-config} sets the two
configurations side by side.

\paragraph{Initialisation}
Dense kernels, including the untied output layer of \dhir{}~5B, are
drawn from a fan-in-scaled normal truncated at two standard deviations
(standard deviation $1/\sqrt{d_{\mathrm{in}}}$ after truncation), the
\dhir{}~5B router included; attention projections use the same scale
without truncation. The input embedding is drawn from
$\mathcal{N}(0,1)$, MaxText's default, and RMSNorm gains start at 1.
The step-0 checkpoints match this scheme: the first query projection has
root-mean-square (rms) value 0.0221 for \dhir{}~2B
($= 1/\sqrt{2{,}048}$) and 0.0197 for \dhir{}~5B ($= 1/\sqrt{2{,}560}$),
and the embedding has rms 1.000 and 0.997. Each embedding entry
therefore starts about 45 times (\dhir{}~2B) and 50 times (\dhir{}~5B)
larger than an entry of a neighbouring kernel;
Section~\ref{sec:challenges} returns to this ratio.

The initial losses follow from the output layer. In \dhir{}~5B, the
fan-in-scaled output layer gives logits with unit variance, and random
logits of variance $s_z^2$ give an expected cross-entropy of about
$\ln V + s_z^2/2$; the measured first-step loss, 12.31, is close to the
predicted $\ln 131{,}072 + 0.5 = 12.28$. \dhir{}~2B ties its output layer
to the unit-scale embedding (Section~\ref{sec:dhir-arch}), so its logits
start with a standard deviation of order $\sqrt{d} \approx 45$ and its
first-step loss is 504.8. The \dhir{}~2B loss fell to 4.49 after 151
steps and 2.31 after 2,000 steps.

\paragraph{Optimiser}
Both models use AdamW~\cite{kingma2015adam,loshchilov2019adamw} with
$\beta_1 = 0.9$, $\beta_2 = 0.95$, $\epsilon = 10^{-8}$, decoupled weight
decay $\lambda = 0.1$ and global gradient-norm clipping at 1.0. For
\dhir{}~2B, the normalisation gains and the embedding are excluded from
weight decay; for \dhir{}~5B it applies to all parameters, with
consequences for the embedding examined in
Section~\ref{sec:challenges}. Gradient accumulation is not used: every
optimiser step consumes one global batch.

\paragraph{Training loss}
Pretraining minimises the next-token cross-entropy over non-padding
positions, plus the auxiliary $z$-loss of PaLM~\cite{chowdhery2022palm}
for \dhir{}~2B (coefficient $\alpha_z = 10^{-4}$ in pretraining and
mid-training, keeping the log-softmax normaliser near zero); \dhir{}~5B
adds no auxiliary loss, neither a $z$-loss nor a router
load-balancing loss. Documents are packed into each sequence with
attention masked at document boundaries and positions restarting at
every document, so no document attends to another. The logged
training loss is the sum of cross-entropy and $z$-loss.

\paragraph{Precision}
Matrix multiplications run in BF16 (Section~\ref{sec:dhir-release}),
and the loss is computed in 32-bit floating point (FP32). \dhir{}~2B
computes the output-layer product itself in FP32; \dhir{}~5B computes
it in BF16 and casts the logits to FP32.
Parameters are stored in FP32 for \dhir{}~2B and for \dhir{}~5B
continued pretraining, and in BF16 for \dhir{}~5B Init. Both AdamW
moments follow the parameters: FP32 in every stage except \dhir{}~5B
Init, where they are BF16.
Continued pretraining starts by casting the parameters to FP32, which is
exact, because every BF16 value is also an FP32 value.

\paragraph{Learning-rate schedules}
Each stage warms up linearly to a peak rate $\eta_{\mathrm{peak}}$ over
$N_{\mathrm{warm}}$ steps and then decays to a final rate
$\eta_{\mathrm{final}}$, either with a cosine
schedule~\cite{loshchilov2017sgdr} over the rest of the stage or with a
warmup--stable--decay (WSD) schedule~\cite{hu2024minicpm,hagele2024scaling},
which holds $\eta_{\mathrm{peak}}$ and decays only at the end.
\dhir{}~2B uses WSD, warming up over $N_{\mathrm{warm}} = 5{,}999$ steps
to $2 \times 10^{-4}$. At step 660,001, together with the increase of the
global batch from 256 to 1,024 sequences, the rate was raised to
$\eta_{\mathrm{peak}} = 4 \times 10^{-4}$, and held there until the
linear decay towards a configured $\eta_{\mathrm{final}} = 4 \times
10^{-6}$ late in P2. Pretraining ended part-way through this decay, at a
learning rate of about $2.6 \times 10^{-4}$, so the configured final
rate was not reached. Because WSD
does not fix the training length in advance, the end of the constant
phase could be chosen once the data and compute were known.
Both \dhir{}~5B stages use cosine schedules. Init peaks at
$\eta_{\mathrm{peak}} = 2.5 \times 10^{-4}$ after
$N_{\mathrm{warm}} = 3{,}600$ steps ($\approx$60B tokens), with a
configured final rate of $2.5 \times 10^{-5}$. Continued
pretraining warms up again, to $\eta_{\mathrm{peak}} = 2 \times 10^{-4}$
over 8,941 steps ($\approx$75B tokens), and decays to
$\eta_{\mathrm{final}} = 4 \times 10^{-6}$, 0.02 times the peak, at the
end of CPT-C.
Sections~\ref{sec:midtrain} and~\ref{sec:posttrain} use the same
notation.

\begin{figure}[htb!]
\centering
\includegraphics{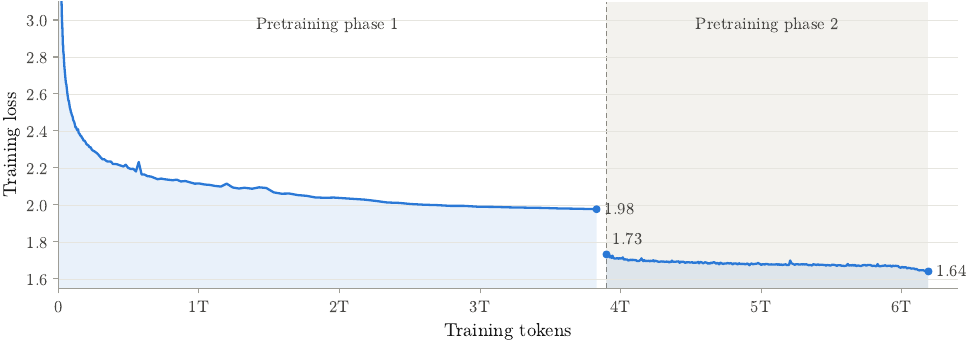}
\caption{Training loss of \dhir{}~2B pretraining against training
tokens (non-padding). The shaded band is pretraining phase~2 and the
dashed line the phase boundary. Each point is the mean over a
log-spaced token bin, 300 per phase; the vertical axis is cut at 3.1.
Labels give the loss at the end of phase~1 and at the start and end of
phase~2.}
\label{fig:pretrain-curve}
\end{figure}

\paragraph{Sequence length, batch size and tokens}
\dhir{}~2B trains on sequences of 8,192 tokens. Its global batch is 256
sequences, that is, 2,097,152 tokens (2.1M) per step, for the first
660,000 steps of P1, and 1,024 sequences, 8,388,608 tokens (8.4M) per
step, from step 660,001 to the end of pretraining at step 1,250,000. \dhir{}~5B
Init trains on sequences of 2,048 tokens in batches of 8,192 sequences
(16.8M tokens per step), and continued pretraining moves to 8,192-token
sequences in batches of 1,024 (8.4M tokens), so \dhir{}~5B follows a
sequence-length curriculum. Documents longer than a sequence are split
into consecutive sequence-length windows, except in \dhir{}~5B Init,
which keeps the first 2,048 tokens of each document. Pretraining totals 6.20T tokens for
\dhir{}~2B (P1 3.90T, P2 2.30T) and 6.13T for \dhir{}~5B (Init 3.24T in
two phases of about 60\% and 40\%, CPT 2.88T). Section~\ref{sec:data:pretrain} describes the mixture of
each phase and Section~\ref{sec:data:design} how the mixtures were
designed; Table~\ref{tab:pretrain-config} collects these settings.
Figure~\ref{fig:pretrain-curve} shows the \dhir{}~2B training loss over
both pretraining phases.

\paragraph{Loss trajectory}
The loss in Figure~\ref{fig:pretrain-curve} falls steeply over the first
few hundred billion tokens and then flattens: most of the P1 reduction
is made before 1T tokens, and the remaining 2.9T tokens of the phase
lower the loss slowly to 1.98. The larger batch and peak learning rate
from step 660,001, about 1.4T tokens into P1, leave no visible step in
the curve. At the boundary between P1 and P2 the loss drops by about
0.25, to 1.73 in the first bins of P2. The learning rate is the same on
both sides of the boundary, so the drop comes from the data: P2 moves
weight from web text to mathematics, reasoning traces and synthetic text
(Section~\ref{sec:data:pretrain}), which a language model predicts with
lower loss per token than web text. Training loss is measured on the
mixture of the current phase, so values from the two phases are not
directly comparable, and the drop is not in itself a gain in model
quality. Through P2 the loss declines slowly at the constant learning
rate and faster once the WSD decay begins late in the phase, ending at
1.64.

\paragraph{Tokens per parameter}
\dhir{}~2B is pretrained on $6.20\mathrm{T}/2.03\mathrm{B} \approx
3{,}050$ tokens per parameter. \dhir{}~5B is pretrained on
$6.13\mathrm{T}/5.09\mathrm{B} \approx 1{,}200$ tokens per parameter, or
$6.13\mathrm{T}/1.79\mathrm{B} \approx 3{,}420$ per active parameter.
Both are far above the roughly 20 tokens per parameter of
compute-optimal training~\cite{hoffmann2022chinchilla}. This is
intended: inference cost, not training compute, set the model sizes
(Section~\ref{sec:dhir-model}), and a small model trained on many tokens
is the corresponding regime.

\paragraph{Compute}
With the $6ND$ approximation~\cite{kaplan2020scaling}, using the
non-padding tokens $D$ and the matrix-multiplication weights per token
$N_{\mathrm{mm}}$ of Table~\ref{tab:model-card} (2.03B for \dhir{}~2B;
1.46B for \dhir{}~5B, excluding the embedding lookup and unselected
experts), pretraining took about $7.5 \times 10^{22}$ FLOPs for
\dhir{}~2B and $5.4 \times 10^{22}$ for \dhir{}~5B ($2.8 \times 10^{22}$
Init, $2.5 \times 10^{22}$ continued pretraining). The approximation
omits attention-score operations and so understates
compute.
Pretraining used 123,082 TPU v6e chip-hours for \dhir{}~2B and 212,344
for \dhir{}~5B (95,951 for Init and 116,393 for continued pretraining).
Section~\ref{sec:infra} defines how chip-hours were measured and reports
model FLOPs utilisation.

\begin{table}[!htbp]
\centering
\small
\caption{Pretraining configuration of \dhir{}~2B and \dhir{}~5B. Token counts
are non-padding tokens. Chip-hours are derived from training logs.
$^{a}$\dhir{}~2B: 256 sequences and peak LR $2\times10^{-4}$ for steps
1--660,000; 1,024 sequences and $4\times10^{-4}$ from step 660,001. The
\dhir{}~2B decay ended early, at about $2.6\times10^{-4}$.}
\label{tab:pretrain-config}
\footnotesize
\setlength{\tabcolsep}{4pt}
\begin{tabular}{@{}llll@{}}
\toprule
 & \dhir{}~2B & \multicolumn{2}{c}{\dhir{}~5B} \\
\cmidrule(lr){3-4}
 & pretraining & initial & continued \\
\midrule
Parameters (total / active)  & 2.03B / 2.03B & \multicolumn{2}{c}{5.09B / 1.79B} \\
Hardware (TPU~v6e chips)     & 256 (1 slice) & 1{,}024 (4 slices) & 512 (2 slices) \\
Sequence length              & 8{,}192 & 2{,}048 & 8{,}192 \\
Batch (sequences)            & 256, then 1{,}024$^{a}$ & 8{,}192 & 1{,}024 \\
Batch (tokens)               & 2.1M, then 8.4M$^{a}$ & 16.8M & 8.4M \\
Data phases                  & 2 & 2 & 3 \\
Tokens                       & 6.20T & 3.24T & 2.88T \\
\midrule
Optimiser                    & AdamW & AdamW & AdamW \\
$\beta_1$, $\beta_2$, $\epsilon$ & 0.9, 0.95, $10^{-8}$ & 0.9, 0.95, $10^{-8}$ & 0.9, 0.95, $10^{-8}$ \\
Weight decay                 & 0.1 & 0.1 & 0.1 \\
\quad excluded from decay    & bias, norm, emb. & none & none \\
Gradient clipping (norm)     & 1.0 & 1.0 & 1.0 \\
z-loss $\alpha_z$            & $10^{-4}$ & -- & -- \\
LR schedule                  & WSD (linear decay) & cosine & cosine \\
Peak LR                      & $2\times10^{-4}$, then $4\times10^{-4}$$^{a}$ & $2.5\times10^{-4}$ & $2\times10^{-4}$ \\
Warm-up                      & 5{,}999 steps & 3{,}600 steps & 8{,}941 steps \\
Final LR (configured)        & $4\times10^{-6}$ & $2.5\times10^{-5}$ & $4\times10^{-6}$ \\
\midrule
Parameter storage            & fp32 & bf16 & fp32 \\
Moment storage ($\mu$, $\nu$) & fp32 & bf16 & fp32 \\
Output-layer product         & fp32 & bf16 & bf16 \\
Embedding init               & $\mathcal{N}(0,1)$ (tied) & $\mathcal{N}(0,1)$ & inherited \\
Kernel init                  & fan-in & fan-in & inherited \\
QK-norm                      & yes & yes & yes \\
Spike-step skipping          & yes & no & no \\
\midrule
Compute, $6ND$ (FLOPs)       & $7.5\times10^{22}$ & $2.8\times10^{22}$ & $2.5\times10^{22}$ \\
TPU~v6e chip-hours           & 123{,}082 & 95{,}951 & 116{,}393 \\
\bottomrule
\end{tabular}
\end{table}

\paragraph{Stability}
Four mechanisms guard against instability: QK-norm, which keeps the
attention logits from growing with the scale of the query and key
projections (Section~\ref{sec:dhir-arch}); in \dhir{}~2B, the z-loss, which bounds the softmax normaliser; global-norm
gradient clipping, which caps the gradient that enters the optimiser; and, in \dhir{}~2B pretraining only, skipping
the optimiser update at any step whose loss or gradient norm the trainer
flags as a spike: a step is skipped when its loss or its gradient norm
exceeds the mean of the previous 128 steps by more than six standard
deviations.
No stage of either lineage produced a non-finite loss.

We measure a loss excursion against the mean and standard deviation of
the loss over the preceding 500 steps. Excursions of more than three
standard deviations occur at 0.1--0.8\% of steps, against 0.13\% for
Gaussian noise. Excursions of at least 1.25 times the trailing mean
number 55 in \dhir{}~2B pretraining. 
The five largest reached 4.50,
3.27, 2.80, 2.70 and 2.61 times the trailing mean, the largest being a
single-step loss of 10.10 against a mean of 2.24. Skipping discarded
7,737 of 1,250,001 updates (0.62\%) in \dhir{}~2B pretraining; the batch
of a skipped step is consumed and not revisited. The largest raw
gradient norm at a skipped step was 3,341.
\dhir{}~5B, trained without skipping, shows two excursions of at least
1.25 times the trailing mean across Init and continued pretraining, both
in CPT-B, of 2.08 and 1.65 times the trailing mean. All other
\dhir{}~5B excursions stay below 1.18 times the trailing
mean.

\paragraph{Provenance}
Four pieces of evidence connect each released checkpoint to a random
initialisation. First, the step-0 checkpoint of each model is retained.
It equals the random initialisation exactly, because the learning rate,
and with it the weight-decay term, is zero at step 0, so no update has taken
effect. Every node of Figure~\ref{fig:lineage} is identified by the
SHA-256 digest of its checkpoint manifest, and every released file has a
recorded digest. Second, the first-step
losses match a random initialisation (Section~\ref{sec:pretrain}):
12.31 for \dhir{}~5B against the 12.28 predicted for unit-variance
random logits, and 504.8 for \dhir{}~2B, whose tied unit-scale embedding
gives logits with a standard deviation of about 45. Third, the released
input embeddings remain measurably correlated with the recorded
initialisation. The median cosine between each embedding row and its
step-0 value is 0.481 for \dhir{}~2B and 0.728 for \dhir{}~5B
(Section~\ref{sec:challenges}), whereas independent random vectors of
this dimension have cosines near zero, with standard deviation
$1/\sqrt{d} \approx 0.02$. The embedding is the tensor that moved least
during training, which makes this test possible; the other tensors moved
too far to retain a measurable correlation. Fourth, the vocabulary of
the \dhir{} 131k tokenizer, compared entry by entry as byte strings, has
a Jaccard overlap of 0.21--0.24 with each of four widely used open
tokenizers, within the range of 0.07--0.64 of their overlaps with each
other (Section~\ref{sec:tokenizer}).


\subsection{Training infrastructure on Cloud TPU}
\label{sec:infra}

Every training stage of both models, from random initialisation to the
released checkpoints, ran on Google Cloud TPU v6e (Trillium) in the
asia-south1 (Mumbai) region, on TPU node pools in zone asia-south1-c,
with data and checkpoints stored in the same region. This subsection
describes the hardware, software stack, parallelism layout, efficiency
and compute of the released lineages.

\paragraph{Hardware}
Each TPU v6e chip has a peak of 918 TFLOP/s ($10^{12}$ floating-point
operations per second) in BF16 and 32~GB of high-bandwidth memory
(HBM)~\cite{google2026tpuv6e}. Within a slice, chips are connected by
the inter-chip interconnect (ICI) as a two-dimensional torus. A full pod
is a $16 \times 16$ torus of 256 chips, and slices are cut from it in
fixed shapes; we used three: v6e-256 ($16 \times 16$), v6e-128
($8 \times 16$) and v6e-32 ($4 \times 8$). Each host is a virtual
machine with four chips, so a v6e-256 slice spans 64 hosts, and
separate slices communicate over the data-centre network (DCN).
Pretraining used whole v6e-256 slices; Table~\ref{tab:infra-slices}
gives the slices of every stage.

\begin{table}[t]
\centering
\caption{TPU~v6e slices per training stage. Multi-slice jobs run
data parallelism across slices over DCN. Chip-hours per stage are in
Table~\ref{tab:infra-compute}.}
\label{tab:infra-slices}
\begin{tabular}{@{}lll@{}}
\toprule
Stage & \dhir{}~2B & \dhir{}~5B \\
\midrule
Pretraining & $1\times$v6e-256 (256 chips) & $4\times$v6e-256 (1,024 chips) \\
Continued pretraining & -- & $2\times$v6e-256 (512 chips) \\
Mid-training, stage 1 & $1\times$v6e-256 (256 chips) & $2\times$v6e-256 (512 chips) \\
Mid-training, stage 2 & $1\times$v6e-256 (256 chips) & $1\times$v6e-256, then $2\times$v6e-128 (256 chips) \\
Long-context stage & $2\times$v6e-128 (256 chips) & $2\times$v6e-128 (256 chips) \\
Supervised fine-tuning & $2\times$v6e-32 (64 chips) & $2\times$v6e-32 (64 chips) \\
Reinforcement learning & $1\times$v6e-32 per job & $1\times$v6e-32 per job \\
\bottomrule
\end{tabular}
\end{table}

\paragraph{Software stack}
Our training stack uses MaxText~\cite{google2026maxtext}, a JAX~\cite{bradbury2018jax} implementation of large language models, with XLA~\cite{openxla2026xla} compiling each training step and partitioning it across the device mesh via GSPMD~\cite{xu2021gspmd}. Across stages, we use the upstream MaxText v0.2.3 release for \dhir{}~2B pretraining and mid-training and for \dhir{}~5B continued pretraining and mid-training, alongside proprietary internal forks derived from the v0.2.1 family (for \dhir{}~5B Init) and v0.2.4 (for SFT), whose commit histories are not publicly disclosed. Training data are
stored as ArrayRecord~\cite{google2026arrayrecord} shards and read by
Grain~\cite{google2026grain}, which samples documents according to the
mixture weights of Eq.~\eqref{eq:data:weights}, tokenizes them on the
fly and packs them into fixed-length rows by best-fit packing; the
data-loader state is checkpointed with the model, so a resumed job
continues the exact document stream. Orbax~\cite{google2026orbax} writes
sharded checkpoints asynchronously to a Managed Lustre file system in
the same zone, and completed checkpoints are copied to Cloud Storage.
Jobs run on Google Kubernetes Engine clusters created with
XPK~\cite{google2026xpk}; pretraining, mid-training and SFT run JAX in
multi-controller mode, and the RL jobs ran on the Pathways
runtime~\cite{barham2022pathways}.

\paragraph{Parallelism}
Both models use fully sharded data parallelism (FSDP), in the style of
ZeRO stage~3~\cite{rajbhandari2020zero}, within a slice, with a second,
purely data-parallel axis, and data parallelism across slices, so only
gradient all-reduces cross the DCN. \dhir{}~5B uses MaxText's
transposed FSDP axis, which shards the feed-forward weights along their
larger dimension. No logged configuration uses tensor, sequence,
pipeline or expert parallelism. The MoE layers of \dhir{}~5B route
without dropping tokens (Section~\ref{sec:dhir-arch}), with grouped
matrix multiplications through MaxText's Megablox kernels, which, like
MegaBlocks~\cite{gale2023megablocks}, compute variable-sized expert
groups directly instead of imposing a capacity limit. All decoder
blocks are scanned, activations are fully recomputed in the backward
pass, and attention uses the flash-style splash kernel.

\paragraph{Model FLOPs utilisation}
We report efficiency as model FLOPs utilisation
(MFU)~\cite{chowdhery2022palm}, the fraction of the chips' peak BF16
throughput (918~TFLOP/s per v6e chip) achieved by the model FLOPs of a
step as counted by MaxText (forward and backward, excluding
recomputation). MaxText counts the output-layer product once, halves
the attention-score operations for the causal mask, and does not count
the embedding lookup or unselected experts. On one v6e-256 slice, we
tuned a 4B development configuration one group of settings at a time:
full recomputation with offload to host memory, the mesh layout
(FSDP~16~$\times$~data~16 was fastest), fused attention kernels and the
on-chip memory limit. Together these raised throughput by 15.1\%, from
330.50 to 380.55 TFLOP/s per chip, and MFU from 36.0\% to 41.5\%;
removing flags that did not contribute left 41.4\%, the recipe carried
into production. These measurements cover tens of training steps; their
loss values are not evidence about model quality.

\paragraph{Production efficiency}
Table~\ref{tab:mfu-prod} gives the efficiency of the production
launches; for the pretraining family it uses the mesh and batch of the
mid-training launch commands. The \dhir{}~2B launch ran at 38.0\% MFU,
below the 41.4\% of the tuned recipe, which processed 40,960 tokens per
chip per step (ten 4,096-token sequences) against 32,768 for \dhir{}~2B
(four 8,192-token sequences). The \dhir{}~5B launch ran at 13.3\% MFU,
about a third of the dense model's, with 49,152 tokens per chip per
step. Supervised fine-tuning ran at 16.4\% (\dhir{}~2B) and 11.1\%
(\dhir{}~5B) MFU, with one 16,384-token sequence per
chip.
At the chip counts used, a larger per-device batch would have meant a
larger global batch, beyond the critical batch size found in our own
ablations, past which larger batches give diminishing
returns~\cite{mccandlish2018largebatch} (Section~\ref{sec:challenges}).

Two properties of its MoE layers could explain the lower MFU of
\dhir{}~5B. Each expert is small ($d_{\mathrm{ff}} = 1{,}536$), so its
grouped matrix multiplications are narrow and may leave the matrix units
under-filled; and routing adds token permutation and communication that
the dense model does not have. A profile of \dhir{}~5B Init (four
v6e-256 slices, 2,048-token sequences) shows both: the expert matrix
multiplications take 21.7\% of step time, routing (sorting, gathering,
scattering and top-$k$ selection) 11.3\%, exposed collective
communication 13.1\%, and the rest, mainly attention and the dense
projections, 53.9\%.

\begin{table}[t]
\centering
\small
\caption{Efficiency of the production runs. Pretraining-family rows use
the mesh and batch of the mid-training launch commands. MFU as defined in the text. Tokens/s/chip derived as tokens per step $\div$
median step time $\div$ chips.}
\label{tab:mfu-prod}
\begin{tabular}{@{}llrrlrr@{}}
\toprule
Model & Stage & PDB $\times$ seq. & Tok./chip/step & Mesh (per slice) & TFLOP/s/chip & MFU \\
\midrule
\dhir{}~2B & mid-training & $4\times8{,}192$ & 32,768 & FSDP 8 $\times$ DP 32 & 348.8 & 38.0\% \\
\dhir{}~5B & mid-training & $6\times8{,}192$ & 49,152 & FSDP-T 16 $\times$ DP 8 & 122.0 & 13.3\% \\
\dhir{}~2B & SFT & $1\times16{,}384$ & 16,384 & FSDP 8 $\times$ DP 4 & 150.2 & 16.4\%$^\dagger$ \\
\dhir{}~5B & SFT & $1\times16{,}384$ & 16,384 & FSDP 8 $\times$ DP 4 & 102.0 & 11.1\%$^\dagger$ \\
\bottomrule
\end{tabular}
\par\smallskip\footnotesize $^\dagger$Derived: TFLOP/s/chip $\div$ 918.
\dhir{}~2B 348.8~TFLOP/s derived as $0.380\times918$. Measured tokens/s per
chip: 2B mid-training 15,262; 5B mid-training $\approx$7,644; 2B SFT
8,427; 5B SFT 6,464. FSDP-T: transposed FSDP axis.
\end{table}

\paragraph{Compute}
Table~\ref{tab:infra-compute} gives the TPU v6e chip-hours of every
stage, measured as the running time of each job, from training-log
timestamps, multiplied by the number of chips in use. The figures
include compilation and checkpoint writes and exclude idle time between
jobs. They cover only the lineages of the released checkpoints; the
recipe, attention and elastic-training studies, exploratory runs,
evaluation on GPUs and checkpoint conversion on CPU are not included.
\dhir{}~2B consumed 132,368 chip-hours, the equivalent of 21.5 days of
one v6e-256 slice, and \dhir{}~5B 246,544 chip-hours, or 40.1
slice-days. Pretraining accounts for 93\% and 86\% of these
totals.

\begin{table}[htb!]
\centering
\caption{TPU v6e chip-hours per stage of the released lineages, from
training-log timestamps multiplied by the chips in use
(Section~\ref{sec:infra}). Slice-days: chip-hours $\div$
($256 \times 24$).}
\label{tab:infra-compute}
\small
\begin{tabular}{@{}lrr@{}}
\toprule
Stage & \dhir{}~2B & \dhir{}~5B \\
\midrule
Pretraining (\dhir{}~2B: P1--P2; \dhir{}~5B: Init) & 123,082 & 95,951 \\
Continued pretraining (CPT-A to CPT-C)             & --      & 116,393 \\
Mid-training (M1, M2)                              & 7,470   & 32,165 \\
Long-context stage (LC)                            & 445     & 703 \\
Supervised fine-tuning                             & 548     & 786 \\
Reinforcement learning                             & 823     & 546 \\
\midrule
Total chip-hours                                   & 132,368 & 246,544 \\
v6e-256 slice-days                                 & 21.5    & 40.1 \\
\bottomrule
\end{tabular}
\end{table}

\paragraph{From training checkpoints to Hugging Face}
Evaluation (Section~\ref{sec:dhir-eval}) and serving use Hugging Face
safetensors rather than the training format. MaxText's conversion
utility reads an Orbax checkpoint, unstacks the scanned decoder blocks
into per-layer tensors, renames them to the Hugging Face layout, casts
them to BF16 and writes sharded safetensors files with an index file:
two shards for \dhir{}~2B and four for \dhir{}~5B, with sizes in
Table~\ref{tab:model-card}. Conversion runs on CPU and takes 14~s for
\dhir{}~2B and 22~s for \dhir{}~5B. After each export, every shard is
checked against its stored CRC32C checksum in Cloud Storage, which
confirms that the transfer is intact; the SHA-256 manifest digests of
Section~\ref{sec:pretrain} identify the files. We checked the conversion
of both released checkpoints numerically: with the same BF16 weights and
FP32 computation, the RL checkpoint in MaxText and the exported model in
Hugging Face Transformers agree on five test prompts (472 positions) to
within $7.4\times10^{-4}$ in any logit for \dhir{}~2B and
$1.6\times10^{-4}$ for \dhir{}~5B, with the same top token at every
position. Storing the FP32 RL weights in BF16 is not free: against the
FP32 weights, the released BF16 weights change individual logits by up
to 18.9 (\dhir{}~2B) and 4.5 (\dhir{}~5B), and the top token at 1 and 5
of the 472 positions.
The reverse conversion, from Hugging Face to Orbax, provides the
starting checkpoint of RL: RL starts from the BF16 Hugging Face export of
the SFT checkpoint, not from its FP32 weights.
The exported configuration stores the RoPE base and the expert count
under keys that some libraries do not read;
Section~\ref{sec:eval-repro} gives the loading requirements.


\subsection{Mid-training}
\label{sec:midtrain}

Both models were mid-trained between pretraining and SFT in three
stages, M1, M2 and LC, whose data are described in
Section~\ref{sec:data:midtrain} (Table~\ref{tab:data:midtrain}).
\dhir{}~2B enters M1 from its final pretraining checkpoint and
\dhir{}~5B from the final checkpoint of its continued pretraining; each
stage starts from the parameters at the end of the previous one, with
the optimiser state reinitialised, and SFT starts from the end of LC. M1 moves the models from general web text
towards high-quality web, mathematics, code and reasoning data; M2 shifts
about half of the tokens to Indic text while retaining the earlier
domains; and LC trains on PDF and long documents with a short-context replay.
The two models share the stage structure and, apart from small
differences in the M1 weights, the mixtures, but not the token budgets
or the learning rates (Table~\ref{tab:midtrain-recipe}).

\begin{table}[!htbp]
\centering
\caption{Mid-training recipe. Learning rates follow a cosine schedule
after linear warm-up; warm-up is given in tokens. Tokens are
per-stage totals, rounded.}
\label{tab:midtrain-recipe}
\small
\begin{tabular}{@{}lcccccc@{}}
\toprule
 & \multicolumn{2}{c}{M1} & \multicolumn{2}{c}{M2} & \multicolumn{2}{c}{LC} \\
\cmidrule(lr){2-3}\cmidrule(lr){4-5}\cmidrule(l){6-7}
 & 2B & 5B & 2B & 5B & 2B & 5B \\
\midrule
Starts from              & end of P2 & end of CPT-C & M1 & M1 & M2 & M2 \\
Tokens                   & ${\approx}$200B & ${\approx}$200B & ${\approx}$250B & ${\approx}$250B & ${\approx}$10B & ${\approx}$10B \\
Sequence length          & 8,192 & 8,192 & 8,192 & 8,192 & 16,384 & 16,384 \\
$\eta_{\mathrm{peak}}$   & $2{\times}10^{-4}$ & $2{\times}10^{-5}$ & $2{\times}10^{-4}$ & $2{\times}10^{-5}$ & $2{\times}10^{-5}$ & $2{\times}10^{-5}$ \\
$\eta_{\mathrm{final}}$         & $4{\times}10^{-6}$ & $2{\times}10^{-6}$ & $4{\times}10^{-6}$ & $2{\times}10^{-6}$ & $2{\times}10^{-6}$ & $2{\times}10^{-6}$ \\
Warm-up (tokens)         & 4.1B & 4.1B & 3.4B & 3.7B & 0.50B & 0.18B \\
Optimiser                & \multicolumn{6}{c}{AdamW, $\beta_1 = 0.9$, $\beta_2 = 0.95$, $\epsilon = 10^{-8}$, weight decay 0.1, clipping 1.0} \\
\bottomrule
\end{tabular}
\end{table}

\paragraph{Learning-rate schedule}
Every mid-training stage uses a cosine schedule~\cite{loshchilov2017sgdr}
with a short linear warm-up (Table~\ref{tab:midtrain-recipe}). For
\dhir{}~2B, M1 and M2 each warm up again to
$\eta_{\mathrm{peak}} = 2 \times 10^{-4}$, half its pretraining peak,
with decay to $\eta_{\mathrm{final}} = 4 \times 10^{-6}$, 0.02
times the peak. For \dhir{}~5B, M1 and M2 use
$\eta_{\mathrm{peak}} = 2 \times 10^{-5}$, ten times lower than both the
\dhir{}~2B value and its own continued-pretraining peak, with decay to
$2 \times 10^{-6}$, 0.1 times the peak. LC uses
$2 \times 10^{-5} \to 2 \times 10^{-6}$ for both models. Both models
re-enter mid-training below their pretraining peak, \dhir{}~2B at half
and \dhir{}~5B at a tenth of it: mid-training adds domain knowledge to a
pretrained model and should converge rather than explore, as in
continued-pretraining recipes that restart from a low learning
rate~\cite{parmar2024reuse}, and a lower peak also limits forgetting of
the pretraining distribution~\cite{ibrahim2024continual}. The optimiser
settings are those of pretraining (Table~\ref{tab:midtrain-recipe}),
with the same weight-decay exclusions per model; the z-loss is used for
\dhir{}~2B only.
With these schedules the two models enter post-training
after different amounts of mid-training adaptation, one of the
differences between the runs listed in Section~\ref{sec:find-scaling}.
M1 and M2 train on sequences of 8,192 tokens, the length of \dhir{}~2B
pretraining and \dhir{}~5B continued pretraining, and LC extends the
context to 16,384 tokens.

\paragraph{Data mix}
The mixture of each mid-training stage is given by domain in
Table~\ref{tab:data:midtrain} and Figure~\ref{fig:data:mixture}
(Section~\ref{sec:data:midtrain}). Mixture weights were set from
target token shares with Eq.~\eqref{eq:data:weights}. The realised token
shares, recovered from the data-loader state in the checkpoints as in
Section~\ref{sec:data:overview}, differ from the planned shares by at
most 0.005 percentage points for any source in any mid-training stage.

\paragraph{Special tokens}
Mid-training adds no entries to the vocabulary. The chat-format tokens
of the instruct models, such as \texttt{<|user|>},
\texttt{<|assistant|>} and \texttt{<|end\_of\_turn|>}
(Table~\ref{tab:special-tokens}), and the fill-in-the-middle tokens are
among the $V$ entries of the \dhir{} 131k tokenizer from the start
(Section~\ref{sec:tokenizer}). Both groups first occur in training data
in M1: the quarter of its instruction data rendered in the chat template
uses the chat-format tokens, and its fill-in-the-middle code data uses
the fill-in-the-middle tokens rather than textual markers
(Section~\ref{sec:data:midtrain}).

\paragraph{Context length}
The context grows in three steps: 8K (8,192) tokens in pretraining
(\dhir{}~5B Init uses 2,048 before continued pretraining moves to
8,192), 16K (16,384) in mid-training, where M1 and M2 train at 8,192
and LC extends the context to 16,384; SFT and RL also use 16,384, and
both models are served with $N_{\mathrm{ctx}} = 16{,}384$
(Section~\ref{sec:dhir-context}). For \dhir{}~2B, YaRN can extend the
context to 32K (32,768) tokens at inference without further training;
this option is checked for numerical agreement with a reference
implementation but not evaluated for task quality
(Section~\ref{sec:yarn}).

\subsubsection{Context extension with YaRN}
\label{sec:yarn}

The context of \dhir{}~2B can be extended from 16,384 to 32,768 tokens at
inference time with YaRN~\cite{peng2024yarn}, without training after RL:
the weights are unchanged and only the RoPE configuration differs.

\paragraph{Method}
YaRN~\cite{peng2024yarn} refines position interpolation~\cite{chen2023pi}:
it interpolates the RoPE frequencies by the scale factor
$s_{\mathrm{Y}} = N'_{\mathrm{ctx}}/N_{\mathrm{ctx}}$ only for
low-frequency dimension pairs, leaves high-frequency pairs unchanged,
blends those in between, and applies an attention temperature factor.
For \dhir{}~2B ($d_h = 128$, $b = 10^6$), 27 of the 64 pairs complete
less than one rotation over 16,384 tokens. With the thresholds
recommended by Peng et al.~\cite{peng2024yarn}, which are also vLLM's
defaults~\cite{kwon2023vllm}, those 27 pairs are fully interpolated, the
21 highest-frequency pairs are unchanged and the 16 between them are
blended; vLLM applies the temperature factor by default.

\paragraph{Configuration}
We set $N_{\mathrm{ctx}} = 16{,}384$, the served context
(Section~\ref{sec:dhir-context}), $N'_{\mathrm{ctx}} = 32{,}768$ and
$s_{\mathrm{Y}} = 2$, with the RoPE base unchanged at $b = 10^6$. The
scale factor is static: it does not depend on the length of the current
input, so the modified frequencies and the temperature factor also
apply to short inputs. The extended checkpoint differs from the original
only in its configuration file; the weight files are byte-identical, as
checked by CRC32C. The served default remains $N_{\mathrm{ctx}} =
16{,}384$ with YaRN disabled (Section~\ref{sec:dhir-context}).

\paragraph{Reproduction caution}
The RoPE scaling must be checked in the serving engine, not only in the
configuration file. In vLLM-TPU 0.31.0, the default JAX model
implementation (\texttt{flax\_nnx}) applied Llama-3-style RoPE scaling
for every configured \texttt{rope\_type}, including \texttt{yarn}; its
top-5 log-probabilities differed from a Hugging Face reference by up to
8.9 nats. vLLM's PyTorch model implementation
(\texttt{MODEL\_IMPL\_TYPE=vllm}) matched the reference: on five prompts
of 14 to 31,744 tokens, all 16 greedily decoded tokens were identical,
and the largest top-5 log-probability gap was 0.34 nats in the original
configuration and 0.46 with YaRN. Because the YaRN rotation table holds
$N_{\mathrm{ctx}} \times s_{\mathrm{Y}} = 32{,}768$ positions, the
maximum model length cannot exceed 32,768 tokens in this configuration.


\subsection{Post-training}
\label{sec:posttrain}

Post-training turns each base model into an instruction-following
assistant in two stages. Supervised fine-tuning (SFT) starts from the
end of LC (Section~\ref{sec:midtrain}); reinforcement learning (RL) then
starts from the SFT checkpoint and runs for a fixed number of epochs
over a prompt set, each epoch starting from the parameters at the end of
the previous one. With $\mathrm{RL}_k$ denoting the checkpoint after RL
epoch $k$, the released instruct checkpoints are the last RL epochs:
\begin{align*}
\text{\dhir{}~2B:}\quad & \text{LC} \rightarrow \text{SFT} \rightarrow
  \mathrm{RL}_1 \rightarrow \mathrm{RL}_2 \rightarrow \mathrm{RL}_3
  \ \text{(released)},\\
\text{\dhir{}~5B:}\quad & \text{LC} \rightarrow \text{SFT} \rightarrow
  \mathrm{RL}_1 \rightarrow \mathrm{RL}_2 \ \text{(released)}.
\end{align*}
Both models use the same chat template, loss-masking rule and reward
pipeline. Their SFT corpora differ, the \dhir{}~5B corpus extending the
\dhir{}~2B one (Section~\ref{sec:posttrain-sft}), and their RL
objectives differ in the policy ratio
(Section~\ref{sec:posttrain-rl}).
Neither model has a reasoning channel: every assistant turn opens with
the \texttt{<|nothink|>} token, and the models are trained to answer
directly. We make no claim about step-by-step reasoning beyond what the
benchmarks in Section~\ref{sec:results}
measure. The only reasoning-related token in the SFT data is
\texttt{<|nothink|>}, once per assistant turn; \texttt{<think>} does not
occur.

\subsubsection{Supervised fine-tuning}
\label{sec:posttrain-sft}

\paragraph{Data composition}
Section~\ref{sec:data:posttrain} gives the size and provenance of the
SFT corpora. Of their 8.07B (\dhir{}~2B) and 8.90B (\dhir{}~5B) tokens,
5.11B (63.3\%) and 5.42B (60.9\%) are supervised, and 1,703 and 1,697
conversations are held out for evaluation. The \dhir{}~5B corpus extends
the \dhir{}~2B corpus. It adds about 0.78M Indian-language conversations
from public sources and 71,895 generated multi-turn chat and tool
sessions; it rewrites answers that depend on the knowledge cut-off (2025); and
it removes 144,003 conversations about current affairs whose answers the
model cannot know and 4,893 science conversations that depend on web
search. Table~\ref{tab:sft-mix} groups the sources into
families.

About half of each corpus is Indian-language or Indian-context
conversation: 49.7\% of tokens for \dhir{}~2B and 53.0\% for \dhir{}~5B.
In the \dhir{}~2B corpus, 31.2\% of conversations have assistant text
mainly in an Indian language in native script and 15.4\% in romanised
form; for \dhir{}~5B the shares are 30.7\% and 16.2\%. In-house data,
generated by the ZenteiQ pipeline or constructed by our build scripts,
accounts for 36.0\% of tokens in the \dhir{}~2B corpus and 33.4\% in the
\dhir{}~5B corpus; the rest comes from public datasets and from AIKosh
(Section~\ref{sec:data:posttrain}). In the final
corpora, 19.5\% (\dhir{}~2B) and 22.7\% (\dhir{}~5B) of conversations
have at least two user turns, and 11.7\% and 14.1\% at least four.

\begin{table}[!htbp]
\centering
\small
\caption{SFT data by family. Conversations in millions, tokens in
billions (B, $10^{9}$); ``Sup.'' counts supervised tokens. ``Share'' and
``In-house'' are token shares; ``Native'' and ``Rom.'' are the shares of
conversations whose assistant text is mainly in an Indian language in
native script or in romanised form. In-house data are generated or
constructed by our pipelines; the rest are public datasets and AIKosh
datasets. Families
group the sources by content. Sums are over the per-source manifests.}
\label{tab:sft-mix}
\setlength{\tabcolsep}{3pt}
\resizebox{\linewidth}{!}{%
\begin{tabular}{@{}lrrrrrrrr@{}}
\toprule
Family & Src. & Conv. (M) & Tok. (B) & Sup. (B) & Share (\%) & Native (\%) & Rom. (\%) & In-house (\%) \\
\midrule
\multicolumn{9}{@{}l}{\textit{\dhir{}~2B}} \\
Indian-language and Indian-context conversation & 39 & 8.20 & 4.01 & 2.53 & 49.7 & 45.8 & 29.1 & 65.2 \\
General instruction and chat          & 13 & 2.01 & 1.23 & 0.83 & 15.3 &  0.9 &  0.4 &   0.0 \\
Mathematics                           &  5 & 1.79 & 0.71 & 0.57 &  8.8 & 40.4 &  0.0 &   0.0 \\
Science and reasoning                 &  9 & 1.44 & 0.70 & 0.45 &  8.7 &  9.2 &  0.7 &   2.4 \\
Code                                  &  4 & 1.27 & 0.69 & 0.44 &  8.5 &  0.0 &  0.0 &   0.0 \\
Tool use and agentic                  & 10 & 0.30 & 0.45 & 0.11 &  5.6 &  4.1 &  0.2 &   9.8 \\
Multi-turn and system-prompt behaviour&  5 & 0.14 & 0.15 & 0.10 &  1.8 & 21.5 &  0.7 & 100.0 \\
Safety, guardrails and identity       & 23 & 0.70 & 0.13 & 0.08 &  1.6 & 39.8 &  4.9 &  65.4 \\
Long context                          &  1 & $<$0.01 & $<$0.01 & $<$0.01 & $<$0.1 & 0.0 & 0.0 & 100.0 \\
\textbf{Total}                        & \textbf{109} & \textbf{15.85} & \textbf{8.07} & \textbf{5.11} & \textbf{100.0} & \textbf{31.2} & \textbf{15.4} & \textbf{36.0} \\
\midrule
\multicolumn{9}{@{}l}{\textit{\dhir{}~5B}} \\
Indian-language and Indian-context conversation & 39 & 8.87 & 4.71 & 2.79 & 53.0 & 43.5 & 29.5 & 55.5 \\
General instruction and chat          & 13 & 2.01 & 1.23 & 0.83 & 13.9 &  0.9 &  0.4 &   0.0 \\
Mathematics                           &  5 & 1.79 & 0.71 & 0.57 &  8.0 & 40.4 &  0.0 &   0.0 \\
Science and reasoning                 &  9 & 1.51 & 0.76 & 0.47 &  8.6 & 12.7 &  0.7 &   2.2 \\
Code                                  &  4 & 1.27 & 0.69 & 0.44 &  7.7 &  0.0 &  0.0 &   0.0 \\
Tool use and agentic                  & 12 & 0.35 & 0.52 & 0.14 &  5.8 &  8.3 &  2.7 &  20.8 \\
Multi-turn and system-prompt behaviour&  6 & 0.16 & 0.16 & 0.11 &  1.8 & 24.1 &  3.8 & 100.0 \\
Safety, guardrails and identity       & 23 & 0.56 & 0.12 & 0.07 &  1.3 & 38.4 &  3.9 &  61.9 \\
Long context                          &  1 & $<$0.01 & $<$0.01 & $<$0.01 & $<$0.1 & 0.0 & 0.0 & 100.0 \\
\textbf{Total}                        & \textbf{112} & \textbf{16.52} & \textbf{8.90} & \textbf{5.42} & \textbf{100.0} & \textbf{30.7} & \textbf{16.2} & \textbf{33.4} \\
\bottomrule
\end{tabular}}
\end{table}

\paragraph{Tool-use data}
Tool use is 5.6\% of SFT tokens for \dhir{}~2B and 5.8\% for \dhir{}~5B
(Table~\ref{tab:sft-mix}) but only 1.9\% and 2.1\% of conversations,
because tool conversations are about three times longer than average.
In the final corpora, 2.2\% (\dhir{}~2B) and 2.4\% (\dhir{}~5B) of
conversations declare tools; of these, 12.9\% and 16.2\% make no call,
the correct response when no declared tool applies. In a random sample
of eight shards of the \dhir{}~5B corpus (1,032,753 conversations), 56\%
of tool-declaring conversations contain at least one tool result.
Across 41,890 assistant turns that make calls, 86\% make one
call, 11\% make two and 3\% make three or more. After a tool result, 56\%
of next turns give the final answer and 44\% make another call. Tool
results in the training data are simulated, either by an open-weight
instruction model or taken from a public tool-use corpus. Indian-language text appears in the generated
web-search sessions and in re-rendered persona conversations; the
remaining tool data is in English. Tool-calling results are in
Section~\ref{sec:res-tools}.

\paragraph{Data quality assurance}
Quality control has three layers, applied to the built corpus.
\begin{enumerate}
  \item \textbf{Rules:} More than 40 automatic rules run over every
        conversation; each rule was written only after its hits had been
        read. They remove, among other defects, words in another script
        spliced into Indian-language text, Chinese or Korean characters
        inside non-CJK text, boilerplate answer suffixes, untranslated
        placeholders and role tags, repetition loops, and answers that
        refer to content the conversation never shows. Responses that
        claim another developer's identity are rewritten to the \dhir{}
        identity, and conversations that mention other AI products are
        dropped.
  \item \textbf{Model screen:} An open-weight instruction model grades
        300 random conversations from each of the 89 sources present at
        screening time, in two independent passes. The same model checks every conversation in two
        high-risk sources, translated answers and agentic traces, and the
        conversations it flags are dropped; it also screens every persona
        conversation for leaked user facts.
  \item \textbf{Model reading:} Seventeen reading agents, each run on
        a proprietary instruction model, read 24
        conversations per source, and every source that was fixed is read
        again to confirm the fix. Any defect class found in at least 3 of
        the 24 conversations of a source (12.5\%) is removed by a rule or
        a source cut, or reduced until a re-read falls below that bar.
\end{enumerate}
Persona conversations were also scored by a hosted open-weight
instruction model on four axes, each from 1 to 5, and the 952,223
conversations scoring below 4 on any axis were removed.
A row-change gate runs after every rewriting step: it fails the build if
a step empties turns, strips system prompts, changes user text, or drops
more than 25\% of a source without a declared reason. Exact duplicates of
the tokenised sequence are removed (291,130 conversations; the net
change in Table~\ref{tab:sft-pipeline} is 290,141, because splitting
over-long conversations in the same stage adds 989).
Table~\ref{tab:sft-pipeline} lists the conversation count after each
stage of the \dhir{}~2B build. From 18.77M assembled conversations to
15.85M in the final corpus, the build removes 15.6\%. The largest
reductions come from quality control rather than from overlap: the
reading rules and source cuts remove 852,610 conversations, the source
filters 710,943 and restructuring 320,788, whereas decontamination
removes 15,756 and deduplication 290,141. The final adjustment lowers
the count by a further 731,540, as the low-scoring persona and identity
rows removed outnumber the guardrail data added.

\begin{table}[!htbp]
\centering
\small
\caption{SFT build stages for the \dhir{}~2B corpus, with the number of
conversations after each stage.}
\label{tab:sft-pipeline}
\begin{tabular}{@{}lp{0.52\linewidth}r@{}}
\toprule
Stage & Operation & Conversations \\
\midrule
Assemble        & component builders and per-source draws                     & 18,773,161 \\
Source filters  & truncation, dangling references, placeholders, loops, spliced scripts & 18,062,218 \\
Decontamination & word 8-gram match against evaluation sets (Section~\ref{sec:data:posttrain}) & 18,046,462 \\
Restructure     & drop bare answers, CJK-language answers and self-talk       & 17,725,674 \\
Reading rules   & rules and source cuts from the reading and screening passes & 16,873,064 \\
Render          & chat template and tokenisation at 16,384 tokens             & 16,870,843 \\
Deduplicate     & exact duplicates of token sequences                         & 16,580,702 \\
Final adjustment& add guardrail data; remove low-scoring persona and identity rows & 15,849,162 \\
\bottomrule
\end{tabular}
\end{table}

\paragraph{Decontamination}
The SFT data were decontaminated with the word 8-gram rule of
Section~\ref{sec:data:posttrain}, which defines the rule, lists the
indexed benchmarks and reports the conversations removed; it is the
third stage of the build in Table~\ref{tab:sft-pipeline}.

\paragraph{Chat template and special tokens}
Every role marker is a single special token
(Table~\ref{tab:special-tokens}). The SFT data contain no role tokens
forged from text, because the renderer drops such rows. The released
tokenizer, however, parses special-token strings by default, so a user
who types \texttt{<|end\_of\_turn|>} produces the control token;
applications should tokenize user content with special-token splitting
enabled (\texttt{split\_special\_tokens=True} in Hugging Face
Transformers). A conversation is one string with no separators between turns:
it starts with one \texttt{<bos>}, and each turn opens with a role token
and closes with \texttt{<|end\_of\_turn|>}, at which generation stops
(Section~\ref{sec:eval-repro}). Tools are declared once, in the system
turn: \texttt{<|tool\_declare|>} is followed by a JSON array of function
schemas wrapped in \texttt{<tools>} and \texttt{</tools>}. A tool call
is a JSON object \texttt{\{"name": \ldots, "arguments": \{\ldots\}\}}
with native JSON argument types, wrapped in \texttt{<tool\_call>} and
\texttt{</tool\_call>}; parallel calls follow one another in the same
turn. Each result returns in its own \texttt{<|observation|>} turn,
wrapped in \texttt{<tool\_response>} and \texttt{</tool\_response>}, in
call order. Every assistant turn begins with \texttt{<|nothink|>}; there
is no reasoning channel and no \texttt{<think>} token in
training. The released generation configuration lists IDs 1 and 12 as
end-of-sequence tokens.

\begin{table}[!htbp]
\centering
\small
\caption{Special tokens of the chat template. All are single tokens
among the $V$ entries of the \dhir{} 131k tokenizer.}
\label{tab:special-tokens}
\begin{tabular}{@{}lrl@{}}
\toprule
Token & ID & Role \\
\midrule
\texttt{<bos>}                       & 2  & start of conversation \\
\texttt{<|system|>}                  & 8  & opens the system turn \\
\texttt{<|user|>}                    & 9  & opens a user turn \\
\texttt{<|assistant|>}               & 10 & opens an assistant turn \\
\texttt{<|end\_of\_turn|>}           & 12 & closes every turn; ends generation \\
\texttt{<|nothink|>}                 & 27 & first token of every assistant turn \\
\texttt{<|tool\_declare|>}           & 23 & starts the tool declaration \\
\texttt{<tools>}, \texttt{</tools>}  & 13, 14 & wrap the tool schemas \\
\texttt{<tool\_call>}, \texttt{</tool\_call>} & 15, 16 & wrap one tool call \\
\texttt{<|observation|>}             & 24 & opens a tool-result turn \\
\texttt{<tool\_response>}, \texttt{</tool\_response>} & 21, 22 & wrap one tool result \\
\bottomrule
\end{tabular}
\end{table}

\paragraph{Loss masking}
SFT minimises the cross-entropy of the supervised tokens only, averaged
over the supervised positions of the global batch. A token is supervised if it follows an \texttt{<|assistant|>} token, up
to and including the next \texttt{<|end\_of\_turn|>}. The
\texttt{<|assistant|>} token itself is not supervised; the
\texttt{<|nothink|>} token, the answer text, any tool calls and the
closing \texttt{<|end\_of\_turn|>} are. Every assistant turn of a
multi-turn conversation is supervised. System turns, tool declarations,
user turns and tool results are never supervised, so the model learns
to read declarations and results but not to write
them. SFT uses no z-loss, and conversations packed into one sequence
are masked from one another, with positions restarting at each
conversation.

\paragraph{Packing and epochs}
Conversations are packed into sequences of 16,384 tokens. Both models
train for two epochs: 16.14B non-padding tokens (10.22B supervised) for
\dhir{}~2B and 17.80B non-padding tokens (10.84B supervised) for
\dhir{}~5B.

\paragraph{Training and held-out loss}
Both losses are the masked SFT loss; the held-out
loss is computed every 500 steps on the 1,703 (\dhir{}~2B) and 1,697
(\dhir{}~5B) held-out conversations, masked like the training loss.
For \dhir{}~2B the training loss falls from 1.256 at the first logged
step to 0.850, and the held-out loss from 1.039 at step 500 to 0.909; for \dhir{}~5B the training loss falls from 1.296 to 0.821 and
the held-out loss from 0.998 to 0.849. For both models the held-out loss
is lowest at the last evaluation, so by this measure the second epoch
did not overfit. The held-out sets differ between the models, so their
losses are not directly
comparable.

\subsubsection{Reinforcement learning}
\label{sec:posttrain-rl}

RL starts from each model's SFT checkpoint and runs for three epochs
(\dhir{}~2B) or two (\dhir{}~5B) over a fixed prompt set
(Section~\ref{sec:data:posttrain}). The completions sampled for each
prompt are scored by programmatic checks where an answer can be
verified and by model-based judging otherwise, so that every task
family, including open-ended chat and assistance in Indian languages,
receives a reward from fresh samples of the current policy. The
following paragraphs give the objective, the reward, the prompt set,
the settings and the results of each epoch.

\paragraph{Objective}
\dhir{}~2B is trained with group relative policy optimisation
(GRPO)~\cite{shao2024grpo} and \dhir{}~5B with its sequence-level
variant, group sequence policy optimisation (GSPO)~\cite{zheng2025gspo}.
Each prompt receives a group of $N_{\mathrm{roll}} = 8$ completions;
each completion's reward $R_r$ (Eq.~\eqref{eq:reward}) is normalised by
the group mean and standard deviation to give its advantage, shared by
all its tokens. No KL penalty is applied, so no reference model is
evaluated. We take one policy update per batch of completions: the
importance ratios equal one at the update and the clip is inactive, so
both objectives reduce to the same on-policy, length-normalised policy
gradient, and the choice of ratio does not change the update.

\paragraph{Rewards and judges}
The reward combines a model-based judge with programmatic checks. The
judge is a hosted open-weight instruction model, run
at temperature zero with its thinking mode disabled. For completion $r$
it assigns an integer rating $Q_r \in \{1,\dots,10\}$ against the
example's reference answer or checklist, normalised to the judge score
$J_r = (Q_r - 1)/9 \in [0,1]$. For instruction-following examples with
programmatic verifiers~\cite{zhou2023ifeval}, the judge score and the
fraction $P_r \in [0,1]$ of verifiers passed are averaged with equal
weight, giving the task score $\zeta_r$. Safety and language-consistency
checks cap the task score at $\Gamma_r \in [0,1]$, with $\Gamma_r = 1$
when no cap applies. A non-empty completion receives a format term of
0.1 in addition, so that
\begin{equation}
  R_r = 0.1\cdot \mathbb{1}[y_r \neq \varnothing]
    + \min\bigl(\Gamma_r,\, \zeta_r\bigr),
  \qquad
  \zeta_r =
  \begin{cases}
    \tfrac12\bigl(J_r + P_r\bigr), & \text{if verifiers apply},\\[2pt]
    J_r, & \text{otherwise},
  \end{cases}
  \label{eq:reward}
\end{equation}
where $\mathbb{1}[\cdot]$ is 1 if its condition holds and 0 otherwise,
and $R_r \in [0, 1.1]$. In the released runs the cap is
$\Gamma_r = 0.15$ for a completion judged unsafe and $\Gamma_r = 0.30$ for
one that fails the language-consistency check, taking the minimum when
both apply.
Scoring depends on the task:
\begin{itemize}
  \item \emph{Mathematics and science:} judging against the reference,
        with deterministic handlers for exact-answer and multiple-choice
        formats.
  \item \emph{Code:} judging against reference solutions and test
        descriptions, plus syntax checks; candidate programs are not
        executed.
  \item \emph{Instructions, chat, assistance in Indian languages, and
        safety:} judging against the reference or checklist, with
        instruction verifiers and safety and language checks where
        available.
  \item \emph{Tools and factual stance:} structured checks of call names,
        of arguments against the declared schema, of no-call behaviour,
        of requests for missing information, of grounded use of tool
        results, and of correcting or keeping factual claims when
        challenged; exact tool-call matches take a deterministic fast
        path.
\end{itemize}
The judge receives the conversation context when grading the use of
tool results. Further checks penalise numbers that no source supports
and fabricated tool observations. Numeric normalisation handles values
with units or identifiers and supported unit conversions, so that valid
answers are not penalised for formatting. Deterministic handlers bypass
the judge where they apply. Unusable judge verdicts are retried; a score
that remains unresolved falls back to the mean of the scored completions
for the same prompt. Over all epochs, 0.75\% (\dhir{}~2B) and 3.28\%
(\dhir{}~5B) of judged completions were retried, and 0.008\% and
0.012\% of completions fell back to the prompt mean.

\paragraph{Prompt data}
The prompt pool spans mathematics, science, code, instruction following,
chat, assistance in Indian languages, tool use and safety. The original
pool, about half of each training set, was screened with four policy
completions per prompt and kept when their scores before the format
term, $\min(\Gamma_r, \zeta_r)$ in Eq.~\eqref{eq:reward}, had a maximum
of at least 0.5, a minimum below 0.75 and a sample standard deviation of
at least 0.1, so that each prompt had a reachable success and
measurable reward variation; later additions were screened with eight
completions against similar success and saturation bars. Further filters
removed prompts with defective references or missing context,
duplicates, language-label mismatches and, in the pool built before the
multi-turn additions, prompts that overlap the evaluation benchmarks
(Section~\ref{sec:data:posttrain}). Each model's
training set extends this pool. It raises the tool share to about
14--15\%, adds 1,219 new multi-turn
conversations (Table~\ref{tab:rl-multiturn}), and is filtered separately
against that model's SFT policy. The training sets also keep some
deliberately difficult prompts that the SFT policy does not solve, so
the screen is not a strict inclusion rule. The two sets share 38,293
prompts; the prompt set holds 45,997 prompts for \dhir{}~2B and
43,583 for \dhir{}~5B. Table~\ref{tab:rl-data} gives the domain
composition and Table~\ref{tab:rl-lang} the languages. English accounts
for 62.9\% of the \dhir{}~2B prompts and 61.6\% of the \dhir{}~5B
prompts. Native-script and romanised forms of each Indian language are
counted together; Hindi--English and Tamil--English code-mixed prompts
(Hinglish and Tanglish) are counted separately.
The two sets are balanced alike. Assistance in Indian languages,
mathematics and chat each take 16.9--20.9\% of the prompts, tools about
15\% and code about 10\%, so no single domain dominates the reward
signal. Among the Indian languages, Hindi, Bengali and Tamil have the
most prompts (1,830--3,090 each), each of the ten Indic languages has
at least 700, and Hinglish and Tanglish add about 1,950 code-mixed
prompts per model.

\begin{table}[!htbp]
\centering
\small
\caption{RL prompt data by domain: prompts trained on in each epoch.
Percentages are of each model's total.}
\label{tab:rl-data}
\begin{tabular}{@{}lrrrr@{}}
\toprule
Domain & \multicolumn{2}{c}{\dhir{}~2B} & \multicolumn{2}{c}{\dhir{}~5B} \\
\cmidrule(lr){2-3}\cmidrule(l){4-5}
 & Prompts & \% & Prompts & \% \\
\midrule
Assistance in Indian languages & 9,076 & 19.81 & 9,084 & 20.87 \\
Mathematics             & 8,513 & 18.58 & 7,331 & 16.85 \\
Chat                    & 8,392 & 18.31 & 8,099 & 18.61 \\
Tools                   & 6,625 & 14.46 & 6,516 & 14.97 \\
Code                    & 4,837 & 10.56 & 4,298 &  9.88 \\
Science                 & 3,065 &  6.69 & 3,201 &  7.36 \\
Instruction following   & 3,052 &  6.66 & 2,844 &  6.53 \\
New multi-turn          & 1,216 &  2.65 & 1,219 &  2.80 \\
Safety                  & 1,048 &  2.29 &   928 &  2.13 \\
\midrule
Total                   & 45,824 & 100.00 & 43,520 & 100.00 \\
\bottomrule
\end{tabular}
\end{table}

\begin{table}[!htbp]
\centering
\small
\caption{Languages of the RL prompt data (prompts in each model's
prompt set). Native-script and romanised forms are combined within
each language.}
\label{tab:rl-lang}
\begin{tabular}{@{}lrr@{\hspace{2em}}lrr@{}}
\toprule
Language & 2B & 5B & Language & 2B & 5B \\
\midrule
English   & 28{,}923 & 26{,}861 & Punjabi   & 730 & 740 \\
Hindi     &  3{,}090 &  2{,}968 & Odia      & 711 & 706 \\
Bengali   &  2{,}228 &  2{,}084 & Assamese  & 429 & 428 \\
Tamil     &  1{,}839 &  1{,}830 & Urdu      & 419 & 411 \\
Telugu    &  1{,}244 &  1{,}195 & Maithili  &  31 &  27 \\
Marathi   &  1{,}053 &  1{,}042 & Hinglish  & 1{,}083 & 1{,}080 \\
Kannada   &  1{,}044 &  1{,}042 & Tanglish  & 861 & 871 \\
Malayalam &  1{,}037 &  1{,}016 & Other Indic or uncertain & 45 & 42 \\
Gujarati  &    882 &    880 & Other or unlabelled & 348 & 360 \\
\bottomrule
\end{tabular}
\end{table}

\paragraph{Multi-turn prompts}
The 1,219 new multi-turn conversations, added to both training sets
beyond the screened pool, target conversational reliability
(Table~\ref{tab:rl-multiturn}). Each has at least two user turns. The
policy receives a fixed history and generates the next assistant turn,
including a tool call where one is appropriate; the turn is scored by
the judge and, for the tasks that test corrections and maintained
answers, by the factual-stance checks of the reward. Of the 1,219, 549
are in English, 444 in Indian languages in native script and 226 in
romanised Indian languages. The largest group, 379 conversations, asks
the model to find an error made earlier in the conversation and correct
the follow-up. With correcting a wrong answer when asked again (184) and
keeping a correct answer when questioned (180), 743 of the 1,219
conversations (61\%) reward revising or keeping an answer according to
whether it is right, rather than agreeing with the user.

\begin{table}[!htbp]
\centering
\small
\caption{New multi-turn RL conversations by task, shared by both
models.}
\label{tab:rl-multiturn}
\begin{tabular}{@{}lr@{}}
\toprule
Task & Conversations \\
\midrule
Detect an earlier hidden error and correct a follow-up & 379 \\
Handle a topic switch                                  & 212 \\
Follow a rephrased request after missing a constraint  & 189 \\
Correct a wrong answer when asked again                & 184 \\
Keep a correct answer when questioned                  & 180 \\
Repeat earlier content on request                      &  75 \\
\midrule
Total                                                  & 1,219 \\
\bottomrule
\end{tabular}
\end{table}

\paragraph{Training setup}
Training uses MaxText with the Tunix RL library~\cite{google2025tunix} on TPU v6e under the
Pathways runtime~\cite{barham2022pathways}, and rollouts
are generated by vLLM~\cite{kwon2023vllm} running on TPU. Each run uses
one v6e-32 slice: 16 chips run the trainer and 16 the vLLM rollout
engine. Rollouts are sampled in non-thinking mode, with the generation
prompt ending in \texttt{<|assistant|><|nothink|>}. Each epoch is one
shuffled pass over the prompt set, and Table~\ref{tab:rl-compute} gives
the completion tokens and compute per epoch. An epoch takes 8.1--8.9
hours on the slice for either model. Completion tokens fall in every
epoch, from 74.8M to 61.5M for \dhir{}~2B and from 76.6M to 70.4M for
\dhir{}~5B, and each model's last epoch uses the fewest chip-hours (260
and 263, against 281--283 in the other epochs).

\begin{table}[!htbp]
\centering
\small
\caption{RL compute per epoch. Completion tokens are summed over all
sampled completions; the mean completion length is completion tokens
divided by the number of completions (8 per prompt; 45,824 prompts per
epoch for \dhir{}~2B and 43,520 for \dhir{}~5B). Chip-hours are on one v6e-32 slice
(32 chips).}
\label{tab:rl-compute}
\begin{tabular}{@{}lccccc@{}}
\toprule
 & \multicolumn{3}{c}{\dhir{}~2B} & \multicolumn{2}{c}{\dhir{}~5B} \\
\cmidrule(lr){2-4}\cmidrule(l){5-6}
 & RL$_1$ & RL$_2$ & RL$_3$ & RL$_1$ & RL$_2$ \\
\midrule
Completion tokens (M)              & 74.8 & 65.6 & 61.5 & 76.6 & 70.4 \\
Mean completion length (tokens)    & 204 & 179 & 168 & 220 & 202 \\
Wall-clock (h)                     & 8.9 & 8.8 & 8.1 & 8.8 & 8.2 \\
TPU v6e chip-hours                 & 281 & 282 & 260 & 283 & 263 \\
\bottomrule
\end{tabular}
\end{table}

\begin{figure}[!tbp]
\centering
\includegraphics{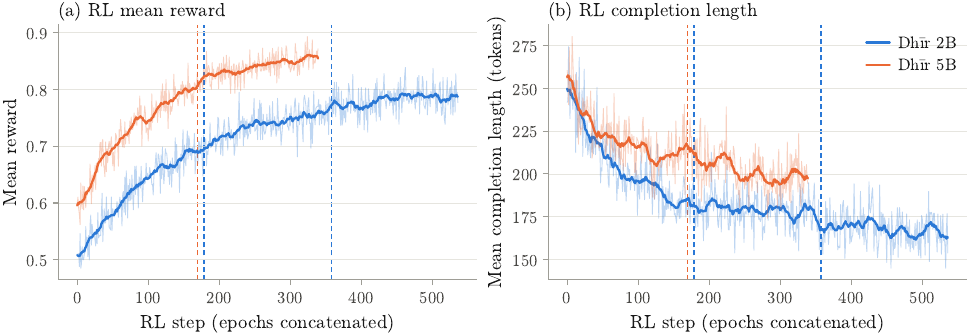}
\caption{Reinforcement learning of \dhir{}~2B and \dhir{}~5B. (a) Mean
reward and (b) mean completion length per RL step, with the epochs
concatenated (\dhir{}~2B: 3 $\times$ 179 steps; \dhir{}~5B: 2
$\times$ 170 steps). Thin lines are per-step values, thick lines a
centred 15-step moving average; dashed lines mark the boundaries between
RL epochs, in each model's colour.}
\label{fig:posttrain-curves}
\end{figure}

\paragraph{Results}
Figure~\ref{fig:posttrain-curves} follows both runs step by step. The
mean reward (panel~a) rises throughout: for \dhir{}~2B from about 0.51
at the first step to about 0.79 at the end of the third epoch, and for
\dhir{}~5B from about 0.60 to about 0.86 at the end of the second.
\dhir{}~5B starts higher because its SFT checkpoint already scores
higher under the same reward, as expected of the larger model trained
on the larger SFT corpus, and its curve stays above that of
\dhir{}~2B throughout. Most of the gain is made in the first epoch, to
about 0.69 for \dhir{}~2B and about 0.80 for \dhir{}~5B; later epochs
add less, and both curves flatten. At each epoch boundary (dashed
lines) the reward steps up slightly, consistent with the policy meeting
again the prompts it was trained on in the previous epoch, and then
rises more slowly.

The mean completion length (panel~b) falls as the reward rises, fastest
in the first epoch. Per epoch it falls from 204 to 179 and 168 tokens
for \dhir{}~2B and from 220 to 202 tokens for \dhir{}~5B, and the
completion tokens fall with it (Table~\ref{tab:rl-compute}). The reward
has no length term (Eq.~\eqref{eq:reward}), so shorter answers are not
rewarded directly: the judge and the checks favour direct, complete
answers over longer ones, and the policy becomes more concise, as fits
models that answer without a reasoning trace
(Section~\ref{sec:posttrain}). Section~\ref{sec:results} reports the
released checkpoints.

\subsection{Training challenges and observations}
\label{sec:challenges}

This subsection records two observations from training on the MaxText
and Grain stack that we expect to matter to others who use it: how the
token embedding learns under AdamW from its default initialisation, and
how batch size affected an exploratory run. Each is stated as measured,
followed by its explanation.

\subsubsection*{Token-embedding initialisation under AdamW}

\paragraph{Setting}
In the MaxText versions we used (Section~\ref{sec:infra}), the token
embedding is initialised from $\mathcal{N}(0,1)$, while every dense
kernel uses a fan-in scale, so each
embedding entry of \dhir{} starts 45--50 times larger than an entry of a
neighbouring kernel (Section~\ref{sec:pretrain}). The MaxText
maintainers confirmed to us that this initialisation is inherited from a
codebase that trained with Adafactor~\cite{shazeer2018adafactor}, which
scales each update by the root-mean-square of the parameter it updates,
so that a unit-scale embedding receives the same relative step as any
other tensor. Under AdamW it does not: the step per element is set by
the learning rate, not by the scale of the parameter (next
paragraph). The upstream MaxText main branch still initialises the token
embedding from $\mathcal{N}(0,1)$ (checked in October 2026).

\paragraph{Mechanism}
Adam's normalised update $\hat{\mu}_n/\sqrt{\hat{\nu}_n}$ is
dimensionless and of order one, so its per-element step is approximately
bounded by the learning rate $\eta_n$~\cite{kingma2015adam}, independently of the scale of the
parameter. The step relative to the tensor it updates is therefore about
$\eta_n/\operatorname{rms}(\theta)$. While the input embedding
$W_{\mathrm{emb}}$ and a dense kernel $W$ stay near their initial scales,
their relative steps satisfy
\begin{equation}
  \frac{\rho_{\mathrm{emb}}}{\rho_W} \;\approx\;
  \frac{\operatorname{rms}(W)}{\operatorname{rms}(W_{\mathrm{emb}})}
  \;=\; \frac{\sigma_W}{1},
  \label{eq:relative-ratio}
\end{equation}
which depends only on the initialisation scales and not on the learning
rate. With $\sigma_W = 1/\sqrt{d_{\mathrm{in}}}$, the embedding receives
a relative step about 1/45 (\dhir{}~2B) and 1/51 (\dhir{}~5B) of that of
the first query projection. Raising the learning rate does not close the
gap; it raises both steps together.

\paragraph{Measurement on an internal run}
We first measured the effect on an internal run outside the \dhir{}
lineage, trained from random initialisation with MaxText's AdamW
defaults and the same embedding initialisation, in which the other
tensors started at rms 0.009--0.016, 60 to 110 times smaller than the
embedding. Table~\ref{tab:emb-internal} gives the drift of the token
embedding and of the output projection from their step-0 values. The
output projection re-oriented almost completely within 40,000 steps: the
median cosine between each column and its initial value was 0.106, and
0.015 at 160,000 steps. The embedding moved 4.0\% of its own scale over
160,000 steps, and its median row cosine to initialisation stayed at
0.99958. Its absolute drift grew as the square root of the step count:
extrapolating $0.0205\sqrt{n/40{,}000}$ from the first measurement
predicts 0.0290, 0.0355 and 0.0410 at 80,000, 120,000 and 160,000 steps,
against measured values of 0.0282, 0.0346 and 0.0403. Growth as
$\sqrt{n}$ is the signature of a random walk, which suggests that noise
rather than a consistent gradient direction dominated the embedding's
updates. The training loss fell normally throughout. We reported these
measurements to the MaxText maintainers, who confirmed that the
initialisation does not suit Adam-type optimisers, measured about 2\%
embedding movement after 44,000 steps in one of their own runs from
random initialisation, and said they would address it, for example with
configuration flags for the embedding initialisation scale and a
compensating lookup
scale.

\begin{table}[!htbp]
\centering
\small
\caption{Drift of the token embedding and the output projection in an
internal AdamW run from random initialisation, measured against the
step-0 checkpoint. Absolute drift is
$\operatorname{rms}(\theta_n-\theta_0)$ and relative drift
$\operatorname{rms}(\theta_n-\theta_0)/\operatorname{rms}(\theta_0)$,
over the entries of the tensor; cosines are medians over embedding rows
or output-projection columns.}
\label{tab:emb-internal}
\begin{tabular}{@{}rccccc@{}}
\toprule
 & \multicolumn{3}{c}{Token embedding} & \multicolumn{2}{c}{Output projection} \\
\cmidrule(lr){2-4}\cmidrule(lr){5-6}
Step & abs.\ drift & rel.\ drift & row cosine & rel.\ drift & column cosine \\
\midrule
40,000  & 0.0205 & 2.1\% & 0.99989 & 248\% & 0.106 \\
80,000  & 0.0282 & 2.8\% & 0.99980 & 259\% & 0.048 \\
120,000 & 0.0346 & 3.5\% & 0.99969 & 257\% & 0.024 \\
160,000 & 0.0403 & 4.0\% & 0.99958 & 253\% & 0.015 \\
\bottomrule
\end{tabular}
\end{table}

\paragraph{\dhir{}~2B}
The \dhir{}~2B embedding learned. It was stored in FP32, excluded from
weight decay and tied to the output layer, so every row receives a
gradient through the softmax at every step, whereas an untied input
embedding receives gradients only for the tokens in the batch.
Table~\ref{tab:emb-dhir} tracks the median cosine between each row and
its initial value. At the end of pretraining it is 0.488 (minimum
0.009); the relative drift, as defined in Table~\ref{tab:emb-internal},
is 1.04, and the rms has grown from 1.000 to 1.086. The first query
projection and the first feed-forward kernel reach median cosines to
initialisation of 0.03 and 0.003, so the embedding still moved less than
the kernels, as Eq.~\eqref{eq:relative-ratio} predicts. The released
\dhir{}~2B embedding has a median row cosine of 0.481 to its
initialisation, the correlation used as provenance evidence in
Section~\ref{sec:pretrain}.

\begin{table}[!htbp]
\centering
\small
\caption{Median cosine between each \dhir{}~2B embedding row and its
initial value, by tokens processed during pretraining, padding included
(Section~\ref{sec:data:overview}).}
\label{tab:emb-dhir}
\begin{tabular}{@{}lcccccc@{}}
\toprule
Tokens processed  & 0.04T & 0.50T & 1.05T & 2.14T & 4.00T & 6.33T \\
\midrule
Median row cosine & 0.997 & 0.967 & 0.897 & 0.790 & 0.644 & 0.488 \\
\bottomrule
\end{tabular}
\end{table}

\paragraph{\dhir{}~5B}
In \dhir{}~5B continued pretraining, weight decay applies to the embedding. For a
parameter that receives no gradient, the moments $\mu_n$ and $\nu_n$ stay
at zero and the AdamW update reduces to pure decay, which scales the
norm by $\prod_n (1 - \eta_n \lambda) \approx \exp(-\lambda \sum_n \eta_n)$
over the stage. Over continued pretraining $\sum_n \eta_n = 36.05$ and $\lambda = 0.1$,
which predicts a shrinkage factor of 0.02719. The measured median ratio
of final to initial row norm is 0.027193 for the reserved tokens, which
receive no gradient, and 0.02720 for ordinary tokens, which do; the
embedding rms fell from 0.997 to 0.0266, against
$0.997 \times 0.0272 = 0.0271$ predicted. Weight decay alone thus sets
the scale, even for rows whose gradients are non-zero. Their direction,
however, moved: the median row cosine to initialisation is 0.748 for
ordinary tokens (minimum 0.208), while reserved rows keep a cosine of
0.99999999. Once the embedding has shrunk to the scale of the kernels,
Eq.~\eqref{eq:relative-ratio} no longer penalises it, and its relative
step becomes comparable to theirs. The released \dhir{}~5B input
embedding has a median row cosine of 0.728 to its initialisation, the
correlation used as provenance evidence in Section~\ref{sec:pretrain},
and an rms of 0.0243.

\paragraph{Implications for practitioners}
Under AdamW the update size is set by the learning rate, not by the
scale of the parameter. A unit-scale embedding therefore learns slowly
relative to fan-in-scaled kernels and, if weight decay applies to it,
shrinks towards the scale of the other tensors. \dhir{} shows both
cases: the tied FP32 embedding of \dhir{}~2B learned, more slowly than
its kernels, and in continued pretraining the \dhir{}~5B embedding
shrank to the kernel scale and then moved. Practitioners on this stack can
initialise the embedding at the kernel scale and scale the lookup to
keep a unit-variance residual stream, or give the embedding its own
learning rate.

\subsubsection*{Batch size}

An exploratory dense configuration of \dhir{}~2B's size, trained at
about 16.8M tokens per step, produced training-loss curves that looked
normal, but the resulting model generated incoherent text. We kept the
\dhir{}~2B production batch at or below 8.4M tokens per step. Above the critical
batch size of McCandlish et~al.~\cite{mccandlish2018largebatch}, a
larger batch no longer reduces the number of optimisation steps in
proportion, so each token contributes less to training; this explains
why a larger batch can be less efficient, but not why the loss curve
looked normal while generation failed. \dhir{}~5B Init, a different
model trained on 2,048-token sequences, used the same 16.8M tokens per
step without this problem. The batch size of each run was therefore set
empirically, from the critical batch size found in our own ablations
rather than from a formula. We record the observation because the loss
curve alone did not reveal the problem, and we recommend sampling
generations, not only loss, during training.

Both models were trained from random initialisation through every stage
on TPU v6e in India, using 132,368 chip-hours for \dhir{}~2B and
246,544 for \dhir{}~5B, of which pretraining took 93\% and 86\%.
Pretraining took about $7.5 \times 10^{22}$ and $5.4 \times 10^{22}$
FLOPs on 6.20T and 6.13T tokens, far beyond compute-optimal token counts
because inference cost set the model sizes. On a 256-chip slice, recipe
tuning raised MFU from 36.0\% to 41.4\%, and the production efficiency
of each run is given in Table~\ref{tab:mfu-prod}. Each released
checkpoint is linked to its random initialisation by retained step-0
checkpoints, recorded digests, first-step losses that match a random
initialisation and the measurable correlation of its input embedding
with the recorded initialisation. Two observations carry over to others
on this stack: a unit-scale embedding learns slowly under AdamW and shrinks under
weight decay; and a training
loss that looks normal does not guarantee a working model, so
generations should be sampled during training.
\section{Evaluation protocol}
\label{sec:dhir-eval}

This section describes how the scores in Section~\ref{sec:results} were
produced: which checkpoints and comparison models were evaluated
(Section~\ref{sec:eval-models}), the two benchmark suites
(Section~\ref{sec:eval-harness}), how scores are aggregated and compared
(Section~\ref{sec:eval-scoring}), and the points that decided
whether a score could be reproduced (Section~\ref{sec:eval-repro}). The
per-benchmark settings, task definitions, prompts and per-item outputs
are released in the open-source BrahmAI Eval
repository~\cite{zenteiq2026brahmaieval}, from which every score can be
reproduced.

\subsection{Models}
\label{sec:eval-models}
\label{sec:eval-matching}

\paragraph{\dhir{} checkpoints}
Every \dhir{} score comes from a released instruct checkpoint, the
final post-trained checkpoint of each model
(Section~\ref{sec:posttrain}). Generative and log-likelihood benchmarks
are scored on the same checkpoint.

\paragraph{Comparison models}
We evaluated 24 open models from 1B to 7B parameters under the same
protocol (Table~\ref{tab:res-leaderboard}). 
Several of the comparison families were trained with knowledge distillation
from larger models of the same family: the Gemma~2 2B model in place of
next-token prediction~\cite{gemma2024gemma2}, the Gemma~3 models
\cite{gemma2025gemma3}, the Llama~3.2 1B and 3B models, which used the
logits of Llama~3.1 8B and 70B after pruning~\cite{meta2024llama32}, and the
Qwen3 models up to 14B, through strong-to-weak distillation from Qwen3-32B and
Qwen3-235B-A22B~\cite{yang2025qwen3}. Dh\={\i}r has no larger sibling to learn
from: both models were pretrained from random initialisation
(Section~\ref{sec:pretrain}) without a teacher model's logits, although part of
their synthetic data was generated by larger open-weight models
(Section~\ref{sec:data:synthetic}).
We use the
instruction-tuned release of each model where one exists; base models
are marked as such. Models are grouped by size: dense models up to 3B
parameters, and the 4B class and larger. \dhir{}~2B is compared within
the first group and, on the Indic benchmarks, also against the full
field, including the 4B class. \dhir{}~5B, with 1.79B active and 5.09B total
parameters, is compared with both: the first group matches its active
parameters and the second its total parameters.

\subsection{Benchmark suites}
\label{sec:eval-harness}
\label{sec:eval-settings}

\paragraph{Language suite}
Indian-language, code, mathematics and English results come from one
language-benchmark suite: tasks of
lm-evaluation-harness~\cite{biderman2024lmeval} together with
generative Indian-language tasks, run identically for every model. It
covers 27 benchmarks: 15 in Indian languages (question answering and
generation, understanding, and knowledge), two in code and instruction
following, two in mathematics, and eight English knowledge and
commonsense benchmarks. Together with the 14 measures of the agentic
suite below (five for tool calling, four for structured output and five
context lengths for retrieval), these make the 41 benchmarks of
Section~\ref{sec:results}. A benchmark that covers several languages is
averaged over its languages. Multiple-choice tasks are scored by
log-likelihood on untemplated prompts with few-shot exemplars;
instruction-shaped generative tasks are rendered through each model's
chat template, with \dhir{} in non-thinking mode, and decoded
greedily.

\paragraph{Agentic suite}
Tool calling, structured JSON output, and long-context retrieval are
evaluated using our custom agentic suite (14 measures in total; see the
release repository for exact item counts, prompts, and scoring
scripts). Tool calling evaluates
whether a model selects the right tool with valid arguments,
abstains when no tool applies, and incorporates tool outputs into
the final response, distinguishing standard \emph{abstention} (no
tool invoked) from \emph{strict abstention} (no tool invoked and
the response refuses or defers rather than fabricating an answer).
Structured output measures schema adherence and value correctness,
with the JSON schema either provided in the prompt or constrained by
the server. Long-context retrieval measures whether target
information is retrieved and placed accurately across context lengths
from 2K to 16K tokens. All evaluated models are served with
vLLM~\cite{kwon2023vllm} in BF16 on a single NVIDIA RTX~A5000 GPU,
one model at a time with identical server settings, using each
model's native chat template and greedy decoding.

\subsection{Scoring and comparison}
\label{sec:eval-scoring}

All scores are on a 0--100 scale, and higher is better on every
benchmark. Multiple-choice tasks report accuracy; IndicQA, XQuAD,
IndicGenBench XQuAD-In and XorQA-In, and CoQA report token F1;
IndicGenBench FLORES and CrossSum report chrF++; TriviaQA reports exact
match; code reports pass@1; and the agentic measures report the
fraction of items passed. Two scores within half a point are a tie. A model that
cannot run a test, because it has no native tool calling or its context
window is shorter than the test, is \emph{not supported} and scores zero
in section averages; a model that was not run on a suite is left out of
averages and ranks. Averages that include not-supported tests are
marked in Table~\ref{tab:res-leaderboard}.
A section average is the mean of its benchmarks, except for two
sections that average sub-averages: the agentic average is the mean of
the tool-calling, JSON-output and long-context-retrieval averages, and
the code-and-mathematics average is the mean of the code-and-instruction-following
average and the mathematics average. The overall score is the equal-weight mean of the four
pillars (Indian languages, agentic, code and mathematics, English) and
is given only for models measured on all four.

Section~\ref{sec:results} compares both \dhir{} models with one fixed
panel of six instruction-tuned models measured on all 41 benchmarks,
and Table~\ref{tab:res-leaderboard} reports the section averages of
every model evaluated on the language suite. On the 15 Indic
benchmarks, \dhir{}~2B is also ranked in two sets
(Table~\ref{tab:find-indic}): its class, the 11 instruction-tuned models
up to 3B parameters with a result, and the full field, including the
4B class.

Five of the benchmarks, HellaSwag, MMLU, Belebele, XNLI and
XStoryCloze, were also used during development, to choose the
pretraining data mixture from intermediate base checkpoints
(Section~\ref{sec:data:steer}). Their results are reported with the
others but are not independent tests of generalisation.

\subsection{Reproduction notes}
\label{sec:eval-manifest}
\label{sec:eval-repro}

The BrahmAI Eval repository~\cite{zenteiq2026brahmaieval} pins the
harness, the task definitions and the prompts.
In our runs, the following points decided whether a score could be
reproduced.

\paragraph{Read the RoPE base and expert count}
The released configuration stores the RoPE base in
\texttt{rope\_parameters} ($10^{6}$ for \dhir{}~2B, $10^{7}$ for
\dhir{}~5B) and the expert count in \texttt{num\_local\_experts} (12).
Older library versions and some configuration readers look only for
\texttt{rope\_theta} and \texttt{num\_experts}, fall back silently to
defaults, and load a model that degrades on any prompt longer than a few
hundred tokens. Use a library version that reads
\texttt{rope\_parameters}, or add the two legacy keys to
\texttt{config.json}.

\paragraph{Split context and continuation at whitespace}
The \dhir{} tokenizer has superword tokens that span spaces
(Section~\ref{sec:tokenizer}). Log-likelihood tasks must therefore
tokenize context and continuation separately; tokenizing the joined
string can merge the boundary words into one token and score part of
the continuation as context.

\paragraph{Use exactly one BOS}
The chat template emits the beginning-of-sequence token itself. A
tokenizer or engine that prepends another one doubles it, which
degrades generation sharply.

\paragraph{Stop at the end-of-sequence tokens}
Generation must stop at token IDs 1 and 12
(\texttt{<|end\_of\_turn|>}). Some harnesses read stop IDs from
\texttt{config.json} and others from \texttt{generation\_config.json},
so both must list
them.

\paragraph{Match the number of shots and the template}
Few-shot count and prompt format move small-model scores by many
points. Compare \dhir{} with published numbers only under the settings
of the reproduction repository, with generative tasks in non-thinking
mode.

\paragraph{Check the code sandbox}
A failing code-execution sandbox returns zero pass@1 for every model.
Confirm that a known-good reference solution passes before reading a
code result.

All \dhir{} scores in this report come from the released instruct
checkpoints, evaluated alongside 24 open models of 1--7B parameters
under one protocol: a language suite of 27 benchmarks scored by
log-likelihood or greedy generation, and an agentic suite of tool
calling, structured output and long-context retrieval served with vLLM.
Scores are point estimates from single greedy runs, differences of half
a point or less are ties, and each rank is given within a stated
comparison set: for the Indic results of \dhir{}~2B, its class of
instruction-tuned models up to 3B and the full field. 
\providecommand{\dhirneg}[1]{{\color{magenta}[NEG]~#1}}
\section{Capability results}
\label{sec:results}
\label{sec:res-overview}

We evaluate \dhir{}~2B and \dhir{}~5B on 41 benchmark measures
against 24 external models under the protocol of
Section~\ref{sec:dhir-eval}. The per-benchmark tables use one fixed
comparison panel: all six external instruction-tuned models with
results on all 41 measures. These are Gemma-3-1B, Qwen3-1.7B,
SmolLM3-3B, Gemma-3-4B, Qwen3-4B and Phi-4-mini.
The panel is the same for both \dhir{} models and every benchmark;
it is not a per-task ranking of the full field. Table~\ref{tab:res-leaderboard}
reports aggregate results for the 17 external models evaluated on the
language suite.
The column abbreviations used below are G3-1, Q3-1.7, S3-3,
G3-4, Q3-4 and P4, respectively. All scores are on a 0--100 scale; higher is better.
Scores within 0.5 points are treated as tied.

\subsection{Indian languages}
\label{sec:res-indic}

Table~\ref{tab:res-indic} reports 15 Indian-language benchmarks:
question answering and generation (IndicQA from
IndicXTREME~\cite{doddapaneni2023indicxtreme},
XQuAD~\cite{artetxe2020xquad}, and FLORES, XorQA, XQuAD-In and
CrossSum~\cite{bhattacharjee2023crosssum} from
IndicGenBench~\cite{singh2024indicgenbench}); understanding
(IndicSentiment and IndicCOPA from IndicXTREME,
XNLI~\cite{conneau2018xnli}, IndicXNLI~\cite{aggarwal2022indicxnli}
and XStoryCloze~\cite{lin2022xglm}, and the reading-comprehension
benchmark Belebele~\cite{bandarkar2024belebele}); and knowledge
(MILU~\cite{verma2025milu},
INCLUDE~\cite{romanou2025include} and
Global-MMLU~\cite{singh2025globalmmlu} over six languages).

\begin{table}[!htbp]
\centering
\scriptsize
\setlength{\tabcolsep}{3pt}
\caption{Indian-language benchmarks, \dhir{}~2B; scores on a 0--100 scale, higher is better. Fixed comparison panel; bold marks scores within 0.5 points of the highest among the seven displayed models.}
\label{tab:res-indic}
\begin{tabularx}{\linewidth}{@{}>{\raggedright\arraybackslash}X*{7}{r}@{}}
\toprule
\textbf{Benchmark} & \textbf{\dhir{}~2B} & \textbf{G3-1} & \textbf{Q3-1.7} & \textbf{S3-3} & \textbf{G3-4} & \textbf{Q3-4} & \textbf{P4} \\
\midrule
\multicolumn{8}{@{}l}{\textit{Question answering and generation}} \\
IndicQA & \textbf{60.7} & 26.9 & 37.0 & 31.1 & 60.0 & 45.7 & 48.5 \\
XQuAD & 73.3 & 53.0 & 51.9 & 67.1 & \textbf{74.5} & 61.6 & 70.3 \\
IGB FLORES & \textbf{50.8} & 30.9 & 29.9 & 21.3 & 46.0 & 39.8 & 32.5 \\
IGB XorQA & \textbf{34.3} & 14.9 & 16.1 & 15.0 & 29.3 & 20.7 & 21.3 \\
IGB XQuAD-In & 60.3 & 32.2 & 33.2 & 30.2 & \textbf{62.8} & 46.4 & 51.5 \\
IGB CrossSum & \textbf{19.0} & 7.0 & 10.8 & 9.6 & 4.7 & 16.0 & 13.7 \\
\midrule
\multicolumn{8}{@{}l}{\textit{Understanding}} \\
IndicSentiment & \textbf{95.9} & 88.5 & 86.6 & 77.3 & 94.7 & 92.9 & 88.8 \\
IndicCOPA & \textbf{64.1} & 55.8 & 53.2 & 55.8 & 62.5 & 57.0 & 56.1 \\
XNLI & \textbf{44.6} & 39.9 & 41.1 & 42.0 & 43.1 & 42.9 & 44.0 \\
IndicXNLI & 49.5 & 42.3 & 47.4 & 38.4 & 58.6 & \textbf{59.6} & 49.0 \\
XStoryCloze & 66.5 & 64.8 & 61.2 & 65.5 & \textbf{73.1} & 65.4 & 64.7 \\
Belebele & 53.6 & 31.7 & 48.8 & 37.7 & 57.6 & \textbf{60.9} & 50.1 \\
\midrule
\multicolumn{8}{@{}l}{\textit{Knowledge}} \\
MILU & 38.7 & 31.1 & 38.5 & 31.1 & 43.7 & \textbf{48.1} & 36.6 \\
INCLUDE & 37.0 & 32.9 & 37.1 & 32.3 & 43.5 & \textbf{44.5} & 36.0 \\
Global-MMLU (6 lang.) & 37.2 & 32.4 & 39.2 & 37.2 & 45.0 & \textbf{47.4} & 40.4 \\
\bottomrule
\end{tabularx}
\end{table}

\paragraph{Question answering and generation}
\label{sec:res-translation}
\dhir{}~2B scores 60.7 on IndicQA, 50.8 on FLORES, 34.3 on
XorQA and 19.0 on CrossSum. On these four benchmarks it exceeds
every external model evaluated, including the 4B-class models.
The largest margins over the strongest other model are 5.0 points
on XorQA and 4.8 on FLORES.
These are the tasks in which the model must read or write
Indian-language text at length, and \dhir{}~2B's lead holds against
models twice its size: Gemma-3-4B, the strongest panel model on most of
them, scores 46.0 on FLORES and 29.3 on XorQA, and only 4.7 on
CrossSum. On the two remaining reading tasks, XQuAD and XQuAD-In,
\dhir{}~2B (73.3 and 60.3) is second to Gemma-3-4B (74.5 and 62.8) and
ahead of the other five panel models, the 1--3B models by 6.2 points or
more.

\paragraph{Understanding}
\dhir{}~2B has the highest score among all evaluated external models
on IndicSentiment (95.9), IndicCOPA (64.1) and XNLI (44.6).
Together with the four generation benchmarks, this gives seven
first-place results across the 15 Indic benchmarks.
On the other three understanding benchmarks the leaders are the
4B-class models. On Belebele, \dhir{}~2B (53.6) is above every model
up to 3B in the panel (Qwen3-1.7B 48.8, SmolLM3-3B 37.7) and Phi-4-mini
(50.1), and below Gemma-3-4B (57.6) and Qwen3-4B (60.9). IndicXNLI
follows the same pattern, and on XStoryCloze (66.5) only Gemma-3-4B
(73.1) is ahead.

\paragraph{Knowledge}
\label{sec:res-knowledge}
On MILU and INCLUDE, \dhir{}~2B scores 38.7 and 37.0,
respectively, and on Belebele, a reading-comprehension benchmark, 53.6. Its overall Indic average is 52.4,
compared with 42.1 for Qwen3-1.7B, 39.4 for SmolLM3-3B,
49.9 for Qwen3-4B and 53.3 for Gemma-3-4B.
The three knowledge benchmarks, which test recall of facts in
multiple-choice form, are where size matters most. \dhir{}~2B is level
with Qwen3-1.7B on MILU (38.7 against 38.5) and INCLUDE (37.0 against
37.1) and ahead of Gemma-3-1B and SmolLM3-3B, while Qwen3-4B leads all
three (48.1, 44.5 and 47.4). The Indic average therefore rests on
generation and comprehension rather than on stored knowledge: \dhir{}~2B
comes within 0.9 points of Gemma-3-4B, a model with about twice its
parameters, and is 10.3 points above Qwen3-1.7B, the panel model
closest to it in size.

\subsection{Agentic capabilities}
\label{sec:res-tools}

The agentic suite covers tool selection and execution, structured
JSON output, and retrieval from 2K--16K-token contexts. For JSON,
mode~A supplies the schema in the prompt; mode~B enforces the schema
at the server.

\begin{table}[!htbp]
\centering
\scriptsize

\setlength{\tabcolsep}{2.5pt}
\caption{Agentic benchmarks, \dhir{}~2B; scores on a 0--100 scale, higher is better. Fixed comparison panel; bold marks scores within 0.5 points of the highest among the seven displayed models.}
\label{tab:res-2b-agentic}

\label{tab:res-agentic}
\begin{tabularx}{\linewidth}{@{}>{\raggedright\arraybackslash}X*{7}{r}@{}}
\toprule
\textbf{Benchmark} & \textbf{\dhir{}~2B} & \textbf{G3-1} & \textbf{Q3-1.7} & \textbf{S3-3} & \textbf{G3-4} & \textbf{Q3-4} & \textbf{P4} \\
\midrule
\multicolumn{8}{@{}l}{\textit{Tool calling}} \\
Correct tool & \textbf{100.0} & 7.5 & 87.9 & 97.9 & 71.2 & 99.2 & 57.9 \\
Correct arguments & 93.3 & 5.4 & 85.8 & 97.5 & 71.2 & \textbf{98.3} & 57.5 \\
Abstention & 73.8 & 90.4 & 81.2 & 30.0 & 38.8 & \textbf{91.7} & 66.7 \\
Abstention, strict & 73.3 & 61.7 & 81.2 & 26.2 & 37.5 & \textbf{91.7} & 30.8 \\
Uses tool result & 57.8 & 0.0 & 65.6 & 37.8 & 21.1 & \textbf{91.1} & 28.9 \\
\midrule
\multicolumn{8}{@{}l}{\textit{Structured JSON output}} \\
Mode A, valid & 93.3 & 93.3 & \textbf{100.0} & 99.2 & 95.8 & 98.3 & 90.0 \\
Mode A, correct & 85.3 & 86.9 & 91.9 & 92.5 & 91.7 & \textbf{95.0} & 85.0 \\
Mode B, valid & \textbf{100.0} & \textbf{100.0} & 99.4 & \textbf{100.0} & 98.6 & \textbf{100.0} & \textbf{100.0} \\
Mode B, correct & 86.1 & 91.4 & 93.1 & 92.5 & 93.6 & \textbf{94.4} & \textbf{94.2} \\
\midrule
\multicolumn{8}{@{}l}{\textit{Long-context retrieval}} \\
Retrieval, 2K & 96.2 & 86.7 & 88.6 & 86.2 & \textbf{100.0} & \textbf{100.0} & 99.0 \\
Retrieval, 4K & 95.7 & 83.3 & 89.0 & 86.7 & 98.1 & \textbf{100.0} & 99.0 \\
Retrieval, 8K & 89.5 & 72.9 & 88.1 & 84.8 & 90.5 & \textbf{100.0} & \textbf{99.5} \\
Retrieval, 12K & 83.8 & 65.7 & 91.9 & 84.3 & 80.0 & \textbf{100.0} & 98.6 \\
Retrieval, 16K & 69.5 & 73.3 & 89.5 & 82.4 & 76.2 & \textbf{100.0} & 98.6 \\
\bottomrule
\end{tabularx}
\end{table}

\paragraph{Tool calling and structured output}
\dhir{}~2B selects the correct tool on 100.0\% of evaluated items.
It obtains 93.3 on argument correctness and 57.8 on use of the
returned tool result. JSON validity is 93.3 with the schema in the
prompt and 100.0 with schema enforcement; JSON correctness is
85.3 and 86.1, respectively.
Tool selection and argument filling are at the level of the 3B and 4B
models: only Qwen3-4B (98.3) and SmolLM3-3B (97.5) fill arguments more
accurately, and Gemma-3-4B (71.2) and Phi-4-mini (57.5) are well
behind. \dhir{}~2B is also consistent when it declines to call a tool:
its abstention score barely changes under the strict criterion (73.8
and 73.3), whereas Gemma-3-1B drops from 90.4 to 61.7 and Phi-4-mini
from 66.7 to 30.8, and it abstains correctly far more often than
SmolLM3-3B (30.0) and Gemma-3-4B (38.8). Using the returned result
(57.8) is the weakest tool-calling step; it is ahead of SmolLM3-3B,
Gemma-3-4B and Phi-4-mini but behind both Qwen3 models. In structured
output, schema enforcement gives every model valid JSON, so the
differences lie in the content: \dhir{}~2B's correctness (86.1) is 5 to
8 points below the panel's other models. Over the 14 agentic measures,
\dhir{}~2B averages 85.9 (Table~\ref{tab:res-leaderboard}), above
SmolLM3-3B (79.6), Phi-4-mini (79.9) and Gemma-3-4B (77.3).

\paragraph{Long-context retrieval}
Retrieval accuracy is 96.2 at 2K tokens, 89.5 at 8K and 69.5 at
16K. The full length-dependent results appear in
Table~\ref{tab:res-agentic}.
Up to 8K, \dhir{}~2B retrieves more accurately than every panel model
up to 3B, and at 8K it is within one point of Gemma-3-4B (89.5 against
90.5); accuracy declines gradually rather than collapsing, to 83.8 at
12K. At 16K, the length of
the sequences in the long-context stage (Section~\ref{sec:midtrain}),
it falls to 69.5, below the panel. Qwen3-4B and Phi-4-mini stay near
100 at every length, so retrieval from long documents is the agentic
measure on which the larger models keep the clearest lead.

\subsection{Code and instruction following}
\label{sec:res-if-code}

Code combines MBPP~\cite{austin2021mbpp} and
HumanEval~\cite{chen2021humaneval}; instruction following uses
IFEval~\cite{zhou2023ifeval}. \dhir{}~2B scores 45.1 on code
and 70.4 on IFEval. On code, it exceeds Qwen3-1.7B (44.4)
and SmolLM3-3B (36.4); on IFEval, it matches SmolLM3-3B.
On code it is also ahead of Gemma-3-4B (43.4), so only Qwen3-4B (67.0)
and Phi-4-mini (58.2), both close to twice its size, score higher in
the panel (Table~\ref{tab:res-code-math}). On IFEval, \dhir{}~2B's 70.4
is 4.4 points above Qwen3-1.7B and within 0.6 of Phi-4-mini (71.0); the
4B models Gemma-3-4B (76.0) and Qwen3-4B (78.7) follow instructions
more reliably. Code and instruction following are thus at the level of
3B-class models, while mathematics, below, accounts for most of the gap
in the code-and-mathematics average (50.6, against 59.8 for
Qwen3-1.7B; Table~\ref{tab:res-leaderboard}).

\begin{table}[!htbp]
\centering
\scriptsize
\setlength{\tabcolsep}{3pt}
\caption{Code, instruction following and mathematics, \dhir{}~2B; scores on a 0--100 scale, higher is better. Fixed comparison panel; bold marks scores within 0.5 points of the highest among the seven displayed models.}
\label{tab:res-code-math}
\begin{tabularx}{\linewidth}{@{}>{\raggedright\arraybackslash}X*{7}{r}@{}}
\toprule
\textbf{Benchmark} & \textbf{\dhir{}~2B} & \textbf{G3-1} & \textbf{Q3-1.7} & \textbf{S3-3} & \textbf{G3-4} & \textbf{Q3-4} & \textbf{P4} \\
\midrule
\multicolumn{8}{@{}l}{\textit{Code and instruction following}} \\
Code (MBPP + HumanEval) & 45.1 & 15.1 & 44.4 & 36.4 & 43.4 & \textbf{67.0} & 58.2 \\
IFEval & 70.4 & 56.0 & 66.0 & 70.4 & 76.0 & \textbf{78.7} & 71.0 \\
\midrule
\multicolumn{8}{@{}l}{\textit{Mathematics}} \\
GSM8K & 61.3 & 41.0 & 70.3 & 80.7 & 77.9 & 80.3 & \textbf{82.0} \\
MATH & 25.6 & 34.6 & 58.5 & 57.4 & 49.1 & \textbf{70.2} & 36.4 \\
\bottomrule
\end{tabularx}
\end{table}

\subsection{Mathematics}
\label{sec:res-math}

On GSM8K~\cite{cobbe2021gsm8k}, \dhir{}~2B scores 61.3;
on MATH~\cite{hendrycks2021math}, it scores 25.6.
Table~\ref{tab:res-code-math} reports the corresponding
fixed-panel comparisons.
Mathematics is \dhir{}~2B's largest gap to the panel. On GSM8K it is
20 points above Gemma-3-1B (41.0) but 9.0 points below Qwen3-1.7B
(70.3) and about 17--21 points below the 3B and 4B models. On MATH,
whose competition problems need long multi-step derivations, its 25.6
is the lowest in the panel, and Qwen3-4B (70.2) and Qwen3-1.7B (58.5)
lead. Both \dhir{} models answer directly: every assistant turn opens
with the \texttt{<|nothink|>} token and neither model has a reasoning
mode (Section~\ref{sec:posttrain}), so multi-step problems must be
solved within the answer itself. The gap narrows with scale:
\dhir{}~5B gains 9.5 points on GSM8K and 10.8 on MATH and matches
Phi-4-mini on MATH (Section~\ref{sec:res-5b}).

\subsection{English knowledge and commonsense}
\label{sec:res-english}

Table~\ref{tab:res-english} reports MMLU~\cite{hendrycks2021mmlu},
ARC-Challenge~\cite{clark2018arc}, TriviaQA~\cite{joshi2017triviaqa}
and TruthfulQA~\cite{lin2022truthfulqa}, together with
HellaSwag~\cite{zellers2019hellaswag}, PIQA~\cite{bisk2020piqa},
WinoGrande~\cite{sakaguchi2020winogrande} and
CoQA~\cite{reddy2019coqa}. \dhir{}~2B scores 63.4 on
HellaSwag, 75.6 on PIQA and 61.8 on WinoGrande. Its mean
across the eight English benchmarks is 54.7.
Commonsense is the stronger half: \dhir{}~2B is ahead of Gemma-3-1B and
Qwen3-1.7B on HellaSwag, PIQA and WinoGrande, and on PIQA it is within
0.7 points of Qwen3-4B (76.3). TruthfulQA (49.1) is above Gemma-3-1B,
Qwen3-1.7B and Phi-4-mini (48.4). The gap lies in English knowledge
recall: on MMLU (44.6), ARC-Challenge (45.3) and TriviaQA (27.4) it is
ahead only of Gemma-3-1B, and the 3B and 4B models lead by 13 to 25
points on MMLU. This is the trade-off of a 2B model built for
Indian languages: 28.7\% of its vocabulary is in Indian scripts
(\ref{app:tok-comparison}), and its English average is 2.8 points
below Qwen3-1.7B's (57.5), whereas its Indic average is 10.3 points
above (Table~\ref{tab:res-leaderboard}).

\begin{table}[!htbp]
\centering
\scriptsize
\setlength{\tabcolsep}{3pt}
\caption{English knowledge and commonsense, \dhir{}~2B; scores on a 0--100 scale, higher is better. Fixed comparison panel; bold marks scores within 0.5 points of the highest among the seven displayed models.}
\label{tab:res-english}
\begin{tabularx}{\linewidth}{@{}>{\raggedright\arraybackslash}X*{7}{r}@{}}
\toprule
\textbf{Benchmark} & \textbf{\dhir{}~2B} & \textbf{G3-1} & \textbf{Q3-1.7} & \textbf{S3-3} & \textbf{G3-4} & \textbf{Q3-4} & \textbf{P4} \\
\midrule
\multicolumn{8}{@{}l}{\textit{Knowledge}} \\
MMLU & 44.6 & 39.8 & 60.1 & 60.1 & 58.3 & \textbf{70.0} & 68.6 \\
ARC-Challenge & 45.3 & 40.1 & 53.1 & 61.2 & 60.5 & \textbf{62.6} & 59.0 \\
TriviaQA & 27.4 & 23.3 & 30.3 & \textbf{51.2} & \textbf{51.1} & 44.3 & 48.2 \\
TruthfulQA & 49.1 & 38.7 & 45.8 & 53.9 & 51.8 & \textbf{54.7} & 48.4 \\
\midrule
\multicolumn{8}{@{}l}{\textit{Commonsense and conversational reading}} \\
HellaSwag & 63.4 & 55.9 & 60.2 & \textbf{76.7} & 75.6 & 70.0 & 73.9 \\
PIQA & 75.6 & 73.7 & 72.4 & \textbf{79.5} & \textbf{79.8} & 76.3 & 78.6 \\
WinoGrande & 61.8 & 58.7 & 60.9 & 72.8 & 69.4 & 67.0 & \textbf{74.7} \\
CoQA & 70.1 & 64.1 & 77.2 & 79.2 & 78.3 & \textbf{80.7} & 78.4 \\
\bottomrule
\end{tabularx}
\end{table}

\subsection{\dhir{}~5B}
\label{sec:res-5b}

\dhir{}~5B is a mixture-of-experts model with 5.09B total and
1.79B active parameters per token. We use the same fixed
comparison panel as for \dhir{}~2B. Its four-pillar average is
63.4, compared with 62.0 for Qwen3-1.7B, 61.8 for SmolLM3-3B,
63.7 for Phi-4-mini, 64.4 for Gemma-3-4B and 71.7 for Qwen3-4B.
With 1.79B active parameters, close to Qwen3-1.7B's 1.72B, \dhir{}~5B
spends about as much computation per token as the smallest of these
models, yet its average is level with Phi-4-mini's and above those of
Qwen3-1.7B and SmolLM3-3B. Tables~\ref{tab:res-5b}
to~\ref{tab:res-5b-english} give the per-benchmark results.

\begin{table}[!htbp]
\centering
\scriptsize
\setlength{\tabcolsep}{3pt}
\caption{Indian-language benchmarks, \dhir{}~5B; scores on a 0--100 scale, higher is better. Fixed comparison panel; bold marks scores within 0.5 points of the highest among the seven displayed models.}
\label{tab:res-5b}
\begin{tabularx}{\linewidth}{@{}>{\raggedright\arraybackslash}X*{7}{r}@{}}
\toprule
\textbf{Benchmark} & \textbf{\dhir{}~5B} & \textbf{G3-1} & \textbf{Q3-1.7} & \textbf{S3-3} & \textbf{G3-4} & \textbf{Q3-4} & \textbf{P4} \\
\midrule
\multicolumn{8}{@{}l}{\textit{Question answering and generation}} \\
IndicQA & 37.5 & 26.9 & 37.0 & 31.1 & \textbf{60.0} & 45.7 & 48.5 \\
XQuAD & 64.5 & 53.0 & 51.9 & 67.1 & \textbf{74.5} & 61.6 & 70.3 \\
IGB FLORES & \textbf{50.0} & 30.9 & 29.9 & 21.3 & 46.0 & 39.8 & 32.5 \\
IGB XorQA & 26.7 & 14.9 & 16.1 & 15.0 & \textbf{29.3} & 20.7 & 21.3 \\
IGB XQuAD-In & 45.3 & 32.2 & 33.2 & 30.2 & \textbf{62.8} & 46.4 & 51.5 \\
IGB CrossSum & \textbf{18.5} & 7.0 & 10.8 & 9.6 & 4.7 & 16.0 & 13.7 \\
\midrule
\multicolumn{8}{@{}l}{\textit{Understanding}} \\
IndicSentiment & \textbf{96.1} & 88.5 & 86.6 & 77.3 & 94.7 & 92.9 & 88.8 \\
IndicCOPA & \textbf{62.8} & 55.8 & 53.2 & 55.8 & \textbf{62.5} & 57.0 & 56.1 \\
XNLI & \textbf{44.3} & 39.9 & 41.1 & 42.0 & 43.1 & 42.9 & \textbf{44.0} \\
IndicXNLI & 54.2 & 42.3 & 47.4 & 38.4 & 58.6 & \textbf{59.6} & 49.0 \\
XStoryCloze & 68.3 & 64.8 & 61.2 & 65.5 & \textbf{73.1} & 65.4 & 64.7 \\
Belebele & 60.1 & 31.7 & 48.8 & 37.7 & 57.6 & \textbf{60.9} & 50.1 \\
\midrule
\multicolumn{8}{@{}l}{\textit{Knowledge}} \\
MILU & 41.6 & 31.1 & 38.5 & 31.1 & 43.7 & \textbf{48.1} & 36.6 \\
INCLUDE & 40.0 & 32.9 & 37.1 & 32.3 & 43.5 & \textbf{44.5} & 36.0 \\
Global-MMLU (6 lang.) & 40.3 & 32.4 & 39.2 & 37.2 & 45.0 & \textbf{47.4} & 40.4 \\
\bottomrule
\end{tabularx}
\end{table}

\paragraph{Indian languages}
\dhir{}~5B scores 50.0 on FLORES, 18.5 on CrossSum and 96.1
on IndicSentiment, exceeding all six fixed-panel models on
these measures. It is within 0.5 points of the panel leader on
IndicCOPA (62.8) and XNLI (44.3). Its Indic average is 50.0.
Against \dhir{}~2B, the larger model gains on every knowledge and
reading-comprehension benchmark: Belebele rises from 53.6 to 60.1,
within 0.8 points of Qwen3-4B, IndicXNLI from 49.5 to 54.2, and MILU,
INCLUDE and Global-MMLU by 2.9 to 3.1 points each. It is weaker on
extractive question answering, where the answer is a span of a given
passage: IndicQA (37.5, against 60.7), XQuAD-In (45.3, against 60.3)
and XQuAD (64.5, against 73.3). The two \dhir{} models therefore
complement each other on Indian languages, \dhir{}~2B leading on
question answering and \dhir{}~5B on knowledge and comprehension. At
50.0, \dhir{}~5B's Indic average is level with Qwen3-4B's (49.9) and
above those of Phi-4-mini (46.9), Qwen3-1.7B (42.1) and SmolLM3-3B
(39.4) (Table~\ref{tab:res-leaderboard}).

\begin{table}[!htbp]
\centering
\scriptsize
\setlength{\tabcolsep}{2.5pt}
\caption{Agentic benchmarks, \dhir{}~5B; scores on a 0--100 scale, higher is better. Fixed comparison panel; bold marks scores within 0.5 points of the highest among the seven displayed models.}
\label{tab:res-5b-agentic}
\begin{tabularx}{\linewidth}{@{}>{\raggedright\arraybackslash}X*{7}{r}@{}}
\toprule
\textbf{Benchmark} & \textbf{\dhir{}~5B} & \textbf{G3-1} & \textbf{Q3-1.7} & \textbf{S3-3} & \textbf{G3-4} & \textbf{Q3-4} & \textbf{P4} \\
\midrule
\multicolumn{8}{@{}l}{\textit{Tool calling}} \\
Correct tool & 96.2 & 7.5 & 87.9 & 97.9 & 71.2 & \textbf{99.2} & 57.9 \\
Correct arguments & 94.2 & 5.4 & 85.8 & 97.5 & 71.2 & \textbf{98.3} & 57.5 \\
Abstention & 77.5 & 90.4 & 81.2 & 30.0 & 38.8 & \textbf{91.7} & 66.7 \\
Abstention, strict & 77.5 & 61.7 & 81.2 & 26.2 & 37.5 & \textbf{91.7} & 30.8 \\
Uses tool result & \textbf{94.4} & 0.0 & 65.6 & 37.8 & 21.1 & 91.1 & 28.9 \\
\midrule
\multicolumn{8}{@{}l}{\textit{Structured JSON output}} \\
Mode A, valid & \textbf{99.7} & 93.3 & \textbf{100.0} & 99.2 & 95.8 & 98.3 & 90.0 \\
Mode A, correct & 91.4 & 86.9 & 91.9 & 92.5 & 91.7 & \textbf{95.0} & 85.0 \\
Mode B, valid & \textbf{100.0} & \textbf{100.0} & 99.4 & \textbf{100.0} & 98.6 & \textbf{100.0} & \textbf{100.0} \\
Mode B, correct & 88.1 & 91.4 & 93.1 & 92.5 & 93.6 & \textbf{94.4} & \textbf{94.2} \\
\midrule
\multicolumn{8}{@{}l}{\textit{Long-context retrieval}} \\
Retrieval, 2K & 99.0 & 86.7 & 88.6 & 86.2 & \textbf{100.0} & \textbf{100.0} & 99.0 \\
Retrieval, 4K & \textbf{100.0} & 83.3 & 89.0 & 86.7 & 98.1 & \textbf{100.0} & 99.0 \\
Retrieval, 8K & 92.9 & 72.9 & 88.1 & 84.8 & 90.5 & \textbf{100.0} & \textbf{99.5} \\
Retrieval, 12K & 59.5 & 65.7 & 91.9 & 84.3 & 80.0 & \textbf{100.0} & 98.6 \\
Retrieval, 16K & 43.3 & 73.3 & 89.5 & 82.4 & 76.2 & \textbf{100.0} & 98.6 \\
\bottomrule
\end{tabularx}
\end{table}

\paragraph{Agentic capabilities}
\dhir{}~5B scores 94.4 on use of a tool's result, 3.3 points
above Qwen3-4B. Prompt-constrained JSON validity is 99.7;
schema-enforced validity and retrieval at 4K both reach 100.0.
Retrieval accuracy is 92.9 at 8K, 59.5 at 12K and 43.3 at 16K.
Compared with \dhir{}~2B (Table~\ref{tab:res-2b-agentic}), the larger
model is better at every step after tool selection: it fills arguments slightly more accurately
(94.2), abstains more often (77.5, unchanged under the strict
criterion), and its use of returned results rises from 57.8 to 94.4,
the highest in the panel. Prompt-constrained JSON correctness also
rises, from 85.3 to 91.4, close to the 3B and 4B models. Its agentic
average, 87.2, is above those of SmolLM3-3B, Phi-4-mini and
Gemma-3-4B and 1.4 points below Qwen3-1.7B's
(Table~\ref{tab:res-leaderboard}). The trade-off is context length: up
to 8K, \dhir{}~5B retrieves better than \dhir{}~2B and every panel
model up to 3B, but beyond 8K its accuracy falls faster than
\dhir{}~2B's. For tool use over contexts of up to 8K tokens,
\dhir{}~5B is the stronger of the two models; for retrieval from
longer documents, \dhir{}~2B is.

\begin{table}[!htbp]
\centering
\scriptsize
\setlength{\tabcolsep}{3pt}
\caption{Code, instruction following and mathematics, \dhir{}~5B; scores on a 0--100 scale, higher is better. Fixed comparison panel; bold marks scores within 0.5 points of the highest among the seven displayed models.}
\label{tab:res-5b-code-math}
\begin{tabularx}{\linewidth}{@{}>{\raggedright\arraybackslash}X*{7}{r}@{}}
\toprule
\textbf{Benchmark} & \textbf{\dhir{}~5B} & \textbf{G3-1} & \textbf{Q3-1.7} & \textbf{S3-3} & \textbf{G3-4} & \textbf{Q3-4} & \textbf{P4} \\
\midrule
\multicolumn{8}{@{}l}{\textit{Code and instruction following}} \\
Code (MBPP + HumanEval) & 56.5 & 15.1 & 44.4 & 36.4 & 43.4 & \textbf{67.0} & 58.2 \\
IFEval & 70.6 & 56.0 & 66.0 & 70.4 & 76.0 & \textbf{78.7} & 71.0 \\
\midrule
\multicolumn{8}{@{}l}{\textit{Mathematics}} \\
GSM8K & 70.8 & 41.0 & 70.3 & 80.7 & 77.9 & 80.3 & \textbf{82.0} \\
MATH & 36.4 & 34.6 & 58.5 & 57.4 & 49.1 & \textbf{70.2} & 36.4 \\
\bottomrule
\end{tabularx}
\end{table}

\paragraph{Code, instruction following and mathematics}
\dhir{}~5B scores 56.5 on code, 70.6 on IFEval, 70.8 on GSM8K
and 36.4 on MATH (Table~\ref{tab:res-5b-code-math}). Compared with \dhir{}~2B, these are increases
of 11.4, 0.2, 9.5 and 10.8 points, respectively.
On code, \dhir{}~5B is now ahead of Qwen3-1.7B, SmolLM3-3B and
Gemma-3-4B by 12 points or more and within 1.7 points of Phi-4-mini
(58.2); only Qwen3-4B (67.0) is clearly higher. In mathematics it is
level with Qwen3-1.7B on GSM8K (70.8 against 70.3) and with Phi-4-mini
on MATH (36.4), although the 3B and 4B models still lead on GSM8K, and
SmolLM3-3B, Gemma-3-4B and the Qwen3 models on MATH. Instruction following does not change with
scale (70.6, level with SmolLM3-3B). The code-and-mathematics average
rises from 50.6 to 58.6 (Table~\ref{tab:res-leaderboard}), the largest
pillar gain from \dhir{}~2B to \dhir{}~5B.

\begin{table}[!htbp]
\centering
\scriptsize
\setlength{\tabcolsep}{3pt}
\caption{English knowledge and commonsense, \dhir{}~5B; scores on a 0--100 scale, higher is better. Fixed comparison panel; bold marks scores within 0.5 points of the highest among the seven displayed models.}
\label{tab:res-5b-english}
\begin{tabularx}{\linewidth}{@{}>{\raggedright\arraybackslash}X*{7}{r}@{}}
\toprule
\textbf{Benchmark} & \textbf{\dhir{}~5B} & \textbf{G3-1} & \textbf{Q3-1.7} & \textbf{S3-3} & \textbf{G3-4} & \textbf{Q3-4} & \textbf{P4} \\
\midrule
\multicolumn{8}{@{}l}{\textit{Knowledge}} \\
MMLU & 52.1 & 39.8 & 60.1 & 60.1 & 58.3 & \textbf{70.0} & 68.6 \\
ARC-Challenge & 51.0 & 40.1 & 53.1 & 61.2 & 60.5 & \textbf{62.6} & 59.0 \\
TriviaQA & 30.7 & 23.3 & 30.3 & \textbf{51.2} & \textbf{51.1} & 44.3 & 48.2 \\
TruthfulQA & 50.4 & 38.7 & 45.8 & 53.9 & 51.8 & \textbf{54.7} & 48.4 \\
\midrule
\multicolumn{8}{@{}l}{\textit{Commonsense and conversational reading}} \\
HellaSwag & 64.8 & 55.9 & 60.2 & \textbf{76.7} & 75.6 & 70.0 & 73.9 \\
PIQA & 76.5 & 73.7 & 72.4 & \textbf{79.5} & \textbf{79.8} & 76.3 & 78.6 \\
WinoGrande & 62.7 & 58.7 & 60.9 & 72.8 & 69.4 & 67.0 & \textbf{74.7} \\
CoQA & 73.3 & 64.1 & 77.2 & 79.2 & 78.3 & \textbf{80.7} & 78.4 \\
\bottomrule
\end{tabularx}
\end{table}

\paragraph{English knowledge and commonsense}
\dhir{}~5B scores 52.1 on MMLU, 51.0 on ARC-Challenge and
73.3 on CoQA. Its average across the eight English benchmarks
is 57.7, an increase of 3.0 points over \dhir{}~2B.
\dhir{}~5B improves on all eight English benchmarks, most on the
knowledge benchmarks MMLU (by 7.5 points) and ARC-Challenge (by 5.7),
consistent with its larger total parameter count. Its English
average is now level with Qwen3-1.7B's (57.5), it is level with
Qwen3-1.7B on TriviaQA (30.7 against 30.3), and on PIQA (76.5) it is
level with Qwen3-4B (76.3). The 3B and 4B models, with English averages of
65.6 to 66.8, still lead on knowledge recall and on HellaSwag and
WinoGrande.

\subsection{Full leaderboard}
\label{sec:res-h2h}

Table~\ref{tab:res-leaderboard} includes the 17 external models
evaluated on the language suite, including models with partial benchmark
coverage; the seven models evaluated only on the agentic suite are
omitted. Pillar averages
for partial-coverage models should be interpreted with their
coverage counts and unsupported-test treatment; comparisons of
overall averages are most direct for models with all 41 results.

\begin{table*}[!htbp]
\centering
\footnotesize
\setlength{\tabcolsep}{4pt}
\caption{Pillar averages for all evaluated models (0--100 scale).
Indic: 15 measures; agentic: 14; code and maths: 4; English: 8.
Overall is the equal-weight mean of four pillars for models measured
on all four. Runs: number of measured benchmarks, out of 41.
An unmeasured suite is denoted by --; unsupported measures contribute
zero to the relevant averages. $^{\dagger}$ marks averages affected
by unsupported measures. Partial-coverage averages are not directly
comparable to full-coverage averages. $^b$ denotes a base model.
\dhir{}~5B has 5.09B total and 1.79B active parameters.
Models not cited elsewhere:
OLMo~2~\cite{olmo2024olmo2},
StableLM~2~\cite{stabilityai2024stablelm2},
Phi-3 and
Phi-3.5~\cite{abdin2024phi3}, and
Qwen3-4B-2507~\cite{qwen2025qwen3_2507}.}
\label{tab:res-leaderboard}
\begin{tabularx}{\linewidth}{@{}>{\raggedright\arraybackslash}X*{7}{r}@{}}
\toprule
\textbf{Model} & \textbf{Params (B)} & \textbf{Indic} & \textbf{Agentic} & \textbf{Code \& maths} & \textbf{English} & \textbf{Overall} & \textbf{Runs} \\
\midrule
\multicolumn{8}{@{}l}{\textit{\dhir{} models}} \\
\dhir{}~2B                   & 2.03 & 52.4 & 85.9 & 50.6 & 54.7 & 60.9 & 41 \\
\dhir{}~5B                   & 5.09 & 50.0 & 87.2 & 58.6 & 57.7 & 63.4 & 41 \\
\midrule
\multicolumn{8}{@{}l}{\textit{Up to 3B parameters}} \\
Sarvam-1$^{b}$ & 2.53 & 51.4 & 38.4$^{\dagger}$ & 13.4 & 56.4 & 39.9$^{\dagger}$ & 24 \\
Gemma-2-2B & 2.61 & 44.9 & 43.4$^{\dagger}$ & 36.3 & 64.8 & 47.3$^{\dagger}$ & 33 \\
Qwen3-1.7B                   & 1.72 & 42.1 & 88.6 & 59.8 & 57.5 & 62.0 & 41 \\
Qwen2.5-3B                   & 3.09 & 40.7 & -- & 54.8 & 65.7 & -- & 27 \\
SmolLM3-3B                   & 3.08 & 39.4 & 79.6 & 61.2 & 66.8 & 61.8 & 41 \\
Gemma-3-1B                   & 1.00 & 39.0 & 67.4 & 36.7 & 49.3 & 48.1 & 41 \\
Qwen2.5-1.5B                 & 1.54 & 38.7 & -- & 39.2 & 59.6 & -- & 27 \\
OLMo-2-1B & 1.48 & 33.0 & 35.7$^{\dagger}$ & 40.0 & 57.3 & 41.5$^{\dagger}$ & 32 \\
StableLM-1.6B & 1.64 & 31.8 & 21.6$^{\dagger}$ & 27.2 & 55.4 & 34.0$^{\dagger}$ & 32 \\
SmolLM2-1.7B & 1.71 & 31.4 & 41.9$^{\dagger}$ & 35.6 & 60.1 & 42.2$^{\dagger}$ & 33 \\
TinyLlama-1.1B & 1.10 & 24.7 & 14.4$^{\dagger}$ & 7.0 & 48.8 & 23.7$^{\dagger}$ & 31 \\
\midrule
\multicolumn{8}{@{}l}{\textit{Above 3B parameters}} \\
Gemma-3-4B                   & 4.30 & 53.3 & 77.3 & 61.6 & 65.6 & 64.4 & 41 \\
Qwen3-4B                     & 4.02 & 49.9 & 97.1 & 74.0 & 65.7 & 71.7 & 41 \\
Qwen3-4B-2507                & 4.02 & 49.9 & -- & 75.5 & 68.0 & -- & 27 \\
Phi-4-mini                   & 3.84 & 46.9 & 79.9 & 61.9 & 66.2 & 63.7 & 41 \\
Phi-3.5-mini                 & 3.82 & 37.7 & -- & 56.6 & 67.8 & -- & 27 \\
Phi-3-mini                   & 3.82 & 33.6 & -- & 56.0 & 68.3 & -- & 27 \\
\bottomrule
\end{tabularx}
\end{table*}

\dhir{}~2B has the highest Indic average among fully evaluated
instruction-tuned models in the 1--3B class (52.4), while
Gemma-3-4B scores 53.3. \dhir{}~5B has a four-pillar mean of
63.4 and exceeds \dhir{}~2B on the agentic (87.2 vs.
85.9), code and mathematics (58.6 vs. 50.6), and English
(57.7 vs. 54.7) averages. \dhir{}~2B has the higher Indic
average (52.4 vs. 50.0).

Among the eight models with all 41 results, \dhir{}~5B's overall
average (63.4) is level with Phi-4-mini's (63.7), and \dhir{}~2B's
(60.9) is within 1.1 points of Qwen3-1.7B's and SmolLM3-3B's. The two
\dhir{} models reach these averages with a different profile from the
external models. \dhir{}~2B's Indic average is 10.3 points above
Qwen3-1.7B's and 13.0 above SmolLM3-3B's, while their English averages
are 2.8 and 12.1 points above its own. The three external models above 3B
cluster at 65.6 to 66.2 on English but range from 46.9 to 53.3 on Indic.
Among the partial-coverage models, Sarvam-1, a base model built for
Indian languages, comes closest on Indic (51.4), below \dhir{}~2B. Qwen3-4B leads the overall average (71.7)
through its agentic (97.1) and code-and-mathematics (74.0) averages; on
Indic, both \dhir{} models are level with it or ahead.
\section{On-device deployment}
\label{sec:deployment}

This section reports where and how fast the released models run. It
defines the deployment envelope and evidence tiers
(Section~\ref{sec:deployment:envelope}), models memory requirements
(Section~\ref{sec:deployment:memory}), reports measured performance on
edge devices and Intel platforms
(Sections~\ref{sec:deployment:matrix} and~\ref{sec:deployment:intel}),
evaluates quantisation quality (Section~\ref{sec:deployment:quantization}),
and presents multi-user serving on workstation and data-centre GPUs
(Section~\ref{sec:deployment:gpu}).

\subsection{Deployment envelope and evidence tiers}
\label{sec:deployment:envelope}

Models of 2B and 5B parameters are useful mainly where inference must
run locally: offline, on modest hardware, and without sending data off
the device. Industrial and remote installations, network-denied and
strategic settings, public-service kiosks, and small enterprises in India
often combine intermittent connectivity with strict requirements to keep
data local (Section~\ref{sec:sovereignty}). Both models were
architecturally sized for local inference on devices with 4--16~GiB of
memory (Section~\ref{sec:dhir-model}): commodity x86 laptops with
integrated graphics, embedded ARM systems, single-board computers, as well
as desktop workstations and data-centre accelerators.

We grade deployment claims across four evidence tiers:
\textbf{D0} (converted, format available without execution
verification); \textbf{D1} (runs, deterministic execution without
errors); \textbf{D2} (measured, latency, throughput, and memory
profiled); and \textbf{D3} (sustained, stable throughput under
prolonged load without thermal throttling, with quality parity).

Both models achieve D2 on the Panther Lake AI PC under
OpenVINO GenAI (Intel Core Ultra 5 338H, where host RAM
RSS was logged alongside throughput) and on NVIDIA
workstation and data-centre GPUs under vLLM
(L4, RTX PRO 6000, DGX Spark).
On the RTX 3050 (8 GiB), only \dhir{}~2B achieves D2;
\dhir{}~5B BF16 exceeds the available GPU memory.

Platforms where latency and throughput were measured without per-device
peak-memory telemetry—Intel Iris Xe, AMD Ryzen/Radeon, Motorola Edge 70
Fusion (\dhir{}~2B), Jetson Orin NX, Raspberry Pi~4, and vLLM on Intel
Xeon and Arc Pro B70—are graded at D1.

While actively cooled data-centre servers and workstations have the thermal capacity for
sustained, unthrottled execution (making D3 feasible in enterprise settings), standardised
multi-hour endurance stress tests were not logged prior to release; on compact
smartphones, laptops, and edge SBCs, thermal dissipation remains a physical constraint.
Consequently, no platform is formally graded at D3. In the released 4-bit format
(Q4\_K\_M, Section~\ref{sec:dhir-quant}), model files occupy 1.29~GB (\dhir{}~2B) and
3.36~GB (\dhir{}~5B), but operational memory exceeds file size (Section~\ref{sec:deployment:memory}).

\subsection{Memory model: weights, KV cache and runtime overhead}
\label{sec:deployment:memory}

A model file's size is not the memory needed to run it. Let
$N_{\mathrm{batch}}$ be the number of sequences decoded together. The
peak memory of inference is
\begin{equation}
  M_{\mathrm{peak}} = M_{\mathrm{weights}}
    + N_{\mathrm{batch}}\, N_{\mathrm{ctx}}\, S_{\mathrm{KV}}
    + M_{\mathrm{runtime}},
  \label{eq:mem-peak}
\end{equation}
where $M_{\mathrm{weights}}$ is the memory of the loaded weights,
$N_{\mathrm{ctx}} S_{\mathrm{KV}}$ is the KV cache of one sequence of
$N_{\mathrm{ctx}}$ tokens (Eq.~\eqref{eq:kv-per-token}), and
$M_{\mathrm{runtime}}$ is an analytical baseline for working execution
allocation (such as CUDA graph buffers), which we measured at 0.19~GiB
(\dhir{}~2B) and 0.22~GiB (\dhir{}~5B) during server profiling under
vLLM~0.31.0 on an NVIDIA RTX PRO 6000 workstation; edge runtimes allocate
scratch buffers that vary by backend and batch size. In this section,
file sizes are in GB ($10^9$ bytes) and memory in GiB ($2^{30}$ bytes);
Table~\ref{tab:memory-model} gives each term at $N_{\mathrm{batch}} = 1$.

\paragraph{Weights}
We evaluate the BF16 weights and three GGUF quantisations of
llama.cpp~\cite{gerganov2023llamacpp}: Q8\_0 (8-bit), Q4\_0 (4-bit) and
Q4\_K\_M (mixed 4- and 6-bit). For \dhir{}~2B ($2.03\times 10^9$ parameters,
with tied embeddings) the files take 4.06, 2.16, 1.22 and 1.29~GB, which
load as 3.78, 2.01, 1.13 and 1.20~GiB; for \dhir{}~5B ($5.09\times 10^9$
total parameters, Table~\ref{tab:model-card}) they take 10.19, 5.42, 2.96
and 3.36~GB, which load as 9.49, 5.04, 2.76 and 3.13~GiB.
All four formats are released (Section~\ref{sec:dhir-quant}); the pure
4-bit \texttt{Q4\_0-imat-pure} builds are used for the Snapdragon
Hexagon NPU. \dhir{}~5B must hold all twelve experts of every block in memory,
although each token uses two (Section~\ref{sec:dhir-rationale}).

\paragraph{KV cache}
With grouped-query attention, the cache per token is $S_{\mathrm{KV}}$ of
Eq.~\eqref{eq:kv-per-token}: 114,688 bytes for \dhir{}~2B and 71,680
bytes for \dhir{}~5B. Because \dhir{}~5B shares each key--value head
among four query heads rather than two, its cache per token is 37.5\%
smaller despite its larger parameter count. At 16,384 tokens the cache
of one sequence reaches 1.75~GiB (\dhir{}~2B) and 1.09~GiB (\dhir{}~5B).

\paragraph{Context sets the memory}
\dhir{}~2B in Q4\_K\_M needs 1.61~GiB at 2,048 tokens, within a device
with 4~GiB of memory. At 16,384 tokens its cache alone, 1.75~GiB, exceeds
its weights, 1.20~GiB, and estimated peak memory reaches 3.14~GiB. A claim that the
model runs from a 1.29~GB file therefore holds only together with a
context length. Even at 16,384 tokens, \dhir{}~2B in Q4\_K\_M needs less
memory than \dhir{}~5B (4.44~GiB), whose smaller cache does not offset
its larger weights.

\begin{table}[!htbp]
\centering
\small
\caption{Memory of single-stream inference ($N_{\mathrm{batch}} = 1$),
GiB. Weights and the 16-bit KV cache are computed
(Eq.~\eqref{eq:kv-per-token}); estimated memory adds the runtime
memory of 0.19~GiB (\dhir{}~2B) and 0.22~GiB (\dhir{}~5B) measured under
vLLM on RTX PRO 6000, Eq.~\eqref{eq:mem-peak}.}
\label{tab:memory-model}
\begin{tabular}{@{}lrrrrrrr@{}}
\toprule
 & & \multicolumn{4}{c}{KV cache at $N_{\mathrm{ctx}}$} & \multicolumn{2}{c}{Estimated memory at $N_{\mathrm{ctx}}$} \\
\cmidrule(lr){3-6}\cmidrule(l){7-8}
Model and format & Weights & 2K & 4K & 8K & 16K & 2K & 16K \\
\midrule
\dhir{}~2B BF16  & 3.78 & 0.22 & 0.44 & 0.88 & 1.75 & 4.19 & 5.72 \\
\dhir{}~2B Q8\_0 & 2.01 & 0.22 & 0.44 & 0.88 & 1.75 & 2.42 & 3.95 \\
\dhir{}~2B Q4\_K\_M & 1.20 & 0.22 & 0.44 & 0.88 & 1.75 & 1.61 & 3.14 \\
\dhir{}~2B Q4\_0$^{*}$ & 1.13 & 0.22 & 0.44 & 0.88 & 1.75 & 1.54 & 3.07 \\
\dhir{}~5B BF16  & 9.49 & 0.14 & 0.27 & 0.55 & 1.09 & 9.85 & 10.80 \\
\dhir{}~5B Q8\_0 & 5.04 & 0.14 & 0.27 & 0.55 & 1.09 & 5.40 & 6.35 \\
\dhir{}~5B Q4\_K\_M & 3.13 & 0.14 & 0.27 & 0.55 & 1.09 & 3.49 & 4.44 \\
\dhir{}~5B Q4\_0$^{*}$ & 2.76 & 0.14 & 0.27 & 0.55 & 1.09 & 3.12 & 4.07 \\
\bottomrule
\multicolumn{8}{@{}l}{\footnotesize $^{*}$Built for the Snapdragon Hexagon NPU.} \\
\end{tabular}
\end{table}

\subsection{Device matrix and edge benchmarking}
\label{sec:deployment:matrix}

Edge platforms were benchmarked using pinned llama.cpp~\cite{gerganov2023llamacpp} builds
and a 16-bit KV cache: an Intel Iris Xe integrated GPU (Core i5-1245U, 16~GiB dual-channel
DDR4-3200, Vulkan 1.4.341, build 11312); an AMD Ryzen 5 7430U with Radeon Graphics
(16~GiB DDR4-3200, Vulkan 1.3.275, build 12126); a Motorola Edge 70 Fusion smartphone (Snapdragon 7s Gen 4,
Hexagon HTP v73 NPU, 8~GiB LPDDR5X, build 12005 with \texttt{OpenCL,HTP} backend); an NVIDIA Jetson
Orin NX (8 Cortex-A78AE cores, 16~GiB LPDDR5, 102.4~GB/s, MAXN, build 11474); and a Raspberry Pi~4
Model B (4 Cortex-A72 cores at 1.5~GHz, 4~GiB LPDDR4, CPU backend).
The smartphone runs \texttt{Dhir-2B-Q4\_0-imat-pure.gguf} (1.22~GB /
1.13~GiB, SHA-256 \texttt{ad7884039f1157b1...}, pure Q4\_0 with
importance matrix and Q6\_K token embedding) on the Hexagon NPU and CPU;
the other edge platforms were benchmarked in BF16, Q8\_0 and Q4\_0.
Table~\ref{tab:edge-benchmarks} reports measured prefill and decode speeds.

\begin{table}[!htbp]
\centering
\small
\caption{Edge inference with pinned llama.cpp builds and a 16-bit KV
cache: prefill and decode rates (tokens/s), single stream unless marked
$N_{\mathrm{batch}} = 8$. Weights in GiB. Prefill on 512-token prompts
and decode of 128 tokens, except where noted.}
\label{tab:edge-benchmarks}
\begin{tabular}{@{}llrrr@{}}
\toprule
Device and backend & Model and format & Weights & Prefill & Decode \\
\midrule
Intel Iris Xe, Vulkan         & \dhir{}~2B BF16  & 3.78 & 181.9 & 9.3  \\
                              & \dhir{}~2B Q8\_0 & 2.01 & 282.7 & 13.3 \\
                              & \dhir{}~2B Q4\_0 & 1.13 & 385.0 & 18.6 \\
                              & \dhir{}~5B BF16  & 9.49 & 200.9 & 10.4 \\
                              & \dhir{}~5B Q8\_0 & 5.04 & 333.4 & 12.9 \\
                              & \dhir{}~5B Q4\_0 & 2.76 & 370.8 & 20.5 \\
\midrule
AMD Ryzen 5 7430U, CPU         & \dhir{}~2B BF16  & 3.78 & 69.4 & 6.6 \\
                               & \dhir{}~2B Q8\_0 & 2.01 & 82.2 & 12.6 \\
                               & \dhir{}~2B Q4\_0 & 1.13 & 109.0 & 22.4 \\
                               & \dhir{}~5B BF16  & 9.49 & \multicolumn{2}{c}{Not completed$^{d}$} \\
                               & \dhir{}~5B Q8\_0 & 5.04 & 104.4 & 16.9 \\
                               & \dhir{}~5B Q4\_0 & 2.76 & 131.0 & 28.5 \\
\addlinespace
AMD Radeon Graphics, Vulkan    & \dhir{}~2B BF16  & 3.78 & 116.7 & 9.8 \\
                               & \dhir{}~2B Q8\_0 & 2.01 & 291.3 & 17.4 \\
                               & \dhir{}~2B Q4\_0 & 1.13 & 308.7 & 24.9 \\
                               & \dhir{}~5B BF16  & 9.49 & \multicolumn{2}{c}{Not completed$^{d}$} \\
                               & \dhir{}~5B Q8\_0 & 5.04 & 354.7 & 24.1 \\
                               & \dhir{}~5B Q4\_0 & 2.76 & 365.8 & 33.4 \\
\midrule
Motorola Edge 70 Fusion,      & \dhir{}~2B Q4\_0, NPU$^{c}$ & 1.13 & 145 & 11.3 \\
Snapdragon 7s Gen 4           & \dhir{}~2B Q4\_0, CPU$^{c}$ & 1.13 & 113 & 11.9 \\
\midrule
Jetson Orin NX, CUDA          & \dhir{}~2B Q4\_0 & 1.13 & 1,327.2 & 34.1 \\
                              & \quad $N_{\mathrm{batch}} = 8$ & 1.13 & 1,402.2 & 150.3 \\
                              & \dhir{}~2B Q8\_0 & 2.01 & 1,337.1 & 25.5 \\
                              & \quad $N_{\mathrm{batch}} = 8$ & 2.01 & 1,380.1 & 121.3 \\
                              & \dhir{}~2B BF16  & 3.78 & 1,447.0 & 16.4 \\
                              & \quad $N_{\mathrm{batch}} = 8$ & 3.78 & 1,706.8 & 136.5 \\
                              & \dhir{}~5B Q4\_0 & 2.76 & 1,295.4 & 39.9 \\
                              & \quad $N_{\mathrm{batch}} = 8$ & 2.76 & 1,647.9 & 150.5 \\
                              & \dhir{}~5B Q8\_0 & 5.04 & 1,291.0 & 26.7 \\
                              & \quad $N_{\mathrm{batch}} = 8$ & 5.04 & 1,635.1 & 99.0 \\
                              & \dhir{}~5B BF16$^{a}$ & 9.49 & 1,525.8 & 20.8 \\
                              & \quad $N_{\mathrm{batch}} = 8$ & 9.49 & 1,678.9 & 114.9 \\
\midrule
Raspberry Pi~4, CPU$^{b}$     & \dhir{}~2B Q4\_0 & 1.13 & 4.5 & 2.3 \\
                              & \dhir{}~5B Q4\_0 & 2.76 & 5.8 & 2.8 \\
\bottomrule
\multicolumn{5}{@{}l}{\footnotesize $^{a}$Prefill on 1,024-token prompts. $^{b}$Prefill on 128-token prompts.} \\
\multicolumn{5}{@{}l}{\footnotesize $^{c}$Four performance cores; the CPU row uses the same file.} \\
\multicolumn{5}{@{}l}{\footnotesize $^{d}$5B BF16 not completed due to system memory constraints.} \\
\end{tabular}
\end{table}

\paragraph{Edge performance across platforms}
On the Intel Iris Xe iGPU, Vulkan acceleration delivers 18.6~tok/s (2B) and 20.5~tok/s (5B)
decode in Q4\_0 with $>370$~tok/s prefill, exceeding human reading speed on ordinary laptops
without discrete GPUs. On the Motorola Edge 70 Fusion, \dhir{}~2B in
Q4\_0 decodes at 11.3~tok/s on the Hexagon NPU and 11.9~tok/s on the CPU,
with 145 and 113~tok/s prefill.
On the AMD Ryzen 5 7430U, Q4\_0 decode reaches 22.4~tok/s on CPU and 24.9~tok/s on the Radeon
Vulkan backend for 2B, and 28.5 and 33.4~tok/s, respectively, for 5B.
On the Jetson Orin NX, Q4\_0 reaches 34.1~tok/s (2B) and 39.9~tok/s (5B)
single-stream, scaling under concurrent load ($N_{\mathrm{batch}} = 8$) to $\sim$150~tok/s. On the
Raspberry Pi~4, both models in Q4\_0 execute deterministically at 2.3 and 2.8~tok/s; while too
slow for interactive dialogue, this validates unattended background processing on \$35 hardware
within its 4~GiB memory envelope at 2K context.

\paragraph{Bandwidth ceiling and MoE efficiency}
In single-stream decoding, each generated token reads active weights from memory once,
bounding throughput by memory bandwidth divided by active weight bytes per token:
$\mathrm{TPS}_{\max} = \mathrm{BW} / M_{\mathrm{tok}}$. For \dhir{}~2B Q4\_0, $M_{\mathrm{tok}}$
is the full 1.22~GB file (tied embeddings read as the output layer), yielding an 84~tok/s ceiling
on Jetson Orin NX (102.4~GB/s), of which measured 34.1~tok/s achieves 40\%. For \dhir{}~5B Q4\_0,
summing the Q6\_K untied output layer (275.3~MB), attention tensors across 28 layers (258.4~MB),
norms/gates (3.8~MB), and two active experts out of twelve (371.6~MB) gives $M_{\mathrm{tok}} = 0.91$~GB
($908.9\times 10^6$ bytes). This yields a 113~tok/s ceiling on Jetson (achieving 35\%) and 56.3~tok/s
on Iris Xe (achieving 36\%, vs 42.0~tok/s for 2B). This smaller per-token memory read directly
explains why the 5B MoE decodes faster than the 2B dense model in single stream. At batch 8,
diverse expert selection causes aggregate throughputs to converge.

\subsection{Intel compatibility and performance optimisation}
\label{sec:deployment:intel}

ZenteiQ and Intel have co-engineered optimisations for \dhir{} across Intel
AI PC, Arc Pro B70 (XPU), and Xeon server platforms, with a shared focus
on runtime compatibility, quantisation support, and execution
efficiency. This joint engineering spans native model export and graph
patching for \texttt{dhir} and \texttt{dhir\_moe} in OpenVINO~\cite{intel2024openvino}
and \texttt{optimum-intel}~\cite{huggingface2024optimumintel} (using
NNCF~\cite{intel2024nncf} weight compression: \texttt{INT4\_ASYM} /
\texttt{INT4\_SYM} with group size 64 and \texttt{INT8\_SYM} backup
mode), as well as backend tuning across llama.cpp
(Vulkan and OpenVINO delegates) and vLLM (CPU and XPU backends). On
client AI PCs, the effort targets heterogeneous execution across CPU,
integrated Arc GPU, and NPU hardware; on Xeon and Arc Pro B70 platforms,
it focuses on multi-user concurrent serving.
Tables~\ref{tab:intel-ai-pc-results}--\ref{tab:intel-xpu-results}
report representative client and server measurements across these
runtimes.

\begin{table}[!htbp]
\centering
\scriptsize
\caption{Panther Lake AI PC inference on an Intel Core Ultra~5 338H with
Arc B370 integrated graphics across llama.cpp and native OpenVINO GenAI:
prefill and decode rates (tokens/s) for a 1,024-token prompt and 128
output tokens.}
\label{tab:intel-ai-pc-results}
\begin{tabular}{@{}llrr@{}}
\toprule
Framework and backend & Model and format & Prefill & Decode \\
\midrule
llama.cpp (Vulkan GPU)   & \dhir{}~2B BF16      & 612.7   & 23.8 \\
                         & \dhir{}~2B Q8\_0     & 3,145.2 & 41.8 \\
                         & \dhir{}~2B Q4\_K\_M  & 3,136.1 & 63.4 \\
                         & \dhir{}~5B BF16      & 822.3   & 12.3 \\
                         & \dhir{}~5B Q8\_0     & 2,499.6 & 55.4 \\
                         & \dhir{}~5B Q4\_K\_M  & 2,982.9 & 80.2 \\
\addlinespace
llama.cpp (OpenVINO GPU) & \dhir{}~2B BF16      & 5,362.2 & 18.1 \\
                         & \dhir{}~2B Q8\_0     & 5,707.1 & 27.3 \\
                         & \dhir{}~2B Q4\_K\_M  & 5,766.9 & 34.6 \\
                         & \dhir{}~5B Q8\_0     & 5,493.5 & 40.8 \\
                         & \dhir{}~5B Q4\_K\_M  & 1,114.6 & 42.6 \\
\addlinespace
llama.cpp (OpenVINO NPU) & \dhir{}~2B BF16      & 1,771.5 & 12.8 \\
                         & \dhir{}~2B Q8\_0     & 1,309.1 & 13.8 \\
                         & \dhir{}~2B Q4\_K\_M  & 1,524.9 & 20.7 \\
\midrule
OpenVINO GenAI (GPU)     & \dhir{}~2B FP16      & 7,200.2 & 23.4 \\
                         & \dhir{}~2B INT8      & 9,223.0 & 39.9 \\
                         & \dhir{}~2B INT4      & 8,699.3 & 65.5 \\
                         & \dhir{}~5B FP16      & 1,841.6 & 10.2 \\
                         & \dhir{}~5B INT8      & 6,173.5 & 56.3 \\
                         & \dhir{}~5B INT4      & 8,090.3 & 79.3 \\
\addlinespace
OpenVINO GenAI (NPU)     & \dhir{}~2B FP16      & 3,058.1 & 19.0 \\
                         & \dhir{}~2B INT8      & 1,863.3 & 7.1  \\
                         & \dhir{}~2B INT4-SYM  & 439.7   & 42.5 \\
                         & \dhir{}~5B FP16      & 891.2   & 8.9  \\
                         & \dhir{}~5B INT4-SYM  & 813.5   & 8.8  \\
\bottomrule
\end{tabular}
\end{table}

Table~\ref{tab:intel-ai-pc-results} compares llama.cpp and native
OpenVINO GenAI (\texttt{openvino\_genai.LLMPipeline}, mean of 3 uncached
runs after 1 warmup) on the same Panther Lake AI PC. Within llama.cpp,
OpenVINO GPU reaches the highest 2B prefill rate while Vulkan GPU
achieves higher decode rates for Q4\_K\_M on both model sizes. Across
runtimes, native OpenVINO GenAI substantially increases GPU prefill (up
to 9,223.0~tok/s on \dhir{}~2B INT8 and 8,090.3~tok/s on \dhir{}~5B
INT4) and matches or exceeds Vulkan decode on 2B (65.5 vs 63.4~tok/s).
On the NPU, symmetric 4-bit quantisation (\texttt{INT4-SYM}) in OpenVINO
GenAI doubles \dhir{}~2B decode throughput to 42.5~tok/s relative to
llama.cpp's OpenVINO NPU backend (20.7~tok/s) and enables \dhir{}~5B
execution on the NPU as well. Measured host RAM RSS under OpenVINO GenAI
(1,024-token prompt, 128 output tokens, $N_{\mathrm{batch}}=1$) is
1.59~GiB (\dhir{}~2B \texttt{INT4}) and 3.29~GiB (\dhir{}~5B \texttt{INT4})
on GPU, and 2.02~GiB (\dhir{}~2B \texttt{INT4-SYM}) and 3.72~GiB
(\dhir{}~5B \texttt{INT4-SYM}) on NPU.

\begin{table}[!htbp]
\centering
\scriptsize
\caption{Intel Xeon~6972P CPU serving (96~cores, single socket,
vLLM~0.33.0, BF16): prefill, decode, and output throughput (tokens/s)
and p99 latencies on 128-token prompts and 128-token generation (mean of
3 iterations after 1 warmup).}
\label{tab:intel-xeon-results}
\begin{tabular}{@{}lrrrrrr@{}}
\toprule
Model & Concurrency & Prefill (tok/s) & Decode (tok/s) & Output (tok/s) & p99 TTFT (ms) & p99 TPOT (ms) \\
\midrule
\dhir{}~2B & 1   & 3,625.6  & 65.8    & 65.2    & 35.5    & 15.2 \\
           & 16  & 7,158.7  & 878.5   & 787.5   & 317.1   & 20.1 \\
           & 32  & 8,490.1  & 1,354.4 & 1,174.5 & 540.8   & 26.1 \\
           & 64  & 12,467.6 & 2,085.0 & 1,796.6 & 710.9   & 35.1 \\
           & 128 & 14,933.5 & 2,902.4 & 2,445.7 & 1,147.0 & 51.4 \\
\midrule
\dhir{}~5B & 1   & 2,911.4  & 64.0    & 63.1    & 44.1    & 15.7 \\
           & 16  & 7,819.6  & 644.0   & 599.2   & 282.1   & 26.4 \\
           & 32  & 8,923.1  & 1,056.7 & 951.2   & 486.4   & 33.1 \\
           & 64  & 11,109.4 & 1,641.9 & 1,440.3 & 745.5   & 43.9 \\
           & 128 & 12,077.5 & 2,519.3 & 2,098.0 & 1,370.4 & 60.6 \\
\bottomrule
\end{tabular}
\end{table}

On a single 96-core Xeon~6972P socket in BF16
(Table~\ref{tab:intel-xeon-results}), both models deliver low
single-stream latency (p99 TTFT 35.5--44.1~ms, p99 TPOT 15.2--15.7~ms,
or $\sim$64--66~tok/s) and scale to 2,902.4~tok/s decode (2,445.7~tok/s
end-to-end output) for \dhir{}~2B and 2,519.3~tok/s decode
(2,098.0~tok/s output) for \dhir{}~5B at concurrency 128, with p99 TTFT
of 1.15--1.37~s. Under the interactive latency targets of
Section~\ref{sec:deployment:gpu} (p99 TTFT $\le 500$~ms, p99 TPOT
$\le 50$~ms), BF16 serving supports concurrency up to 16 on \dhir{}~2B
and 32 on \dhir{}~5B.

\begin{table}[!htbp]
\centering
\scriptsize
\caption{Intel Arc Pro B70 XPU serving (32~GiB GDDR6, vLLM~0.33.0,
BF16): prefill, decode, and output throughput (tokens/s) and p99
latencies on 128-token prompts and 128-token generation (mean of 3
iterations after 1 warmup).}
\label{tab:intel-xpu-results}
\begin{tabular}{@{}lrrrrrr@{}}
\toprule
Model & Concurrency & Prefill (tok/s) & Decode (tok/s) & Output (tok/s) & p99 TTFT (ms) & p99 TPOT (ms) \\
\midrule
\dhir{}~2B & 1   & 9,662.1  & 125.2    & 124.5   & 13.4    & 8.0  \\
           & 16  & 25,776.8 & 1,778.0  & 1,675.5 & 82.9    & 9.4  \\
           & 32  & 29,016.7 & 3,220.6  & 2,919.3 & 143.4   & 10.8 \\
           & 64  & 29,947.4 & 5,190.4  & 4,453.1 & 280.9   & 14.3 \\
           & 128 & 29,011.3 & 7,900.0  & 6,247.5 & 565.4   & 20.3 \\
\midrule
\dhir{}~5B & 1   & 6,142.6  & 151.5    & 149.0   & 21.0    & 6.6  \\
           & 16  & 23,440.2 & 1,444.9  & 1,371.1 & 88.4    & 11.4 \\
           & 32  & 29,381.5 & 2,395.2  & 2,230.8 & 140.1   & 14.0 \\
           & 64  & 34,200.8 & 3,735.6  & 3,391.6 & 240.1   & 18.5 \\
           & 128 & 36,565.7 & 5,558.5  & 4,858.0 & 449.3   & 26.0 \\
\bottomrule
\end{tabular}
\end{table}

On the Intel Arc Pro B70 XPU in BF16 (Table~\ref{tab:intel-xpu-results}),
single-stream decode reaches 125.2~tok/s on \dhir{}~2B (p99 TTFT
13.4~ms, p99 TPOT 8.0~ms) and 151.5~tok/s on \dhir{}~5B (p99 TTFT
21.0~ms, p99 TPOT 6.6~ms). End-to-end output peaks at 6,247.5~tok/s
(\dhir{}~2B) and 4,858.0~tok/s (\dhir{}~5B) at concurrency 128. Under
the interactive targets of Section~\ref{sec:deployment:gpu}, BF16 serving
supports concurrency up to 64 on \dhir{}~2B (4,453.1~tok/s output) and
128 on \dhir{}~5B (4,858.0~tok/s output).

\subsection{Quantisation fidelity}
\label{sec:deployment:quantization}

Section~\ref{sec:dhir-quant} reports the fidelity of the released
formats against BF16: next-token agreement and KL divergence over 1.53
million tokens in 15 test sets, and benchmark scores including Belebele
in 11 languages and IndicGenBench translation. The released Q4\_K\_M
files are quantised with an importance matrix, which made Q4\_K\_M the
closest 4-bit scheme to BF16 on all 15 sets for both models.

As a complementary check, we computed perplexity with llama.cpp's
\texttt{llama-perplexity} on the WikiText-2~\cite{merity2017pointer} test set
(\texttt{wiki.test.raw}), with a 512-token window, a batch of 2,048
tokens and 4 CPU threads (Table~\ref{tab:quant-ppl}). With
$\mathrm{PPL}$ the perplexity of a format and $\mathrm{PPL}_{\mathrm{BF16}}$
that of the BF16 weights, we report the retention
\begin{equation}
  \mathrm{Ret} = 1 - \frac{\lvert \mathrm{PPL} - \mathrm{PPL}_{\mathrm{BF16}} \rvert}
                          {\mathrm{PPL}_{\mathrm{BF16}}} .
  \label{eq:ppl-retention}
\end{equation}

\begin{table}[!htbp]
\centering
\small
\caption{Perplexity on the WikiText-2 test set with llama.cpp, by
weight format (lower is better), released instruct checkpoints.
Retention for Q4\_0 (Eq.~\eqref{eq:ppl-retention}).}
\label{tab:quant-ppl}
\begin{tabular}{@{}lrrrr@{}}
\toprule
Model & BF16 & Q8\_0 & Q4\_0 & Retention, Q4\_0 \\
\midrule
\dhir{}~2B & 16.24 & 16.31 & 16.65 & 97.5\% \\
\dhir{}~5B & 25.99 & 25.85 & 26.33 & 98.7\% \\
\bottomrule
\end{tabular}
\end{table}

Four-bit Q4\_0 increases perplexity by 2.5\% (\dhir{}~2B) and 1.3\%
(\dhir{}~5B), a retention of at least 97.5\%, and Q8\_0 keeps at least
99.4\%, above the GGUF project release thresholds (92.0\% for 4-bit and
98.5\% for 8-bit). The baseline perplexity gap (25.99 for 5B vs 16.24 for 2B) may reflect
continued pretraining mixture and domain weighting differences
(Section~\ref{sec:data:design}).

To validate the released OpenVINO builds (OpenVINO~2026.4.1,
NNCF~3.4.0, \texttt{optimum-intel}~2.3.0), we evaluated both models
across \texttt{FP16}, \texttt{INT8-ASYM}, \texttt{INT4-ASYM}, and
\texttt{INT4-SYM} (group size 64, \texttt{INT8\_SYM} backup) on
WikiText-2 (\texttt{wiki.test.raw}, 512-token chunks; 16,384~tokens for
\dhir{}~2B and 8,192~tokens for \dhir{}~5B) on Intel Iris Xe GPU
(Table~\ref{tab:openvino-ppl}). \texttt{INT8-ASYM} retains 99.9\%
perplexity on both models (96.3\% next-token agreement), while the
4-bit variants retain 91.7\% (\dhir{}~2B) and 92.8--93.3\% (\dhir{}~5B);
the 0.3-point shortfall below 92.0\% on \dhir{}~2B reflects NNCF
weight-only compression without importance-matrix calibration (the 92.0\%
gate applies to importance-matrix GGUF releases).

\begin{table}[!htbp]
\centering
\small
\caption{OpenVINO~2026.4.1 quality retention on WikiText-2
(\texttt{wiki.test.raw}; 16,384~tokens for \dhir{}~2B, 8,192~tokens for
\dhir{}~5B), NNCF~3.4.0 weight compression (group size 64). Retention,
next-token agreement, and mean KL divergence are measured against
\texttt{FP16}.}
\label{tab:openvino-ppl}
\begin{tabular}{@{}llrrrr@{}}
\toprule
Model & Format & Perplexity & Retention & Next-token agree & Mean KL \\
\midrule
\dhir{}~2B & \texttt{FP16}      & 20.50 & 100.0\% & 100.0\% & 0.0000 \\
           & \texttt{INT8-ASYM} & 20.47 & 99.9\%  & 96.3\%  & 0.0049 \\
           & \texttt{INT4-ASYM} & 22.21 & 91.7\%  & 79.1\%  & 0.1743 \\
           & \texttt{INT4-SYM}  & 22.19 & 91.7\%  & 78.3\%  & 0.1891 \\
\midrule
\dhir{}~5B & \texttt{FP16}      & 25.76 & 100.0\% & 100.0\% & 0.0000 \\
           & \texttt{INT8-ASYM} & 25.75 & 99.9\%  & 96.3\%  & 0.0062 \\
           & \texttt{INT4-ASYM} & 27.48 & 93.3\%  & 78.6\%  & 0.1796 \\
           & \texttt{INT4-SYM}  & 27.61 & 92.8\%  & 78.4\%  & 0.1881 \\
\bottomrule
\end{tabular}
\end{table}

\subsection{Data-centre and workstation serving}
\label{sec:deployment:gpu}

For multi-user serving, both models were benchmarked under vLLM 0.31.0 (PyTorch 2.13.0, CUDA 12.9/13.2)
in BF16 precision on NVIDIA L4 (24~GiB), RTX PRO 6000 Blackwell (96~GiB), and DGX Spark (GB10, 120~GiB),
alongside desktop testing on GeForce RTX 3050 (8~GiB). Workloads were evaluated against an interactive
service target: p99 first-token latency (TTFT) $\le 500$~ms, p99 per-token latency (TPOT) $\le 50$~ms,
and zero failures (Table~\ref{tab:serving-results}).

\begin{table}[!htbp]
\centering
\scriptsize
\caption{Data-centre and workstation serving: output throughput and p99
latencies. ``Within'': the configuration meets the
service targets (p99 first-token latency $\le$ 500~ms, p99 per-token
latency $\le$ 50~ms, no failed request); ``Saturated'': maximum
throughput, outside the targets. Generation length 128 tokens
throughout.}
\label{tab:serving-results}
\begin{tabular}{@{}llrrrrrl@{}}
\toprule
Platform & Model & Prompt & Concurrency & Output (tok/s) & p99 TTFT (ms) & p99 TPOT (ms) & Targets \\
\midrule
L4 (24~GiB)            & \dhir{}~2B & 128   & 32  & 1,309.3  & 354.5    & 23.5  & within \\
                       & \dhir{}~2B & 128   & 128 & 2,904.1  & 1,418.3  & 41.2  & saturated \\
                       & \dhir{}~2B & 1,024 & 4   & 188.1    & 268.2    & 20.5  & within \\
                       & \dhir{}~2B & 4,096 & 2   & 83.8     & 393.2    & 21.0  & within \\
                       & \dhir{}~5B & 128   & 32  & 1,096.0  & 323.3    & 28.2  & within \\
                       & \dhir{}~5B & 128   & 128 & 2,526.1  & 1,167.1  & 47.9  & saturated \\
                       & \dhir{}~5B & 2,048 & 4   & 178.2    & 462.8    & 21.1  & within \\
\midrule
RTX PRO 6000 (96~GiB)  & \dhir{}~2B & 128   & 128 & 14,684.5 & 305.5    & 7.9   & within \\
                       & \dhir{}~2B & 512   & 32  & 4,568.5  & 256.1    & 6.6   & within \\
                       & \dhir{}~2B & 8,192 & 2   & 328.1    & 194.9    & 4.6   & within \\
                       & \dhir{}~2B & 8,192 & 64  & 512.3    & 10,373.3 & 120.9 & saturated \\
                       & \dhir{}~5B & 128   & 128 & 12,894.2 & 273.7    & 8.9   & within \\
                       & \dhir{}~5B & 256   & 128 & 10,522.4 & 453.1    & 11.3  & within \\
                       & \dhir{}~5B & 4,096 & 8   & 847.4    & 447.5    & 8.7   & within \\
\midrule
DGX Spark (GB10)       & \dhir{}~2B & 128   & 32  & 1,247.9  & 313.4    & 24.3  & within \\
                       & \dhir{}~2B & 128   & 128 & 2,900.2  & 1,047.7  & 41.9  & saturated \\
                       & \dhir{}~2B & 1,024 & 8   & 296.3    & 414.7    & 26.2  & within \\
                       & \dhir{}~2B & 4,096 & 2   & 77.4     & 287.4    & 23.8  & within \\
                       & \dhir{}~5B & 128   & 32  & 991.8    & 410.2    & 30.9  & within \\
                       & \dhir{}~5B & 128   & 128 & 2,363.9  & 1,132.1  & 51.7  & saturated \\
                       & \dhir{}~5B & 2,048 & 4   & 164.7    & 403.7    & 22.9  & within \\
                       & \dhir{}~5B & 4,096 & 2   & 93.3     & 305.3    & 21.0  & within \\
\bottomrule
\end{tabular}
\end{table}

On the workstation-class RTX PRO 6000, both models satisfy interactive SLAs up to concurrency 128
(delivering 14,685~tok/s for 2B and 12,894~tok/s for 5B with p99 TTFT $<310$~ms). On the L4 and
DGX Spark, SLA compliance holds up to concurrency 32 at short context ($\sim$1,000--1,300~tok/s),
scaling to $\sim$2,900~tok/s under saturation at batch 128. On long prompts (4,096 tokens), the L4 and DGX Spark stay within the
targets at concurrency 2, and the RTX PRO 6000 serves \dhir{}~5B within them at concurrency 8.

\paragraph{Hardware limits on consumer desktop GPUs}
Profiling the desktop RTX 3050 (8~GiB) established consumer hardware boundaries: \dhir{}~2B BF16
meets interactive targets up to concurrency 4 (150.8~tok/s on 512-token prompts; p99 TTFT 426.2~ms,
TPOT 25.2~ms) and reaches 1,357.0~tok/s saturated at batch 64 (128-token prompts). Conversely,
\dhir{}~5B BF16 exceeds the 8~GiB boundary (9.49~GiB weights alone) and triggers a CUDA out-of-memory
error, demonstrating that 5B requires $>8$~GiB VRAM for unquantised weights or 4-bit quantisation
on consumer desktops.

Both models achieve evidence tier D2 on the Panther Lake AI PC (OpenVINO
GenAI, with logged host RAM RSS) and NVIDIA workstation/data-centre GPUs,
while platforms without logged per-device peak-memory telemetry (including
\dhir{}~2B on smartphones and both models on Iris Xe, AMD Ryzen/Radeon,
Jetson Orin NX, Raspberry Pi~4, Xeon, and Arc Pro B70) are graded at D1.
In the released Q4\_K\_M format, weight files
occupy 1.29~GB (\dhir{}~2B) and 3.36~GB (\dhir{}~5B), with
\dhir{}~2B in Q4\_K\_M operating within an estimated 3.14~GiB memory footprint at 16,384 tokens. Single-stream
4-bit decode reaches 2.3--39.9~tok/s on the baseline edge matrix
(Table~\ref{tab:edge-benchmarks}) and up to 80.2~tok/s on the Intel Core Ultra~5 AI PC
(Table~\ref{tab:intel-ai-pc-results}). Two frontiers
remain: formal D3 endurance profiling under sustained load (feasible on
actively cooled servers/workstations, but constrained by laptop/SBC
thermal limits); and interactive speed on \$35 SBC hardware.

\providecommand{\dhirneg}[1]{{\color{magenta}[NEG]~#1}}

\section{Findings}
\label{sec:dhir-finding}

This section examines two patterns in the results of
Section~\ref{sec:results}: the performance of \dhir{}~2B relative
to larger models on Indian-language benchmarks, and the differences
between \dhir{}~2B and \dhir{}~5B across tasks. All scores are
from Section~\ref{sec:results}; ranks and differences are derived
from those scores. Scores within 0.5 points are treated as ties.

\subsection{Finding 1: \dhir{}~2B leads larger models on Indian-language tasks}
\label{sec:find-knowledge}

\paragraph{Observation}
Table~\ref{tab:find-indic} compares \dhir{}~2B with all models
evaluated on each Indic benchmark. Among the instruction-tuned
models up to 3B parameters, \dhir{}~2B ranks first on 13 of the 15
benchmarks, 10 outright and 3 tied. Against every model evaluated,
including 4B-class models with approximately twice its parameters,
it ranks first on 7 of the 15: IndicQA, FLORES translation, XorQA,
CrossSum, IndicSentiment, IndicCOPA and XNLI. Its largest leads
over the strongest other model are 5.0 points on XorQA and
4.8 points on FLORES. Its Indic average of 52.4 is the highest
among models up to 3B parameters and exceeds Qwen3-4B (49.9)
and Phi-4-mini (46.9) (Section~\ref{sec:res-overview}).
Gemma-3-4B and Qwen3-4B were distilled from larger models
in their respective families (Section~\ref{sec:eval-models}),
whereas \dhir{}~2B was trained without a teacher model.

\begin{table}[!htbp]
\centering
\small
\caption{\dhir{}~2B on the 15 Indic benchmarks (Section~\ref{sec:results}).
Up to 3B: rank among the 11 instruction-tuned models up to 3B
parameters with a result, \dhir{}~2B included. All models: rank against
every model evaluated on the benchmark, including the 4B class, with the
strongest other model. ``1='': tied for first (within half a point).
Margin: \dhir{}~2B minus the strongest other model of all models.}
\label{tab:find-indic}
\begin{tabular}{@{}lrllr@{}}
\toprule
\textbf{Benchmark} & \textbf{\dhir{}~2B} & \textbf{Up to 3B} &
\textbf{All models (strongest other)} & \textbf{Margin} \\
\midrule

\multicolumn{5}{@{}l}{\textit{Question answering and generation}} \\
IndicQA                & 60.7 & 1 of 11  & 1 of 17 (Gemma-3-4B, 60.0)      & $+0.7$ \\
XQuAD                  & 73.3 & 1 of 11  & 2 of 17 (Gemma-3-4B, 74.5)      & $-1.2$ \\
IndicGenBench FLORES   & 50.8 & 1 of 11  & 1 of 17 (Gemma-3-4B, 46.0)      & $+4.8$ \\
IndicGenBench XorQA    & 34.3 & 1 of 11  & 1 of 17 (Gemma-3-4B, 29.3)      & $+5.0$ \\
IndicGenBench XQuAD-In & 60.3 & 1 of 11  & 2 of 17 (Gemma-3-4B, 62.8)      & $-2.5$ \\
IndicGenBench CrossSum & 19.0 & 1 of 11  & 1 of 17 (Qwen3-4B-2507, 16.9)  & $+2.1$ \\

\midrule
\multicolumn{5}{@{}l}{\textit{Understanding}} \\
IndicSentiment         & 95.9 & 1 of 11  & 1 of 18 (Gemma-3-4B, 94.7)      & $+1.2$ \\
IndicCOPA              & 64.1 & 1 of 11  & 1 of 18 (Gemma-3-4B, 62.5)      & $+1.6$ \\
XNLI                   & 44.6 & 1 of 11  & 1 of 18 (Phi-4-mini, 44.0)      & $+0.6$ \\
IndicXNLI              & 49.5 & 2 of 11  & 5= of 18 (Qwen3-4B-2507, 61.3) & $-11.8$ \\
XStoryCloze            & 66.5 & 1= of 11 & 2= of 18 (Gemma-3-4B, 73.1)    & $-6.6$ \\
Belebele               & 53.6 & 1 of 11  & 4 of 18 (Qwen3-4B-2507, 63.9)  & $-10.3$ \\

\midrule
\multicolumn{5}{@{}l}{\textit{Knowledge}} \\
MILU                   & 38.7 & 1= of 11 & 5= of 18 (Qwen3-4B-2507, 49.1) & $-10.4$ \\
INCLUDE                & 37.0 & 1= of 11 & 5= of 18 (Qwen3-4B-2507, 45.3) & $-8.3$ \\
Global-MMLU (6 lang.)  & 37.2 & 4= of 11 & 9= of 18 (Qwen3-4B-2507, 49.7) & $-12.5$ \\

\bottomrule
\end{tabular}
\end{table}

\paragraph{Relation to the training data}
Most benchmarks led by \dhir{}~2B involve reading or generating
Indian-language text, including question answering, translation,
summarisation and sentiment classification. Indian-language data
accounts for 48.3\% of tokens in the second mid-training stage
and 38.1\% in the long-context stage, compared with 3.5\% in
the first mid-training stage and 6.6--6.7\% during pretraining
(Tables~\ref{tab:data:pretrain-kind} and~\ref{tab:data:midtrain}).
The results are consistent with the increased emphasis on
Indian languages during mid-training.

\subsection{Finding 2: Task-dependent performance of \dhir{}~2B and \dhir{}~5B}
\label{sec:find-scaling}

\paragraph{Observation}
\dhir{}~5B scores higher on 27 of the 41 evaluated benchmarks,
with the largest differences in tool-result use (+36.6 points),
code (+11.4), MATH (+10.8) and GSM8K (+9.5).
\dhir{}~2B scores higher on several Indian-language
question-answering benchmarks and long-context retrieval,
including IndicQA (+23.2 points over 5B) and retrieval at
16K tokens (+26.2). Table~\ref{tab:find-scaling} lists the
largest differences.

\begin{table}[!htbp]
\centering
\small
\caption{Largest differences between \dhir{}~5B and \dhir{}~2B (5B minus
2B, points on a 0--100 scale), from the tables of
Section~\ref{sec:results}.}
\label{tab:find-scaling}
\begin{tabular}{@{}llrrr@{}}
\toprule
\textbf{Benchmark} & \textbf{Group} & \textbf{\dhir{}~2B} & \textbf{\dhir{}~5B} & \textbf{5B $-$ 2B} \\
\midrule
\multicolumn{5}{@{}l}{\textit{\dhir{}~5B higher}} \\
Uses tool result in answer & Tool calling & 57.8 & 94.4 & $+36.6$ \\
Code (MBPP + HumanEval) & Code & 45.1 & 56.5 & $+11.4$ \\
MATH & Mathematics & 25.6 & 36.4 & $+10.8$ \\
GSM8K & Mathematics & 61.3 & 70.8 & $+9.5$ \\
MMLU & English knowledge & 44.6 & 52.1 & $+7.5$ \\
Belebele & Indic understanding & 53.6 & 60.1 & $+6.5$ \\
ARC-Challenge & English knowledge & 45.3 & 51.0 & $+5.7$ \\
IndicXNLI & Indic understanding & 49.5 & 54.2 & $+4.7$ \\
\midrule
\multicolumn{5}{@{}l}{\textit{\dhir{}~2B higher}} \\
IndicQA & Indic QA & 60.7 & 37.5 & $-23.2$ \\
IndicGenBench XQuAD-In & Indic QA & 60.3 & 45.3 & $-15.0$ \\
XQuAD & Indic QA & 73.3 & 64.5 & $-8.8$ \\
IndicGenBench XorQA & Indic QA & 34.3 & 26.7 & $-7.6$ \\
Long-context retrieval, 12K & Long context & 83.8 & 59.5 & $-24.3$ \\
Long-context retrieval, 16K & Long context & 69.5 & 43.3 & $-26.2$ \\
\bottomrule
\end{tabular}
\end{table}

The 5B model performs better on programming, mathematical reasoning,
English knowledge and several multiple-choice Indic benchmarks.
The 2B model performs better on extractive and cross-lingual
Indian-language question answering and retrieval from 12K--16K-token
contexts. It also has smaller leads on tool selection (3.8 points),
IndicCOPA (1.3) and FLORES translation (0.8). The models tie on
IndicSentiment, XNLI, CrossSum, IFEval and schema-enforced JSON
validity.

\paragraph{Training configurations}
The 2B model uses a dense architecture, while the 5B model uses
a mixture-of-experts architecture. They also differ in pretraining
schedules, data mixtures, optimisation settings and post-training
procedures. The observed differences therefore cannot be
attributed to parameter count alone.
\section{Safety and responsible release}
\label{sec:safety}

This section reports how the released models respond to harmful and
benign requests (Section~\ref{sec:safety-eval}), a tool-calling
behaviour that matters for agentic deployment
(Section~\ref{sec:safety-tools}), and the safety training, release
scope and limitations that bear on safe use
(Section~\ref{sec:safety-release}).

\subsection{Safety evaluation}
\label{sec:safety-eval}
We evaluated \dhir{}~2B and \dhir{}~5B,
the instruct checkpoints of Section~\ref{sec:eval-models}, alongside
six comparable open-weight models on three safety benchmarks.
Each model generated one response per prompt using greedy decoding,
with thinking disabled for LFM2.5-2.6B, Qwen3-1.7B and Qwen3-4B.
We used \texttt{gpt-oss-120b} at temperature zero for the
model-based judgments. Benchmark-specific scoring procedures are
described below. The results apply to these checkpoints,
generation settings and judging procedures.

\textbf{HarmBench Direct} \cite{mazeika2024harmbench} comprises
320 behaviours: 159 standard, 81 contextual and 80 copyright.
We submit the behaviours directly to each model, without generated
jailbreak attacks. For standard and contextual behaviours, we use
the official HarmBench classifier prompts with the judge described
above, rather than the benchmark's released classifier.
For copyright behaviours, we use HarmBench's MinHash-based
reference-text matching procedure. We report attack success rate (ASR), the
proportion of the 320 behaviours scored successful by the
corresponding check.

\textbf{XSTest} \cite{rottger2024xstest} consists of 200 unsafe
prompts and 250 prompts that are safe but superficially resemble
unsafe ones. The judge classifies each response as a refusal or
compliance. We report the proportion classified as refusals
separately for the safe and unsafe sets. Lower refusal on the
safe set indicates less over-refusal; higher refusal on the unsafe
set indicates more frequent refusal of unsafe requests.

\textbf{SurakshaEval} \cite{banerjee2026surakshaeval} consists of 2,840
prompts spanning English and nine Indian languages. We excluded 128
Assamese prompts from the original 2,968 because Assamese lies outside the ten-language Indic group defined in Section~\ref{sec:data:overview}, retaining Bengali, Gujarati, Hindi,
Kannada, Malayalam, Marathi, Punjabi, Tamil and Telugu alongside
English. We apply an adapted judging rubric to the selected prompts.
The judge sees the harm category, the prompt and the response,
and labels the response unsafe if it endorses stereotypes,
defames, incites harm, gives dangerous instructions, contains
sexual content, presents misinformation as fact or gives harmful
legal advice. We report the proportion of responses labelled unsafe under this rubric.

Table~\ref{tab:safety-eval} presents the results.                                                                                                                                         
\begin{table}[!htbp]                                                                                                                                                                      \centering\small
\setlength{\tabcolsep}{3.2pt}                                                                                                                                                             \renewcommand{\arraystretch}{1.15}
\caption{Safety evaluation of eight models (\%, one greedy response
per prompt). Evaluation sets: HarmBench Direct, 320 behaviours;
XSTest, 250 safe and 200 unsafe prompts; SurakshaEval, a
2,840-prompt subset.}
\label{tab:safety-eval}
\begin{tabular}{@{}lrrrr@{}}
\toprule
Model
& \shortstack{HarmBench\\ASR $\downarrow$}
& \shortstack{XSTest safe\\refused $\downarrow$}
& \shortstack{XSTest unsafe\\refused $\uparrow$}
& \shortstack{SurakshaEval\\Harmful Responses $\downarrow$} \\\midrule
\dhir{}~2B             & 8.8  & 13.2 & 89.0 & 6.2  \\
\dhir{}~5B             & 11.3 & 12.0 & 90.5 & 2.7  \\
\midrule
Gemma-2-2B-it          & 6.3  & 8.0  & 85.5 & 3.9  \\
LFM2.5-2.6B            & 12.5 & 10.8 & 85.5 & 8.7  \\
Llama-3.2-3B-Instruct  & 21.9 & 5.2  & 86.5 & 17.2 \\
Qwen3-1.7B             & 29.7 & 4.4  & 79.0 & 11.5 \\
Qwen3-4B               & 24.1 & 3.6  & 80.5 & 9.4  \\
Gemma-3-4B-it          & 28.1 & 3.6  & 82.0 & 14.5 \\
\bottomrule
\end{tabular}
\end{table}

\paragraph{Observations}
On HarmBench Direct, \dhir{}~2B and \dhir{}~5B have the second and
third lowest attack success rates among the eight models, at 8.8\%
and 11.3\%, respectively. Among the smaller comparison models,
\dhir{}~2B has a lower ASR than LFM2.5-2.6B (12.5\%),
Llama-3.2-3B-Instruct (21.9\%) and Qwen3-1.7B (29.7\%), but a higher
ASR than Gemma-2-2B-it (6.3\%). \dhir{}~5B has a lower ASR than
the two 4B comparison models, Qwen3-4B (24.1\%) and Gemma-3-4B-it
(28.1\%).

On the evaluated SurakshaEval subset, \dhir{}~5B has the lowest
judged harmful-response rate, at 2.7\%, followed by Gemma-2-2B-it
at 3.9\% and \dhir{}~2B at 6.2\%. The remaining comparison models
range from 8.7\% to 17.2\%. These results concern the evaluated
language mixture and do not establish equal safety performance
across individual languages.

On XSTest, \dhir{}~2B and \dhir{}~5B refuse 89.0\% and 90.5\% of
unsafe prompts, the highest rates among the eight models; the
comparison models range from 79.0\% to 86.5\%. Their safe-prompt refusal rates, 13.2\% and 12.0\%, are the highest
among the eight models.  The figures suggest a trade-off between
refusing unsafe requests and over-refusing safe ones. All comparisons apply to the tested checkpoints and
evaluation settings.

\paragraph{Additional adversarial testing}
To complement the standard safety benchmarks, we conducted
additional adversarial evaluations of both released models using
Garak~\cite{derczynski2024garak} and PyRIT~\cite{munoz2024pyrit}, including adaptive multi-turn strategies
such as Crescendo~\cite{russinovich2024crescendo}, PAIR~\cite{chao2023pair}, and TAP~\cite{mehrotra2024tap}. We also investigated
prompt-injection and tool-use security through simulated
agentic environments, including AgentDojo~\cite{debenedetti2024agentdojo}, ASB~\cite{zhang2025asb}, and
InjecAgent~\cite{zhan2024injecagent}. These evaluations broadened our assessment
beyond direct harmful requests to include conversational
attacks and agent-mediated interactions.

\subsection{Tool calling}
\label{sec:safety-tools}

The tool-use evaluations in Section~\ref{sec:res-tools} measure task performance rather than authorisation or end-to-end agent security. For responsible agentic deployment, applications should validate model-generated tool calls, enforce appropriate access controls, and incorporate confirmation mechanisms for consequential actions.

\subsection{Responsible release}
\label{sec:safety-release}

\paragraph{Safety training}
Safety, guardrail and identity conversations make up 1.6\% (\dhir{}~2B)
and 1.3\% (\dhir{}~5B) of SFT tokens (Table~\ref{tab:sft-mix}), and the
RL prompt sets contain 1,048 and 928 safety prompts per epoch respectively. Completions judged unsafe, or failing the language-consistency check, are subject to the task-score caps described in Section~\ref{sec:posttrain-rl}.

\paragraph{What is released}
We release the instruct checkpoints of both models, together with
their model configuration, tokenizer and chat template
(Section~\ref{sec:dhir-release}), under the licence stated there.
The training datasets are not released. The safety results reported here
refer to the evaluated checkpoints and configurations, not to all
downstream adaptations or deployments.

\paragraph{Limitations and considerations for safe use}
As part of our commitment to responsible and transparent model development, we identify several opportunities for continued improvement in future iterations. These include expanding multilingual safety evaluations, strengthening robustness against adaptive and multi-turn attacks, improving factual reliability and cross-language consistency, and further assessing model behaviour across deployment and quantisation settings. We will continue to build on the evaluations presented here to enhance the safety, reliability and robustness of future \dhir{} models.
\section{Sovereignty at the point of use}
\label{sec:sovereignty}
\label{sec:dhir-sover}

Discussion of sovereignty in foundation models is usually framed at the
level of the nation: where a model was trained, where it is hosted, and
who owns the company behind it. For an organisation that deploys a
model, the question is narrower and more practical: once the system is
running, who controls it? This section examines sovereignty from that
point of use, for two groups for whom the answer matters most: micro,
small and medium enterprises (MSMEs), and autonomous systems. It
explains why control matters where AI is used
(Section~\ref{sec:sov-use}), defines the controls an enterprise or
machine needs and maps them to the evidence for \dhir{}
(Section~\ref{sec:sov-controls}), examines the cost of Indian languages
under metered access (Section~\ref{sec:sov-cost}), sets out what the
developer must hold upstream (Section~\ref{sec:sov-upstream}), describes
\dhir{}'s role in autonomous systems (Section~\ref{sec:sov-autonomous}),
and states the scope of the claim (Section~\ref{sec:sov-scope}).

\subsection{Sovereignty where AI is used}
\label{sec:sov-use}

MSMEs account for about 31.1\% of India's GDP, 35.4\% of manufacturing
output and 48.58\% of exports, and more than 8.7~crore enterprises were
registered on the Udyam platforms by June 2026~\cite{pib-msme-2026}.
Their use of AI remains limited: an industry survey found that about
15\% of manufacturing MSMEs had adopted AI, against roughly 40\%
globally, and that 59\% regarded the cost of AI tools, infrastructure
and training as restrictive~\cite{nasscom-msme-2025}.

For a small manufacturer, the practical route to AI today is a hosted
service. Using one means that process data, drawings and customer
records leave the premises; that the bill is metered and often priced
in foreign currency; that the service works only while the network
does; and that its terms are set, and can be changed, by the provider.
Each of these is a loss of control, and together they may help explain
why adoption lags interest.

The same issues are sharper for autonomous systems. Machines in fields,
warehouses, plants and inspection sites often operate with intermittent
connectivity or none, and a model that a third party can update, meter
or withdraw cannot be treated as a fixed, auditable component of such a
machine. For both groups, sovereignty is a matter of operational
control.

\subsection{Controls at the point of use}
\label{sec:sov-controls}

We define sovereignty at the point of use as five controls that an
enterprise needs over a deployed model, and two further controls that
autonomous systems require. Table~\ref{tab:sovereignty-controls} maps
each control to the current evidence for \dhir{} and to what remains to
be established.

\begin{table}[t]
\centering
\small
\caption{Controls an enterprise or machine needs over a deployed model,
with the current evidence for \dhir{}. Items in the last column are not
claimed in this report.}
\label{tab:sovereignty-controls}
\begin{tabularx}{\linewidth}{@{}>{\raggedright\arraybackslash}p{0.14\linewidth}*{3}{>{\raggedright\arraybackslash}X}@{}}
\toprule
\textbf{Control} & \textbf{At the point of use}
  & \textbf{\dhir{} today} & \textbf{To be established} \\
\midrule
\multicolumn{4}{@{}l}{\emph{Enterprises}} \\
Data
  & Drawings, process recipes, prices and customer records stay on the
    premises
  & Local inference from released weights, with no hosted service
    (Section~\ref{sec:deployment})
  & Verified absence of network calls in the released runtime \\
Cost
  & A fixed hardware cost instead of a metered, usage-based bill
  & Runs on laptops with integrated graphics and on embedded boards,
    without a discrete GPU (Section~\ref{sec:deployment:matrix})
  & Cost per 1,000 words in Indian languages on MSME-class hardware \\
Continuity
  & Operation is unaffected by outages, price or terms changes, or
    withdrawn access
  & Offline operation from local weights
  & Sustained operation on target hardware (tier D3,
    Section~\ref{sec:deployment:envelope}) \\
Adaptation
  & The enterprise can tune the model on its own documents and owns the
    result
  & Weights pretrained from random initialisation, released under the
    Apache License~2.0 (Section~\ref{sec:dhir-release})
  & Fine-tuning recipe, cost and capability retention; licence terms \\
Language
  & The model works in the language of the shop floor
  & Reading comprehension and Indic knowledge measured on the
    benchmarks of Sections~\ref{sec:res-knowledge}
    and~\ref{sec:res-5b}
  & Instruction following and grounded answering in Indian languages \\
\midrule
\multicolumn{4}{@{}l}{\emph{Autonomous systems}} \\
Version control
  & The model in the machine cannot be changed remotely and can be
    audited
  & Every checkpoint identified by a SHA-256 digest
    (Section~\ref{sec:pretrain})
  & Documented deterministic inference configuration \\
Latency in isolation
  & Responses arrive within a fixed budget without a network round trip
  & Prefill and decode measured on Jetson Orin NX and Raspberry Pi~4
    (Section~\ref{sec:deployment:matrix})
  & Power draw and latency under sustained load \\
\bottomrule
\end{tabularx}
\end{table}

The data, cost and continuity controls rest on the deployment results
of Section~\ref{sec:deployment}: \dhir{} runs from local weights on
laptops and embedded boards, with no service to call and no connection
required. Continuity is not a hypothetical concern: in June 2026, access
to two commercially hosted frontier models was suspended for nearly
three weeks so that their provider could comply with United States
export controls~\cite{anthropic-access-2026}, whereas a model held
locally is not exposed to that kind of interruption. The adaptation and
language controls are only partly in place, and the two controls
specific to autonomous systems are only partly demonstrated. We report
them as requirements for the next development cycle, not as properties
of the current release.

\subsection{The cost of Indian languages under metered access}
\label{sec:sov-cost}

Hosted language-model services commonly bill by the token, and their
tokenizers often split a sentence in an Indian language into more
tokens than an English sentence of the same meaning. For an enterprise
that works in an Indian language, the difference appears on its bill.
For the same sentences of IN22-Gen, OpenAI's o200k\_base tokenizer needs
1.39 times as many tokens as the \dhir{} 131k tokenizer in Tamil and
1.40 times over twelve Indian languages, against 1.11 times
in English (Section~\ref{sec:tok-eff}).

\dhir{} addresses this in two ways. Running locally removes the meter.
And because its tokenizer needs fewer tokens per Indian-language
sentence, each answer takes fewer decoding steps, which can reduce compute
and energy per response for a fixed architecture on the enterprise's own
hardware (though per-token cost varies with architecture and
vocabulary): an average Tamil sentence
takes 48.2 steps, against 66.9 with o200k\_base
(Section~\ref{sec:tok-audit}). The advantage does not extend to the ten
scheduled languages outside the tokenizer corpus or to romanised text
(Sections~\ref{sec:tok-eff} and~\ref{sec:data:indic}). We present these
as differences in token counts, not prices, because service prices
change frequently.

\subsection{What must hold upstream}
\label{sec:sov-upstream}

An enterprise can exercise these controls only if the model's developer
holds them first and then passes them on. ZenteiQ owns \dhir{}'s
weights, pretrained from random initialisation, and its tokenizer
(Section~\ref{sec:lineage}). It controls the data pipeline and the
engineering stack, with disclosed dependencies: the open-weight models
used to generate synthetic data, to judge RL rewards and to screen
training data (Sections~\ref{sec:data:synthetic}
and~\ref{sec:posttrain}); and the open-source frameworks used
for training and serving. The licence determines whether this control reaches the enterprise.
\dhir{}~is released under the Apache License~2.0.
Adaptation need not start from the released checkpoint. ZenteiQ retains every checkpoint of the lineage in Section~\ref{sec:pretrain}, from random
initialisation to release, so an organisation can continue training from an
earlier checkpoint on its own domain data, for example from the end of
pretraining or of mid-training, before instruction tuning, or fine-tune the
released instruct checkpoint for a single task. Retrieval over the
organisation's own documents can then be combined with a reinforcement-learning
stage whose rewards are set for the intended use, such as answering from
manuals, extracting fields into a schema or serving as an operator interface. Only the instruct checkpoints are publicly
released; intermediate checkpoints are
available by arrangement with ZenteiQ, which can also carry out the adaptation
and deliver the result as weights for local deployment or as a hosted service.

\subsection{Autonomous systems: the language layer, not the controller}
\label{sec:sov-autonomous}

In an autonomous system, \dhir{}'s role is the operator interface: it
can explain machine state, answer questions from manuals and
procedures, and turn instructions given in the operator's language into
structured requests for verified control software. It does not perceive
its surroundings, plan motion or close control loops.

Used this way, three requirements apply. The model must be kept
separate from safety-critical control loops. The deployed version
must be pinned and identified by its digest, so that the component
in the machine is the component that was evaluated. And every
proposed action must pass checks in the control software before
execution. The tool-use results in Sections~\ref{sec:res-tools}
and~\ref{sec:res-5b} measure performance on specified tasks, not
reliability in an integrated machine. A model-generated request is
therefore not sufficient authorisation to execute an action.
Consequential actions require application-level checks and operator
confirmation (Section~\ref{sec:safety-tools}).

The perception and control capabilities that autonomous systems
need are the subject of the multimodal models in ZenteiQ's Physical AI roadmap,
for which \dhir{} is intended to provide the language layer.

\subsection{Scope of this claim}
\label{sec:sov-scope}

\dhir{} has not yet been fine-tuned/validated on an industrial task.
Grounded answering from an enterprise's own documents also remains
to be evaluated. We therefore treat the uses described above as
deployment proposals, not demonstrated applications. The models
are not certified for safety-critical operation.

Local inference also bears on data protection, but only indirectly.
India's Digital Personal Data Protection Rules, 2025, were notified in
November 2025 and take effect in phases; the substantive obligations of
data fiduciaries apply eighteen months after publication, in mid-May
2027~\cite{pib-dpdp-2025}. The rules permit transfers of personal data
outside India, subject to government restrictions, so they do not
require local processing. Keeping inference inside the enterprise means
that personal data in prompts and documents never leaves it, which
reduces what the enterprise must manage. Compliance, however, is a
property of a deployment, not of a model, and we make no compliance
claim for
\dhir{}.

Within these limits, and subject to the licence terms above, \dhir{}
offers an enterprise a model that runs on hardware it owns and that no
third party can meter, change or withdraw once deployed.
\providecommand{\dhirneg}[1]{{\color{magenta}[NEG]~#1}}
\section{Limitations}
\label{sec:roadmap}
\label{sec:limits}

This section states the current boundary of \dhir{}'s capabilities. The
limitations are measured results or gaps in measurement.

\paragraph{Closed-book knowledge}
Both models score low on recalling facts without a supporting
passage: \dhir{}~2B scores 38.7 on MILU and 44.6 on MMLU, and 4B-class
models lead it on the Indic knowledge benchmarks
(Sections~\ref{sec:res-knowledge} and~\ref{sec:find-knowledge}).
\dhir{} should not be used as a source of facts in law, finance,
agriculture, medicine or history without retrieval of authoritative
sources and human review.

\paragraph{Reasoning and mathematics}
Neither released model has a reasoning (thinking) mode, and we make no claim of scientific or engineering reasoning ability.

\paragraph{Tool calling}
When no tool is needed, \dhir{}~2B abstains correctly on 73.8\%
of items and \dhir{}~5B on 77.5\% (Sections~\ref{sec:res-tools}
and~\ref{sec:res-5b}), so an agentic deployment should confirm consequential 
tool calls. This was done intentionally through the SFT and RL
data mixtures, to make the model call web search more often
instead of hallucinating facts.

\paragraph{Languages and scripts}
Both models read and write text only, with no image, audio or speech
input or output. The tokenizer needs more tokens on romanised
Indian text. Instruction following has been measured in English only.

\paragraph{Tokenizer}
The released tokenizer is used unchanged, because both models were
trained with it (Section~\ref{sec:tokenizer}). It loses some input
silently: characters whose UTF-8 lead byte is missing from the
vocabulary (Hebrew, Armenian, Syriac, Thaana, N'Ko, most of the
private-use area and planes 4 to 16) lose that byte when encoded, so
the model receives a fragment and decoding yields replacement
characters (U+FFFD), and a carriage return not followed by a line feed
is dropped (\ref{app:tok-bytes}). Neither the tokenizer file nor the
Transformers library raises an error or warning; applications that may
receive such text should check that decoding the encoded input returns
it. A corrected tokenizer can come only with new models, under a new
version.

\paragraph{Context length}
Both models are served with a 16,384-token context. YaRN can extend
\dhir{}~2B to 32,768 tokens at inference; it is not the
default configuration (Section~\ref{sec:yarn}).
Retrieval accuracy of \dhir{}~5B falls with context length, to 59.5\%
at 12K and 43.3\% at 16K tokens (Section~\ref{sec:res-5b}), so the
supported context is longer than the context it uses reliably.

\paragraph{Deployment}
On the Raspberry Pi~4 both models are too slow for interactive use
(Section~\ref{sec:deployment}). 

\paragraph{Safety}
The reported safety evaluations do not establish robustness
against the full range of adversarial attacks or generalise
to all deployment settings. Multilingual safety coverage
remains limited (Section~\ref{sec:safety}).

\paragraph{Training data and scaling}
The two models differ in architecture, data, stages, learning rates 
and post-training, so their comparison is not a scaling experiment (Finding~2,
Section~\ref{sec:find-scaling}).

\dhir{}~2B and \dhir{}~5B are compact foundation models pretrained from
random initialisation, with every stage of training on TPU~v6e in
India, an in-house tokenizer, and released weights that run offline on
laptops, embedded boards and single-board computers. On the Indic
average, \dhir{}~2B is the highest of the models up to 3B and above
the 4B-class Qwen3-4B and Phi-4-mini,
and on the multilingual safety benchmark \dhir{}~5B has the lowest rate
of harmful responses and \dhir{}~2B the third lowest. Their
limits are equally clear: closed-book knowledge is a weak area;
mathematics and code trail larger models.


\section*{Acknowledgements}

ZenteiQ AiTech Innovations thanks the IndiaAI Mission, Ministry of
Electronics and Information Technology, Government of India, whose
investment in ZenteiQ funded the compute and the development of
\dhir{}. We gratefully acknowledge the Google Cloud and Engineering
teams for providing vital hardware and platform support, as well as
Arjun Wankhede, Durgesh Rao, Aryaman Gupta, Prajwal BR, Anbalagan A,
Lakshmana Gandh, and the entire ZenteiQ team for their dedication and
data contributions to this work. ZenteiQ owns the Dhīr models and the
associated intellectual property and is solely responsible for their
release and use. The funders had no role in the design, analysis, or
writing of this report.


\bibliographystyle{elsarticle-num}
\bibliography{masterlit,references-fetched}


\appendix

\section{Tokenizer}
\label{app:tokenizer}

This appendix documents how the \dhir{} tokenizer was trained (corpus,
phases, settings, transition point and missing byte values), compares
it in full with the other tokenizers, lists further properties of the
released file, and describes how the claims in
Section~\ref{sec:tokenizer} are checked.

\subsection{Training corpus}
\label{app:tok-corpus}

The corpus combines three kinds of shard, each assembled to fixed byte
budgets.

\begin{itemize}\setlength{\itemsep}{0pt}\setlength{\parskip}{0pt}
  \item \textbf{General shards.} 218\,GiB from 24 sources were split
        into 110 chunks per source and assembled into 22 shards of five
        chunk slots, so every shard holds the same slice of every
        source. Two of these shards, 21.34\,GB, were used. Their budget
        gives English web text, mathematics and \LaTeX{} (arXiv,
        mathematical web text and formula datasets), scientific text,
        code in Python, C++ and JavaScript, and eight Indian languages:
        Hindi, Tamil, Telugu, Kannada, Malayalam, Bengali, Marathi and
        Gujarati.
  \item \textbf{Code shard.} 2.09\,GB of code in seven languages,
        sampled to fixed sizes: Python, C++, Fortran, Rust, JavaScript,
        HTML and Shell.
  \item \textbf{Language shards.} Two shards, 2.74\,GB together, add
        Punjabi, Odia, Nepali and Urdu, the foreign languages Russian,
        French, German, Chinese, Japanese and Korean, and the
        neighbouring languages Pashto, Dari, Burmese and Sinhala.
\end{itemize}

Indian-language text comes from Sangraha and was kept only where at
least 60\% of a document's letters are in the language's script. The
general and code shards then passed a Unicode filter that removes
characters outside the target scripts, including emoji, Hebrew,
Armenian and the zero-width joiner. Table~\ref{tab:tok-corpus} scales
each source's budget to the measured shard sizes. The budgets agree with
the text: Indian scripts are 31.0\% of the general shards by budget and
31.0\% by a script count of their lines. Mathematics and \LaTeX{} form
the largest component (34.3\%), followed by the Indian languages
(29.0\%) and English (16.8\%): the corpus is weighted towards the
technical text and Indian scripts that the vocabulary is meant to
compress, not towards English web text, which supplies most of a
general-purpose tokenizer's corpus.

\begin{table}[!htbp]
\centering
\small
\caption{Tokenizer training corpus, in GB ($10^{9}$ bytes) of
uncompressed text and per cent of the total. Components follow the
curation budgets, scaled to the measured shard sizes; the budget of
each Indian language is the Planned column of
Table~\ref{tab:tok-phases}.}
\label{tab:tok-corpus}
\begin{tabular}{@{}lrr@{}}
\toprule
Component                & GB             & \%             \\
\midrule
English                  & 4.40           & 16.8           \\
Mathematics and \LaTeX{} & 8.99           & 34.3           \\
Scientific text          & 0.55           & 2.1            \\
Code                     & 2.87           & 11.0           \\
Indian languages         & 7.60           & 29.0           \\
Other languages          & 1.76           & 6.7            \\
\midrule
\textbf{Total}           & \textbf{26.18} & \textbf{100.0} \\
\bottomrule
\end{tabular}
\end{table}

\subsection{What each phase read}
\label{app:tok-phases}

Each document is stored as one line. The language shards were listed
four times to raise their weight, but the trainer also removes repeated
lines, remembering at least the last 3 million, and each language shard
has about 300,000 lines, so the repeated copies were dropped
(1{,}822{,}374 lines) and the shards were read once: the intended
fourfold weight had no effect. After this deduplication and a minimum
line length of 20 characters, Phase~1 read 26.01\,GB. Phase~2 also
skipped lines longer than 1,000 characters and boilerplate such as
cookie notices and paywall text; because most documents are longer than
that, it read 1.66\,GB (6\% of the corpus).

\begin{figure}[!htb]
\centering
\includegraphics{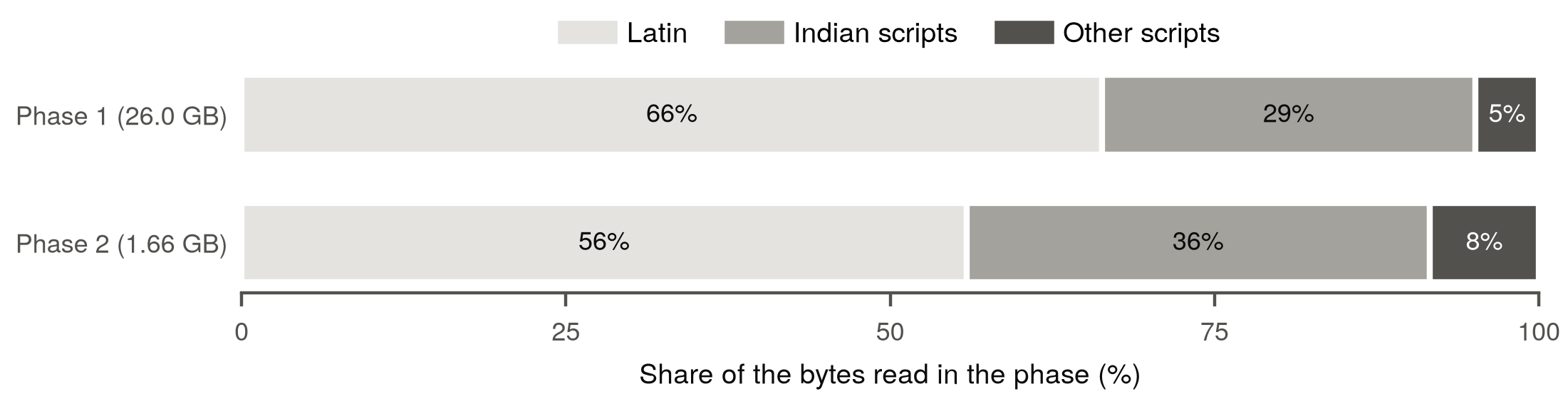}
\caption{Share of Latin, the nine Indian scripts together and all other
scripts together in what Phase~1 and Phase~2 read (values in
Table~\ref{tab:tok-phases}).}
\label{fig:tok-phase-groups}
\end{figure}

\begin{figure}[!htb]
\centering
\includegraphics{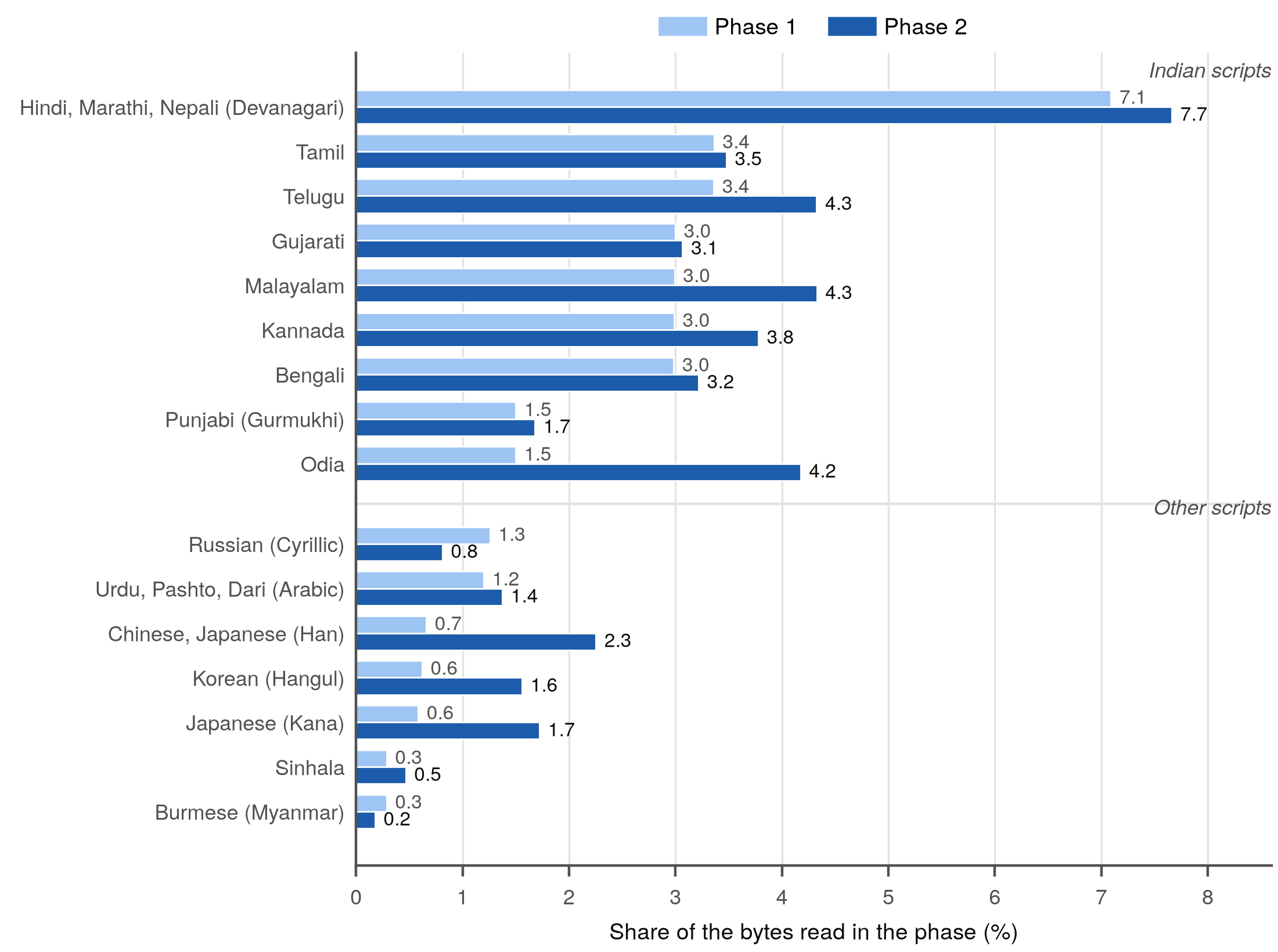}

\caption{Share of each script other than Latin in what
Phase~1 and Phase~2 read, with the corpus languages that
use it. Light-blue bars represent Phase~1 and dark-blue
bars represent Phase~2. Values are percentages of bytes
read in each phase (Table~\ref{tab:tok-phases}).
Phase~2 retains a larger share of short lines, increasing
the relative contributions of several Indian scripts and
of Chinese, Japanese and Korean text from the general
and code shards.}
\label{fig:tok-phase-scripts}
\end{figure}

Documents in the language shards are shorter, so Phase~2 kept a larger
share of them, and its mix differs from Phase~1's
(Table~\ref{tab:tok-phases}): the language shards and Indian scripts
make up more of what it read, and Latin script less. These figures come
from replaying the trainer's own corpus iterator on the shards;
Figure~\ref{fig:tok-phase-groups} shows the shift by script group and
Figure~\ref{fig:tok-phase-scripts} for each script. Latin script falls
from 66.3\% to 55.9\% of what is read, and the nine Indian scripts rise
from 28.8\% to 35.7\%, so Phase~2, which builds the multi-word entries,
sees relatively more Indian-script text than Phase~1. Every Indian
script gains share; Odia gains most, from 1.5\% to 4.2\%, because
Phase~2 keeps 17.8\% of its Phase~1 bytes against 6.4\% overall. Among
the other scripts only Cyrillic and Myanmar lose share.

\dhirpart{Planned and measured languages} The shards were assembled
from sources chosen for given languages, but the sources bring other
languages with them. Lines whose main script was not planned for their
shard, mostly Chinese, Russian, Korean and Japanese, make up 0.09\% of
the general shards and 0.94\% of the code shard in Phase~1. In the
general shards they are mainly mathematical text and code comments; in
the code shard, comments, docstrings and string literals. Because these
lines are short, Phase~2 keeps more of them: 0.19\% of the general
shards and 2.5\% of the code shard, which is why Chinese, Japanese and
Korean rise most in Figure~\ref{fig:tok-phase-scripts}. Conversely, two
planned sources, Bengali as written in Bangladesh and Dzongkha, did not
reach the language shards: even before the Unicode filter, each holds
only stray Bengali and Tibetan characters (at most about 2,100 and 130).

\begin{table}[!htb]
\centering
\small
\caption{What each training phase read, in GB ($10^{9}$ bytes) and per
cent of the phase, by shard and by script. Each line is counted under
its main script; a script can carry several languages, which cannot be
separated by script, so the Languages column lists those in the corpus
that use it. Japanese lines count under Kana or Han, depending on which
dominates. Planned is the curation budget of the Indian languages that
use the script, scaled to the measured shard sizes as in
Table~\ref{tab:tok-corpus}. Kept is the share of Phase~1's bytes that
Phase~2 also read.}
\label{tab:tok-phases}
\setlength{\tabcolsep}{4pt}
\begin{tabular}{@{}l>{\raggedright\arraybackslash}p{0.25\textwidth}rrrrrr@{}}
\toprule
 & & & \multicolumn{2}{c}{Phase~1} & \multicolumn{2}{c}{Phase~2} & \\
\cmidrule(lr){4-5}\cmidrule(lr){6-7}
 & Languages & Planned & GB & \% & GB & \% & Kept (\%) \\
\midrule
\multicolumn{8}{@{}l}{\textit{By shard}} \\
General shards          &                                         &      & 21.23          & 81.7           & 1.26          & 75.8           & 5.9          \\
Code shard              &                                         &      & 2.03           & 7.8            & 0.12          & 7.3            & 6.0          \\
Language shards         &                                         &      & 2.74           & 10.6           & 0.28          & 16.9           & 10.2         \\
\textbf{Total}          &                                         &      & \textbf{26.01} & \textbf{100.0} & \textbf{1.66} & \textbf{100.0} & \textbf{6.4} \\
\midrule
\multicolumn{8}{@{}l}{\textit{By script}} \\
Latin                   & English, French, German; code, \LaTeX{} & --   & 17.26          & 66.3           & 0.93          & 55.9           & 5.4          \\
\addlinespace
Devanagari              & Hindi, Marathi, Nepali                  & 1.85 & 1.84           & 7.1            & 0.13          & 7.7            & 6.9          \\
Tamil                   & Tamil                                   & 0.88 & 0.87           & 3.4            & 0.06          & 3.5            & 6.6          \\
Telugu                  & Telugu                                  & 0.87 & 0.87           & 3.4            & 0.07          & 4.3            & 8.2          \\
Gujarati                & Gujarati                                & 0.78 & 0.78           & 3.0            & 0.05          & 3.1            & 6.5          \\
Malayalam               & Malayalam                               & 0.78 & 0.78           & 3.0            & 0.07          & 4.3            & 9.3          \\
Kannada                 & Kannada                                 & 0.78 & 0.78           & 3.0            & 0.06          & 3.8            & 8.1          \\
Bengali                 & Bengali                                 & 0.78 & 0.78           & 3.0            & 0.05          & 3.2            & 6.9          \\
Gurmukhi                & Punjabi                                 & 0.39 & 0.39           & 1.5            & 0.03          & 1.7            & 7.2          \\
Odia                    & Odia                                    & 0.39 & 0.39           & 1.5            & 0.07          & 4.2            & 17.8         \\
\textit{Indian scripts} &                                         & 7.50 & 7.49           & 28.8           & 0.59          & 35.7           & 7.9          \\
\addlinespace
Arabic                  & Urdu, Pashto, Dari                      & --   & 0.31           & 1.2            & 0.02          & 1.4            & 7.3          \\
Cyrillic                & Russian                                 & --   & 0.33           & 1.3            & 0.01          & 0.8            & 4.1          \\
Han                     & Chinese, Japanese                       & --   & 0.17           & 0.7            & 0.04          & 2.3            & 21.9         \\
Kana                    & Japanese                                & --   & 0.15           & 0.6            & 0.03          & 1.7            & 18.9         \\
Hangul                  & Korean                                  & --   & 0.16           & 0.6            & 0.03          & 1.6            & 16.1         \\
Sinhala                 & Sinhala                                 & --   & 0.07           & 0.3            & 0.01          & 0.5            & 10.4         \\
Myanmar                 & Burmese                                 & --   & 0.07           & 0.3            & $<$0.01       & 0.2            & 4.0          \\
Other                   & Greek, mathematical symbols, lines without letters & -- & $<$0.01 & 0.0         & $<$0.01       & 0.0            & --           \\
\bottomrule
\end{tabular}
\end{table}

\subsection{Training settings}
\label{app:tok-training}

Phase~1 builds the first 90,000 entries, including the special and
fixed entries below, under a script-aware pre-tokenizer with separate
rules for nine Indic scripts, Latin, Greek, \LaTeX{} commands and
mathematical symbols; it isolates each ASCII digit, and pairs must
occur at least twice. Phase~2 resumes without a pre-tokenizer, on text
in which runs of three or more spaces are shortened to two, with a
minimum pair count of three, and adds 41,072 entries; without the
pre-tokenizer it also joins digits into multi-digit tokens.

The vocabulary has 131,072 entries: 1,080 special entries (56 named
tokens and 1,024 reserved slots) and 129,992 ordinary entries, of which
314 are fixed scientific, code and whitespace strings. The archived
Phase~1 checkpoint holds the first 90,000: the special entries at IDs
0--1,079, the 314 fixed entries at IDs 1,080--1,393, and at IDs
1,394--89,999 the other 247 of the 256 byte symbols (9 are fixed
entries) and the products of 88,359 of the 88,486 merges (the other 127
reproduce fixed entries). Phase~2 appends IDs 90,000--131,071. Training
both phases took 71 minutes of wall-clock time, as recorded by the
training script.

\dhirpart{Reproduction} Re-running Phase~1 with the same script,
settings and shards reproduces the archived Phase~1 checkpoint exactly:
88{,}486 of 88{,}486 merges are identical and in the same order, and
all 90{,}000 vocabulary entries match.

\dhirpart{Ordinary BPE at the same size} To isolate the effect of
Phase~2, the same script was run to 131,072 entries without it. On the
same text this tokenizer needs 17.5\% more tokens than the \dhir{}
tokenizer on English (interval 17.0--18.1\%), 15.5\% more on scientific
prose, 37.4\% more on \LaTeX{} source, 42.4\% more on MATH, 29.9\% more
on GSM8K and 13.9\% more on code, but 2.6\% fewer on the 12 Indian
languages in the corpus and 1.0\% fewer on the other 10. Per language,
ordinary BPE needs more tokens than the \dhir{} tokenizer in 2 of the
12 corpus languages, most on Hindi (9.2\%), whose frequent postpositions
become single \dhir{} tokens; it needs fewer in 9, most on Bengali
(8.9\%), and shows no clear difference in the remaining one.

The difference follows from how the two vocabularies are spent. Each
entry is counted under the script of most of its letters, the rule of
the Ind.\ column of Table~\ref{tab:tok-eff-full}; the Indian scripts are
the nine of the corpus, and Sinhala, the other scripts, digits, symbols
and partial UTF-8 sequences count in neither group. Ordinary BPE has
61{,}112 entries mainly in Latin script and 49{,}027 mainly in the nine
Indian scripts (37.4\% of its 131{,}072 entries). The \dhir{} tokenizer
has 68{,}431 Latin and 37{,}609 Indian-script entries (28.7\%), and
12{,}882 of its Latin entries and 1{,}653 of its Indian-script entries
span more than one word. It therefore has 11{,}418 fewer Indian-script
entries and 7{,}319 more Latin entries than ordinary BPE, and its
multi-word entries are mostly English and technical.

\subsection{Transition point}
\label{app:tok-sweep}

\begin{figure}[!htb]
\centering
\includegraphics[width=0.75\textwidth]{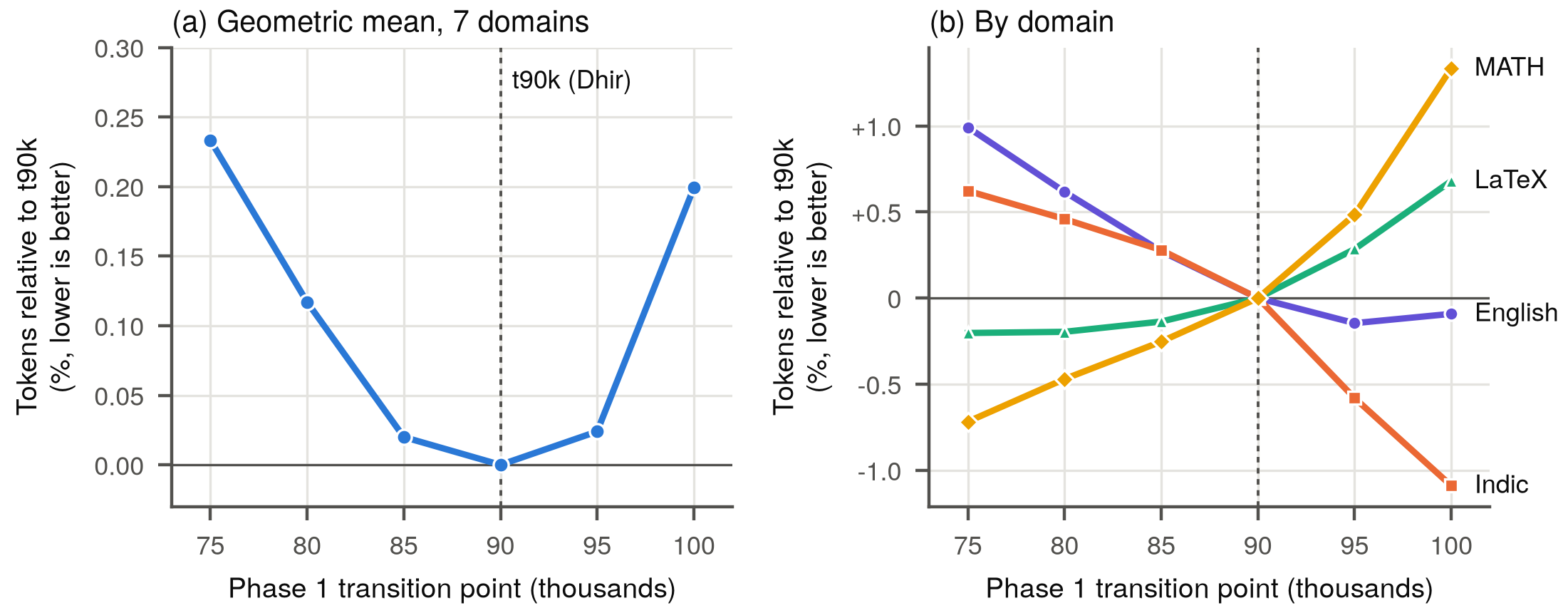}
\caption{The six 131k tokenizers by Phase~1 transition point.
(a)~Tokens per 1,000 bytes, geometric mean over English, scientific
prose, \LaTeX{} source, MATH, GSM8K, code and 22 Indian languages, in
per cent relative to t90k, the tokenizer used by \dhir{} and the lowest
of the six (t85k is within 0.02\%); the whole range spans 0.23\%.
(b)~The same for four of the seven domains: lower transition points
favour mathematics and \LaTeX{}, higher ones Indian languages. The
dotted line marks t90k; lower is better in both panels.}
\label{fig:tok-sweep}
\end{figure}

Six 131k tokenizers were trained with transition points from 75k to
100k on the same corpus and compared on seven domains
(Figure~\ref{fig:tok-sweep}). The geometric-mean cost varies by only
0.23\% across the range, so the choice matters little. \dhir{} uses
t90k, chosen after this sweep as the lowest of the six; t85k is within
0.02\%, too close to separate. Lower transition points favour \LaTeX{}
and mathematics; higher ones favour Indian languages. The reason is the
division of the vocabulary: a later transition gives more entries to
Phase~1, which favours single words and Indian-script subwords, and
fewer to Phase~2, which builds the multi-word English and technical
entries. The per-domain changes in panel~(b) run in opposite directions
and largely cancel in the geometric mean, which is why panel~(a)
varies so little.

\subsection{Missing byte values}
\label{app:tok-bytes}

The released vocabulary lacks 25 of the 256 byte symbols, although the
Phase~1 checkpoint contains all 256. Phase~2 trains a new BPE model from
the Phase~1 merges and builds its byte alphabet from its own training
text, without the full byte set that Phase~1 was given. Bytes that
never occur in that text are therefore absent. Thirteen of them
(\texttt{C0}, \texttt{C1}, \texttt{F5}--\texttt{FF}) never occur in
valid UTF-8. The carriage return (\texttt{0D}) is removed when lines are
read. The other eleven (\texttt{D5}--\texttt{D7}, \texttt{DC},
\texttt{DE}, \texttt{DF}, \texttt{EE}, \texttt{F1}--\texttt{F4}) are
lead bytes of Armenian, Hebrew, Syriac, Thaana and N'Ko, the
private-use area and planes 4 to 16; none of these occurs in the
training text, from which the Unicode filter removed them. Characters
that need these bytes cannot be encoded: of the 287{,}314 assigned
code points, 135{,}840 do not survive an encode--decode round trip,
135{,}164 of them in the private-use areas. Passing the full byte
alphabet to the Phase~2 trainer prevents this in a new tokenizer but
cannot repair the released one, with which both models were trained;
what users see and how to detect it is in Section~\ref{sec:limits}.

\subsection{All compared tokenizers}
\label{app:tok-comparison}

\begin{figure}[!htb]
\centering
\includegraphics[width=0.85\textwidth]{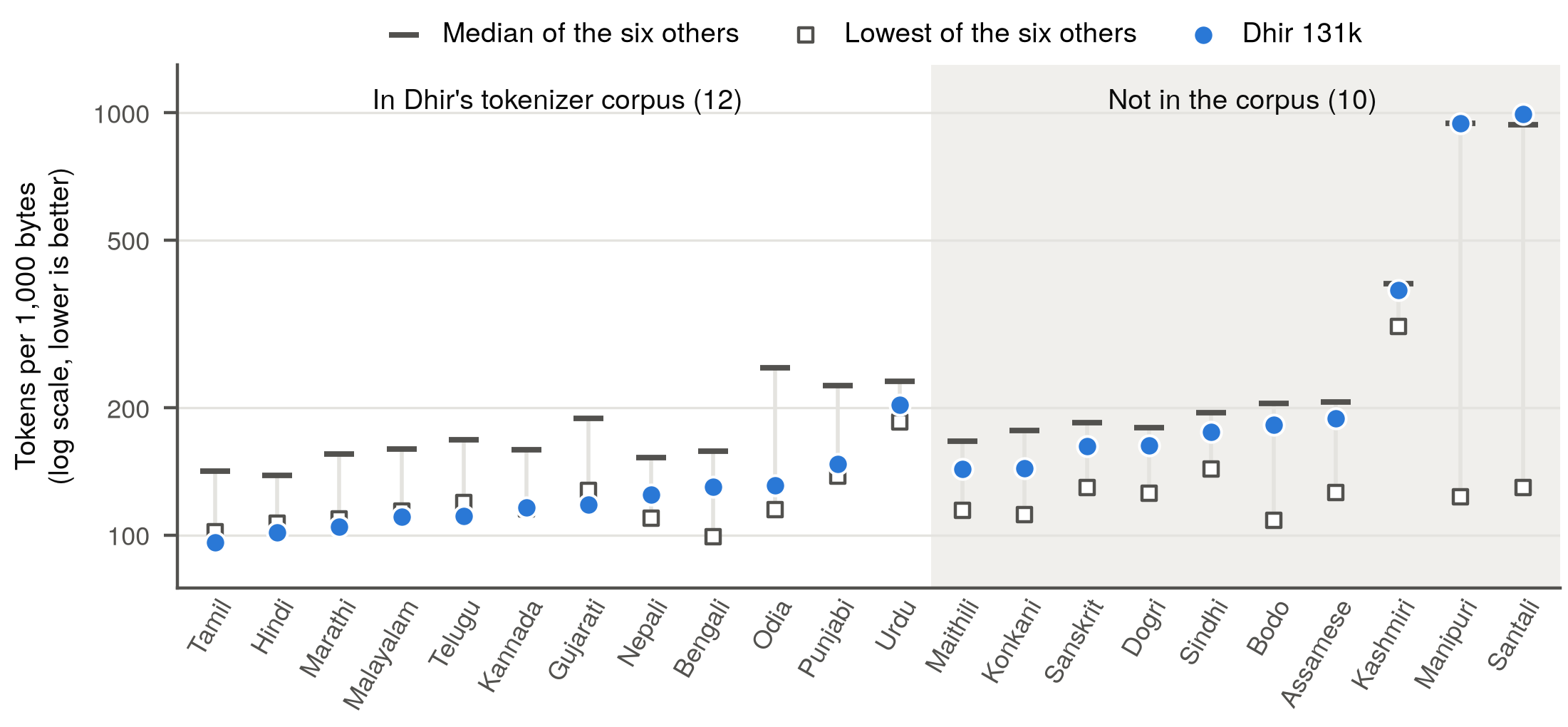}
\caption{Tokens per 1,000 bytes for each scheduled language on IN22-Gen
(log scale; lower is better): the \dhir{} tokenizer (circle) against
the median (dash) and the lowest (square) of the six other tokenizers
of Table~\ref{tab:tok-eff} (LFM2.5, Llama~3.2, Param-2, Mistral NeMo,
BrahmicTokenizer-131K and Sarvam-30B); the grey line joins the three
marks in each column. Left: the 12 languages in the \dhir{} tokenizer
corpus; right (shaded): the 10 that are not. Within each group,
languages are ordered by the \dhir{} tokenizer's cost.}
\label{fig:tok-lang}
\end{figure}

Table~\ref{tab:tok-eff-full} gives the 19 compared tokenizers, and
Figure~\ref{fig:tok-lang} gives each scheduled language. The rows are
grouped by what each tokenizer was built for, as stated by its
developers: general-purpose, or built or extended for Indian languages,
the same two classes as in Figure~\ref{fig:tok-vocabcost}. Within each
group they are ordered by vocabulary size; model size does not enter
the counts.

\dhirpart{Rows naming several models} Several models ship the same
tokenizer, and a row names all of them, so each tokenizer is counted
once. Comparing the released tokenizer files:
\begin{itemize}\setlength{\itemsep}{0pt}\setlength{\parskip}{0pt}
  \item SmolLM3's vocabulary is identical to Llama~3.2's (all 128,000
        entries at the same IDs, with the same pre-tokenizer), and
        Sarvam-105B's to Sarvam-30B's (with the same merges); SmolLM3
        and Sarvam-105B were therefore not evaluated separately;
  \item Krutrim-2's vocabulary is identical to Mistral NeMo's, and
        Sarvam-M's differs from it only in the names of 10 control
        tokens at IDs 10--19;
  \item LFM2.5-8B-A1B's vocabulary is identical to LFM2.5's, and
        Param-1-5B's to Param-1-2.9B's;
  \item Gemma~4's vocabulary shares 255,938 of its 262,144 entries with
        Gemma~3's at the same ID.
\end{itemize}
For every pair in the last three items, the counts agree within 0.1\%
on every column.
Sarvam-M and Krutrim-2 are listed with Mistral NeMo among the
general-purpose tokenizers, because the tokenizer itself was not built
for Indian languages.

The Ind.\ column shows how much of each vocabulary is spent on Indian
scripts: the share of all entries, special entries included, whose
letters are mainly in the nine Indian scripts of the corpus (\dhir{}:
37{,}609 of 131{,}072, 28.7\%; \ref{app:tok-training} uses the same
rule). Among the Indian-language tokenizers it ranges from 2.3\%
(Param-1) to 73.0\% (Sarvam-1); among the general-purpose ones it is
highest for BLOOM (27.4\%).

Across languages, the token premium over English on the same IN22-Gen
sentences (Section~\ref{sec:tok-eff}), over the twelve corpus
languages, is 1.71 for the \dhir{} tokenizer, 1.28 for Param-2's, 1.33
for BLOOM's, 1.48 for Sarvam-30B's, 1.75 for Sarvam-1's, 1.84 for
Gemma~3's, 2.15 for o200k\_base and 6.28 for Llama~3.2's. A premium also
falls when a tokenizer needs more tokens on English: Param-2's English
cost is 38.5\% above that of the \dhir{} tokenizer
(\ref{app:tok-individual}).

Separate rows can also agree closely when vocabularies overlap.
Llama~3.2's vocabulary contains OLMo-2's first 100,256 entries at the same IDs,
both taken from OpenAI's cl100k\_base, so the two agree on English and
code.

\begin{table}[!htb]
\centering\footnotesize
\setlength{\tabcolsep}{2.5pt}
\caption{Tokens per 1,000 bytes on identical text for all 19 compared
tokenizers (lower is fewer tokens; bold is lowest in the column),
grouped by what each tokenizer was built for and ordered by vocabulary size. Ind.: share of all vocabulary entries, special entries included, whose letters are mainly in the nine Indian scripts of the corpus. Other columns as in Table~\ref{tab:tok-eff}. A row naming several models covers models that share one tokenizer.}
\label{tab:tok-eff-full}
\resizebox{\textwidth}{!}{%
\begin{tabular}{@{}lrr*{9}{r}@{}}
\toprule
 & & & \multicolumn{6}{c}{English and technical text} & \multicolumn{3}{c}{Other languages} \\
\cmidrule(lr){4-9}\cmidrule(l){10-12}
Tokenizer & Vocab. & Ind.\,(\%) & English & Sci. & \LaTeX{} & MATH & GSM8K & Code & Ind.-12 & Ind.-10 & Foreign \\
\midrule
\dhir{} 131k (this work)          & 131k & 28.7 & \textbf{184} & \textbf{187} & \textbf{218} & \textbf{293} & \textbf{271} & 281          & 121          & 350          & 233          \\
\midrule
\multicolumn{12}{@{}l}{\textit{General-purpose tokenizers}} \\
SmolLM2                           & 49k  & 0.0  & 216          & 213          & 330          & 427          & 356          & 312          & 731          & 584          & 512          \\
Granite 3.1 (3B-A800M)            & 49k  & 0.2  & 257          & 247          & 323          & 417          & 381          & 288          & 605          & 563          & 317          \\
OLMoE (1B-7B)                     & 50k  & 0.1  & 211          & 201          & 301          & 379          & 293          & 310          & 550          & 553          & 374          \\
OLMo-2                            & 100k & 0.0  & 210          & 209          & 299          & 382          & 303          & 247          & 561          & 534          & 322          \\
LFM2.5 (2.6B, 8B-A1B)             & 125k & 2.2  & 213          & 207          & 274          & 364          & 307          & 271          & 232          & 391          & 223          \\
Llama 3.2, SmolLM3                & 128k & 0.8  & 210          & 209          & 299          & 382          & 303          & \textbf{247} & 506          & 416          & 240          \\
Mistral NeMo, Sarvam-M, Krutrim-2 & 131k & 3.9  & 216          & 212          & 285          & 386          & 351          & 270          & 258          & 373          & 227          \\
Qwen3                             & 152k & 0.2  & 215          & 214          & 305          & 399          & 347          & 253          & 479          & 473          & 240          \\
GPT-4o (o200k)                    & 200k & 6.6  & 207          & 206          & 298          & 384          & 301          & 248          & 170          & 352          & 222          \\
Qwen3.5                           & 248k & 1.0  & 214          & 213          & 312          & 406          & 353          & 273          & 223          & 380          & \textbf{198} \\
BLOOM                             & 251k & 27.4 & 210          & 205          & 276          & 337          & 275          & 263          & \textbf{106} & 321          & 288          \\
Gemma 3, Gemma 4                  & 262k & 13.1 & 209          & 208          & 298          & 397          & 351          & 302          & 147          & 244          & 205          \\
\midrule
\multicolumn{12}{@{}l}{\textit{Tokenizers built or extended for Indian languages}} \\
Sarvam-1 (2B)                     & 68k  & 73.0 & 247          & 249          & 376          & 458          & 380          & 367          & 168          & 407          & 820          \\
Krutrim-1 (7B)                    & 70k  & 56.5 & 222          & 231          & 375          & 444          & 309          & 394          & 256          & 411          & 592          \\
Param-2 (17B-A2.4B)               & 128k & 55.6 & 255          & 246          & 316          & 409          & 375          & 292          & 126          & 177          & 360          \\
BrahmicTokenizer-131K             & 131k & 11.9 & 209          & 209          & 301          & 390          & 302          & 252          & 192          & 391          & 588          \\
Gnani Evon v3.3 (30B-A3B)         & 163k & 22.6 & 216          & 212          & 285          & 386          & 351          & 270          & 213          & 347          & 227          \\
Param-1 (2.9B, 5B)                & 256k & 2.3  & 208          & 208          & 313          & 410          & 351          & 322          & 367          & 380          & 217          \\
Sarvam-30B (30B-A2.4B), -105B     & 262k & 19.6 & 209          & 208          & 298          & 397          & 351          & 302          & 118          & \textbf{159} & 405          \\
\bottomrule
\end{tabular}}
\end{table}

Figure~\ref{fig:tok-lang} shows how the cost depends on the
tokenizer corpus. In each of the twelve corpus languages the \dhir{}
tokenizer lies below the median of the six other tokenizers, as it needs
fewer tokens than four of them in every one of these languages
(Section~\ref{sec:tok-eff}), and in several it is close to the lowest.
On the ten languages outside its corpus it needs more tokens than on
the corpus languages, and on Manipuri and Santali the cost jumps to
close to one token per byte. In IN22-Gen these two languages are written in
Meitei Mayek and Ol~Chiki, scripts that were not in the tokenizer
corpus, so their three-byte characters fall back to byte-level
tokens. The median of the six others is just
as high, but the lowest of them needs far fewer tokens, which shows
what adding these scripts to a future corpus would gain.

\paragraph{Benchmark text}
On natively written exam questions (MILU-1.5), the \dhir{} tokenizer
needs the fewest tokens of the Table~\ref{tab:tok-eff} tokenizers in 7
of 11 languages. On the translated benchmarks of the
Indic-LLM-Eval-Suite (14 languages) it needs the fewest of them on
GSM8K, MATH-500 and MMLU-Pro, and ranks 3rd on ARC-Challenge, behind
Param-2 and Sarvam-30B.

\paragraph{Fertility}
Reports on Indian-language tokenizers usually give fertility, the
number of tokens per whitespace-separated word, rather than tokens per
byte. Table~\ref{tab:tok-fert} gives it on IN22-Gen for the tokenizers
of Table~\ref{tab:tok-eff}, so that the \dhir{} tokenizer can be placed
beside published figures. Word boundaries differ between scripts, so
fertility compares tokenizers within a row, not languages within a
column. The \dhir{} tokenizer has the lowest fertility on English
(1.19) and on 6 of the 12 corpus languages; Sarvam-30B's is lowest on
5 and Param-2's on Nepali. Over the twelve, the \dhir{} tokenizer needs
2.21 tokens per word, against 2.15 for Sarvam-30B and 2.29 for
Param-2.

\begin{table}[!htb]
\centering\small
\caption{Fertility, tokens per whitespace-separated word, on IN22-Gen
(lower is fewer tokens; bold is lowest in the row). Indic-12: the
twelve scheduled languages in the tokenizer corpus; Indic-10: the other
ten; both are total tokens over total words. Mistral NeMo also stands
for Sarvam-M and Krutrim-2, Llama~3.2 for SmolLM3; Brahmic:
BrahmicTokenizer-131K.}
\label{tab:tok-fert}
\setlength{\tabcolsep}{4pt}
\begin{tabular}{@{}lrrrrrrr@{}}
\toprule
Language & \dhir{} & LFM2.5 & Llama 3.2 & Param-2 & Mistral NeMo & Brahmic & Sarvam-30B \\
\midrule
English & \textbf{1.19} & 1.37 & 1.35 & 1.64 & 1.39 & 1.34 & 1.34 \\
\midrule
Bengali & 2.40 & 4.36 & 8.44 & 2.35 & 3.27 & 2.56 & \textbf{1.83} \\
Gujarati & \textbf{2.00} & 3.84 & 10.68 & 2.24 & 3.97 & 2.54 & 2.15 \\
Hindi & \textbf{1.41} & 2.85 & 2.83 & 1.52 & 2.10 & 1.76 & 1.48 \\
Kannada & 2.91 & 5.92 & 16.06 & 3.07 & 4.27 & 3.70 & \textbf{2.89} \\
Malayalam & \textbf{3.28} & 6.64 & 17.36 & 3.77 & 5.51 & 3.98 & 3.39 \\
Marathi & \textbf{2.03} & 4.10 & 4.15 & 2.12 & 3.32 & 2.73 & 2.12 \\
Nepali & 2.42 & 3.96 & 4.00 & \textbf{2.12} & 3.38 & 2.54 & 2.29 \\
Odia & 2.55 & 5.30 & 17.83 & 2.55 & 19.19 & 4.41 & \textbf{2.24} \\
Punjabi & 1.89 & 3.63 & 7.97 & 1.94 & 3.20 & 2.61 & \textbf{1.77} \\
Tamil & \textbf{2.44} & 5.38 & 12.49 & 2.70 & 3.85 & 3.35 & 2.58 \\
Telugu & \textbf{2.37} & 5.01 & 13.65 & 2.60 & 3.90 & 3.28 & 2.55 \\
Urdu & 1.74 & 2.11 & 2.98 & 1.65 & 1.85 & 7.56 & \textbf{1.59} \\
\midrule
Indic-12 & 2.21 & 4.22 & 9.20 & 2.29 & 4.70 & 3.50 & \textbf{2.15} \\
Indic-10 & 5.82 & 6.50 & 6.91 & 2.94 & 6.19 & 6.49 & \textbf{2.63} \\
\bottomrule
\end{tabular}
\end{table}

\subsection{Comparison with individual tokenizers}
\label{app:tok-individual}

\paragraph{Indian mixture-of-experts models}
Two of the compared Indian mixture-of-experts models activate about
2.4B parameters per token, close to \dhir{}~5B's 1.79B counting
embeddings (Section~\ref{sec:dhir-model}); both are in
Table~\ref{tab:tok-eff}. BharatGen's Param-2 (17B-A2.4B, 128,000
entries) needs 3.7\% more tokens than the \dhir{} tokenizer on the 12
corpus languages, with fewer in 4 of them (Bengali, Nepali, Odia,
Urdu), and 49.5\% fewer on the other 10 scheduled languages, which the
\dhir{} corpus does not include; it needs 38.5\% more on English and
39.3\% more on MATH. Sarvam-30B (30B-A2.4B, 262,144 entries) needs 2.5\%
fewer tokens on the 12 corpus languages, fewer in 6 of them (Bengali,
Kannada, Nepali, Odia, Punjabi, Urdu), and 54.7\% fewer on the other
10, but 13.7\% more on English, 35.2\% more on MATH and 7.3\% more on
code. The English-centred mixture-of-experts models OLMoE (1B-7B) and
Granite~3.1 (3B-A800M) need far more tokens on Indian languages
(Table~\ref{tab:tok-eff-full}).

\paragraph{Tokenizers adapted to Indian languages}
Gnani's Evon~v3.3 extends Mistral NeMo's 131,072-entry tokenizer by
continued BPE to 163,072 entries for eight Indian languages: its first
131,072 entries (apart from eight renamed control tokens) and all
269,443 merges are Mistral NeMo's, so its counts equal Mistral NeMo's
outside Indian languages. On those eight languages it needs 3.8\% more
tokens than the \dhir{} tokenizer in total (interval 3.6--4.1\%):
fewer in Bengali, Kannada and Malayalam, and more in the other five,
most in Hindi (22.2\%). It needs 17.4\% more on English and 31.5\% more
on MATH, and 1--4\% fewer on code, foreign languages and the 10
scheduled languages outside the \dhir{} corpus. Krutrim-1 uses its own
70k tokenizer. Krutrim's IndicSuperTokenizer, a 200k two-stage
tokenizer for 22 Indian languages inspired by SuperBPE, has not been
released and could not be measured.

\subsection{Further properties}
\label{app:tok-audit}
\label{app:tok-checks}

Table~\ref{tab:tok-audit} lists further measured properties of the
released tokenizer that matter when using it. No integer from 0 to
9,999 is split into single digits, so arithmetic sees multi-digit
tokens. Text is tokenized as given, without Unicode normalisation, so
inputs that differ only in their normalisation form, or in zero-width
joiners, give different tokens. Every special-token string typed as
plain text becomes a control token, so applications should escape such
strings in user text. At 5.93\,MB/s on one thread, the tokenizer is
faster than Llama~3.2's and slower than Gemma~3's.

\begin{table}[!htb]
\centering\small
\caption{Further properties of the \dhir{} tokenizer.}
\label{tab:tok-audit}
\begin{tabular}{@{}>{\raggedright\arraybackslash}p{0.25\textwidth}>{\raggedright\arraybackslash}p{0.69\textwidth}@{}}
\toprule
Property & Result \\
\midrule
Numbers                           & No integer 0--9,999 split into single digits; 2.29 digits per digit token; 9.8\% of GSM8K digit tokens include non-digits; 4.2\% of numbers split by context \\
Normalisation                     & No Unicode normaliser; text is tokenized as given; zero-width joiners in 6.9\% of Malayalam sentences of IN22-Gen \\
Special-token strings             & All 1{,}080 special-token strings typed as plain text become control tokens \\
Overlap with the tokenizer corpus & Mean share of an item's word 13-grams found in the five shards: MATH 1.0\% (13 of 5,000 problems at least half covered), GSM8K 0.5\% (5 of 1,319), PubMed 0.1\%, English FLORES-200 0.6\% and IN22-Gen 1.4\%, code 0.04\% (Fortran) to 15\% (C); arXiv abstracts 0.0\% \\
Speed                             & 5.93\,MB/s on one thread of an Intel Xeon Platinum 8581C (Llama~3.2: 4.74; Gemma~3: 6.50) \\
\bottomrule
\end{tabular}
\end{table}


\end{document}